\RequirePackage{fix-cm}
\documentclass[12pt]{article}
\usepackage[T1]{fontenc}
\usepackage[american]{babel}
\usepackage[a4paper,margin=25mm]{geometry}
\usepackage{authblk}
\usepackage{graphicx}
\usepackage[onehalfspacing]{setspace}
\usepackage[font={small,onehalfspacing},labelfont=bf]{caption}
\usepackage{tabularx}
\usepackage{longtable}
\usepackage{colortbl}
\usepackage{float}
\usepackage{tcolorbox}
\tcbuselibrary{breakable}
\usepackage{titlesec}
\usepackage[superscript,nomove]{cite}
\providecommand{\citep}{\cite}
\usepackage[hidelinks]{hyperref}

\titleformat{\subsubsection}{\normalfont}{\thesubsubsection}{1em}{\emph}
\renewcommand{\arraystretch}{1.2}
\graphicspath{{figures/}}

\newcommand{\TrialCopilot}{TrialCopilot}
\newcommand{\appref}[1]{\hyperref[#1]{Appendix~\ref*{#1}}}

\begin{document}
\title{\LARGE \TrialCopilot{}: An agentic AI system for target trial emulation using real--world data}
\renewcommand\Affilfont{\fontsize{9}{10.8}\selectfont}

\author[1,2]{Jonas Schröder}
\author[1,2]{Jonas Schweisthal}
\author[1,2,3]{Philip Heesen}
\author[3]{Martin Bendszus}
\author[1,2,*]{Stefan Feuerriegel}
\affil[1]{LMU Munich, Munich, Germany}
\affil[2]{Munich Center for Machine Learning, Munich, Germany}
\affil[3]{Department of Neuroradiology, Heidelberg University Hospital, Heidelberg, Germany}
\affil[*]{Correspondence to Stefan Feuerriegel (\href{mailto:feuerriegel@lmu.de}{feuerriegel@lmu.de}).}
\date{}

\maketitle\clearpage

\begin{abstract}\normalfont\phantomsection\label{sec:tc-abstract}
Real-world data offer substantial opportunities to generate evidence for clinical treatment decisions, particularly when randomized controlled trials (RCTs) are unavailable or infeasible. However, translating a clinical question into a rigoros target trial emulation (TTE) remains a complex and resource-intensive process, requiring careful decisions about study design, causal identification, and statistical analysis. Here, we introduce \TrialCopilot{}, an agentic artificial intelligence (AI) system that automates the design and execution of TTEs given a specified treatment comparison and outcome of interest. \TrialCopilot{} consists of seven specialized agents that translate established best practices for TTE into executable study protocols, while allowing investigators to review and revise individual decisions. All patient-level computations are performed locally to protect data privacy. We evaluated \TrialCopilot{} in two clinical applications using data from the Surveillance, Epidemiology, and End Results (SEER) Program (\emph{N} = 81,106). In osteosarcoma, \TrialCopilot{} reconstructed a published treatment-sequencing study, with an estimated 4.53 percentage points (pp) higher five-year survival with chemotherapy before surgery (95\% confidence interval [CI]: $-4.27$ to 10.94). In lung cancer, \TrialCopilot{} designed a \emph{de novo} TTE with an estimated 8.17 pp higher five-year mortality after segmentectomy than lobectomy (95\% CI: 6.40--9.91). Both estimates were broadly consistent with published findings. Overall, \TrialCopilot{} offers a path toward more rigorous, transparent, accessible, and scalable TTEs, with the potential to accelerate evidence generation for clinical decision-making.
\end{abstract}\clearpage

\section{Introduction}\label{sec:tc-intro}

Real-world data (RWD) from electronic health records, disease registries, and insurance claims can provide evidence on the effectiveness and safety of medical treatments in routine clinical practice\cite{sherman2016real,wangEmulationRandomizedClinical2023}. RWD are particularly valuable when randomized controlled trials (RCTs) are unavailable or infeasible, or when patient populations are underrepresented in existing trials \cite{wilson2024real}. Applications range from comparing treatment options to supporting regulatory decisions, such as the extension of palbociclib approval to men with breast cancer\cite{wedam2020palbociclib}. However, estimating treatment effects from RWD remains challenging because treatment decisions are not randomized and differences between patients can bias comparisons of outcomes\cite{kyriacou2016confounding}.

Target trial emulation (TTE) provides a systematic framework for estimating treatment effects from RWD \cite{hernanTargetTrialFramework2025,heesen2026stroke}. The central idea is to specify the protocol of a hypothetical RCT that would answer the clinical question and then emulate this trial using available RWD \cite{hernan2016target,cashin2025targetstatement}. This requires defining the eligibility criteria, treatment strategies, treatment assignment, the start and duration of follow-up, outcomes, causal contrasts, and appropriate statistical methods\cite{hubbard2024potential,matthews2022target}. Importantly, these components must be carefully aligned to avoid systematic biases (e.g., immortal time bias arising from misalignment of treatment assignment and the start of follow-up)\cite{fuStartingRightAligning2026,hernanSpecifyingTargetTrial2016}. Depending on the study design, estimating treatment effects may also require advanced causal inference methods (e.g., inverse probability weighting or g-methods, to account for time-varying confounding\cite{naimi2017gmethods}). In a systematic review of 100 TTE studies, 41\% failed to align eligibility assessment, treatment assignment, and the start of follow-up, and 28\% were judged to be at serious risk of bias. Only 40\% described all protocol components in detail\cite{simontillaux2024conducting}. Separate analyses of 200 and 237 studies likewise found that investigators often omitted key details of the emulation\cite{hansford2023reporting,ren2026design}. Hence, designing a rigorous target trial emulation requires substantial clinical and methodological expertise, as well as a detailed understanding of the available data. Furthermore, decisions about individual protocol components are often interdependent, making the process complex, time-consuming, and difficult to scale. The time required for an end-to-end TTE typically exceeds several weeks\cite{li2026emulatrx}.

Recent advances in artificial intelligence (AI) have opened up opportunities to automate aspects of clinical study design. In the context of RCTs, large language models have been used to generate eligibility criteria based on clinical objectives and previous trials (e.g., AutoTrial \cite{wang2023autotrial}). In the context of TTE, recent approaches have used AI to retrieve existing trial protocols and map their specifications to RWD (e.g., EmulatRx\cite{li2026emulatrx}) or to emulate published RCTs (e.g., Biomni\cite{kauffman2026agentic}). However, designing a target trial \emph{de novo} from a clinical question requires not only specifying a protocol but also coordinating interdependent methodological decisions, assessing whether the available data support the intended causal contrast, and implementing the corresponding statistical analysis as well as robustness checks. However, no existing AI system supports the end-to-end design and execution of target trial emulations in an end-to-end workflow.

\begin{figure}[H]
\centering
\includegraphics[width=.97\linewidth]{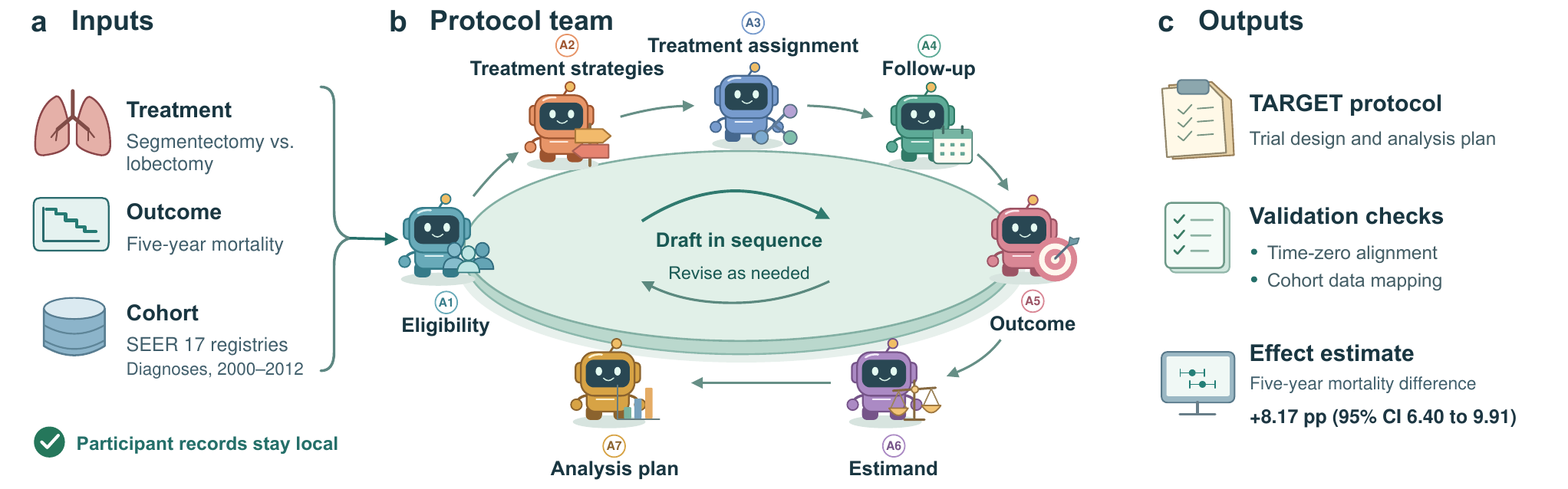}
\caption{\textbf{Overview of \TrialCopilot{} for automated target trial emulation} \TrialCopilot{} automates the \emph{de novo} design and execution of target trial emulations (TTEs). \textbf{a},~Through a chat interface, investigators specify a treatment comparison and an outcome of interest and provide a real-world dataset. \TrialCopilot{} profiles the data locally to assess the available variables, patient population, and data completeness. \textbf{b},~\TrialCopilot{} consists of seven specialized agents that jointly develop and refine the target trial protocol based on established methodological principles. The agents coordinate interdependent design and analysis decisions and assess whether the available data support the intended causal contrast. Human-in-the-loop oversight allows investigators to review and revise individual methodological decisions. \textbf{c},~\TrialCopilot{} executes the statistical analysis and returns the study protocol, executable analysis code, methodological diagnostics, and treatment effect estimates with confidence intervals. All patient-level computations are performed locally to protect data privacy. The workflow is illustrated using a comparison of segmentectomy versus lobectomy in patients with lung cancer based on SEER data.}
\label{fig:framework}
\end{figure}

Here, we introduce \TrialCopilot{}, an agentic AI system for the end-to-end design and execution of TTEs (see Figure~\ref{fig:framework}). \TrialCopilot{} consists of seven specialized agents that, given a treatment comparison and an outcome of interest, develop executable study protocols following established methodological principles for TTE. To promote methodological rigor and transparency, \TrialCopilot{} documents design and analysis decisions in accordance with the the Transparent Reporting of Observational Studies Emulating a Target Trial (TARGET) guideline \cite{hernan2016target,cashin2025targetstatement}. \TrialCopilot{} provides executable analysis code that investigators can independently inspect and verify. Further, \TrialCopilot{} allows for human-in-the-loop oversight, so that investigators can review and revise methodological decisions through the workflow. Importantly, allall patient-level computations are performed locally to protect data privacy. We evaluate \TrialCopilot{} in two clinical applications using data from the Surveillance, Epidemiology, and End Results (SEER) program, where we reconstruct a published emulation of treatment sequencing in extremity osteosarcoma and where we further design a new comparison of segmentectomy versus lobectomy in lung cancer.

\section{Results}

\begin{figure}[htp]
\centering
\begingroup
\sffamily\footnotesize\singlespacing
\setlength{\tabcolsep}{0pt}
\resizebox{.8\linewidth}{!}{%
\begin{tabular}{@{}l@{\hspace{.04\linewidth}}l@{}}
\textbf{a} & \textbf{d} \\[2pt]
\includegraphics[width=.48\linewidth]{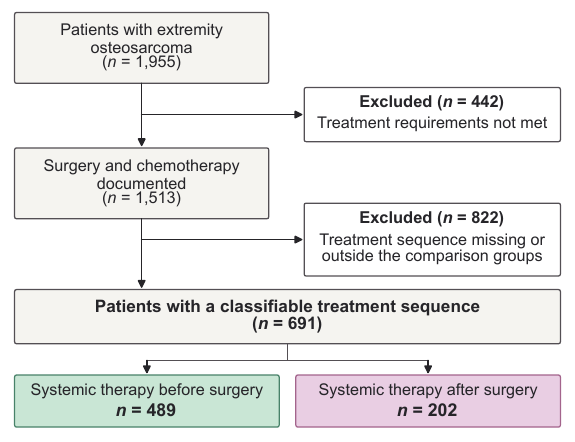} &
\includegraphics[width=.48\linewidth]{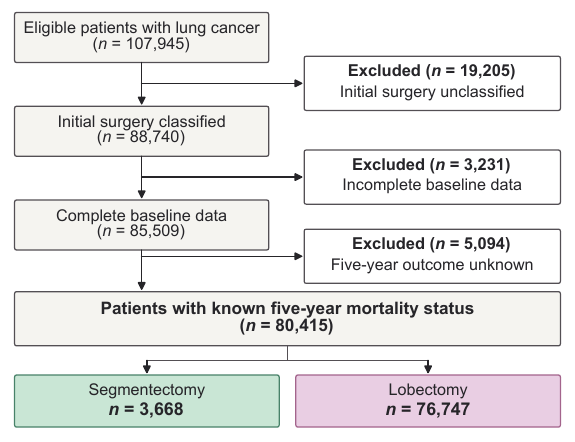} \\[6pt]
\textbf{b} & \textbf{e} \\[2pt]
\includegraphics[width=.48\linewidth]{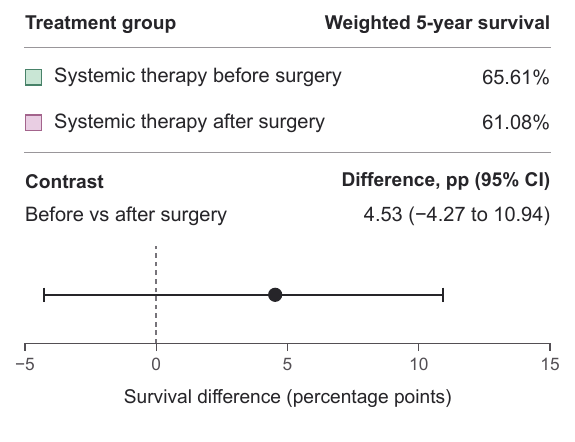} &
\includegraphics[width=.48\linewidth]{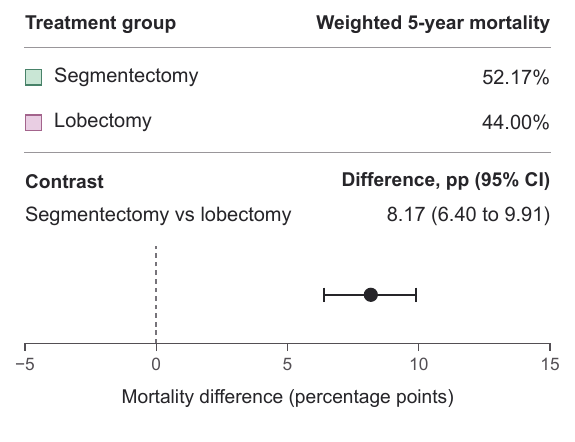} \\[6pt]
\textbf{c} & \textbf{f} \\[2pt]
\includegraphics[width=.48\linewidth]{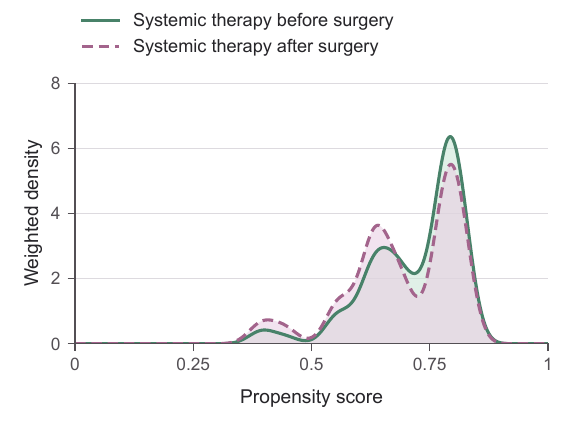} &
\includegraphics[width=.48\linewidth]{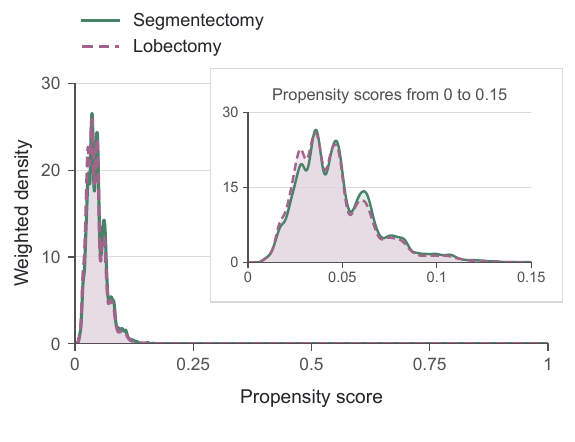} \\
\end{tabular}%
}
\endgroup
\caption{\textbf{Results for two clinical applications of \TrialCopilot{}.} Shown are the outputs generated by \TrialCopilot{} for cohort selection, estimated treatment contrasts,
and propensity score distributions for the two clinical applications. \textbf{a--c},~Comparison of systemic therapy before versus after surgery for extremity osteosarcoma. \textbf{d--f},~Comparison of segmentectomy versus lobectomy for lung cancer. \textbf{a,d},~Patient selection and exclusions. \textbf{b,e},~Estimated differences in five-year overall
survival (\textbf{b}) and all-cause mortality (\textbf{e}), expressed in percentage points (pp), with 95\% confidence intervals (CIs). \textbf{c,f},~Propensity score distributions after inverse probability weighting (IPW). The inset in \textbf{f} shows scores from 0 to 0.15.}
\label{fig:seer-applications}
\end{figure}

\subsection{Overview of TargetCopilot}

\TrialCopilot{} allows investigators specify their clinical question through a chat interface by specifying a treatment comparison and an outcome of interest together with a real-world dataset as input (Fig.~\ref{fig:framework}). \TrialCopilot{} consists of seven specialized agents, where each is responsible for one of the seven protocol components of the target trial framework \cite{hernan2016target}. The agents jointly develop and refine the target trial protocol \emph{de novo} based on established methodological principles. In particular, the agents map clinical definitions to available variables, coordinate interdependent methodological decisions, and assess whether the available data support the intended causal contrast. For example, the agents check whether eligibility, treatment assignment, and the start of follow-up align at a common time zero.

Based on the target trial protocol, \TrialCopilot{} navigates the methodological decisions required to translate a clinical question into an appropriate statistical analysis. Depending on the treatment strategies, the causal contrast of interest, and the structure of the available data, \TrialCopilot{} selects from a range of statistical methods and specifies their implementation. Supported methods by \TrialCopilot{} include, for example, inverse probability weighting (IPW) for estimating observational analogues of intention-to-treat (ITT) effects \cite{hernan2016target,austinStuart2015weighting}, weighted Kaplan--Meier curves for descriptive survival comparisons, and G-estimation of structural nested mean models (SNMMs) for estimating per-protocol effects in the presence of time-varying confounding \cite{hernanRobinsWhatIf,murrayCausalSurvivalAnalysis2021}. For each, \TrialCopilot{} assesses the data requirements and identifying assumptions of the selected method and revisits the study design if the available data do not support the intended causal contrast.

To protect data privacy, all patient-level computations are performed locally on the investigator's device, from initial data profiling to treatment effect estimation. No patient-level data are transmitted to the AI agents. Instead, the agents receive only metadata describing the structure and content of the dataset, codebooks, and aggregate data summaries.
Given the methodological complexity of TTEs, \TrialCopilot{} supports human-in-the-loop oversight, thus allowing investigators to review and revise individual methodological decisions before executing the analysis.

\TrialCopilot{} returns the study protocol, executable analysis code, and effect estimates with confidence intervals (CIs), along with a systematic study report detailing cohort selection, treatment overlap, and covariate balance. To assess the robustness of effect estimates, \TrialCopilot{} can run prespecified sensitivity analyses\cite{brown2024quantitative} for unmeasured confounding or outcome misclassification and evaluate negative control outcomes\cite{lipsitch2010negative} when suitable data are available. The completed TARGET reporting checklists\cite{cashin2025targetstatement} are provided in Supplement~\ref{app:target-osteo} and~\ref{app:target-lung}. Investigators can trace individual methodological decisions from the study protocol to their implementation in the analysis code.

We evaluated \TrialCopilot{} in two clinical applications using RWE from 17 population-based cancer registries in the United States (US) that participate in the SEER Program. First, we assessed the ability of \TrialCopilot{} to reconstruct a published TTE \citep{zhong2026osteosarcoma} comparing five-year overall survival with chemotherapy before versus after surgery in patients with extremity osteosarcoma. Second, we assessed the ability to design a TTE \emph{de novo}. To this end, we compared segmentectomy versus lobectomy in patients with lung cancer, with five-year overall survival as the outcome\citep{dai2016lungresection}. Table~\ref{tab:TrialCopilot-protocols} summarizes the study protocols implemented by \TrialCopilot{} in both applications. Baseline characteristics for both study populations are presented in Tables~\ref{tab:baseline-osteosarcoma} and~\ref{tab:baseline-lung}, respectively.

\begin{table}[!htbp]
\onehalfspacing\footnotesize
\captionsetup{position=top,justification=raggedright,singlelinecheck=false,labelsep=period}
\caption{Target trial protocols as implemented in the two clinical applications. Each row corresponds to one of the seven protocol components described by Hernán and Robins\cite{hernan2016target}. Abbreviation: IPW, inverse probability weighting; T0, time zero.}
\label{tab:TrialCopilot-protocols}
\arrayrulecolor{black}
\begin{tabularx}{\linewidth}{|>{\raggedright\arraybackslash}p{.19\linewidth}|*{2}{>{\raggedright\arraybackslash}X|}}
\hline
\textbf{Protocol component} & \textbf{Extremity osteosarcoma} & \textbf{Lung cancer resection} \tabularnewline
\hline
\rowcolor[gray]{0.94}
Eligibility criteria & Primary extremity osteosarcoma diagnosed in 2007–2017; receipt of both treatments and documented treatment sequence and survival follow-up &  Primary lung or bronchus cancer diagnosed in 2000–2012; receipt of either surgical procedure One malignant lung or bronchus primary per patient, 2000--2012, with a classifiable operation, complete adjustment variables and a known five-year outcome\tabularnewline[3pt]
Treatment strategies & Systemic therapy before versus after primary-site surgery in patients who received both treatments & Initial segmentectomy (registry code 22) versus lobectomy-related procedures (codes 30 or 33) \tabularnewline[3pt]
\rowcolor[gray]{0.94}
Treatment assignment & Observed order of treatment, ascertainable after both treatments & Recorded initial operation, regardless of subsequent care \tabularnewline[3pt]
T0 and follow-up & From diagnosis to five years. Censoring at last contact for patients last known to be alive earlier & From diagnosis to five years. Diagnosis year served as a proxy for the treatment decision. Patients with unresolved outcomes were excluded \tabularnewline[3pt]
\rowcolor[gray]{0.94}
Outcome & Overall survival at five years & Death from any cause before 60 completed months \tabularnewline[3pt]
Contrast of interest & Five-year survival difference by observed sequence (preoperative minus postoperative therapy) & Five-year mortality difference by initial operation (segmentectomy minus lobectomy) \tabularnewline[3pt]
\rowcolor[gray]{0.94}
Statistical analysis & Kaplan--Meier survival curves estimated with IPW & Mortality risks estimated with IPW among patients with observed five-year outcomes \tabularnewline[3pt]
\hline
\end{tabularx}
\end{table}

\clearpage
\subsection{\TrialCopilot{} can reconstruct previously published target trial emulations}\label{res:osteo}

To evaluate the ability of \TrialCopilot{} to reconstruct a previously published TTE, we followed the study by Zhong et al. \cite{zhong2026osteosarcoma}, which compared chemotherapy before planned surgery with surgery followed by planned chemotherapy in patients with extremity osteosarcoma (Fig.~\ref{fig:seer-applications}a-c). We provided \TrialCopilot{} with the treatment comparison and overall survival as the outcome of interest.

\textbf{Data.} For this application, we used SEER data\cite{seer2025research17} comprising 1,964 tumor records from 1,955 patients with malignant primary extremity osteosarcoma diagnosed between 2007 and 2017. Among 1,513 patients with documented surgery and chemotherapy, 489 received systemic therapy before surgery and 202 received systemic therapy after surgery. The remaining 822 patients had missing treatment sequence information or a sequence outside these two groups (Fig.~\ref{fig:seer-applications}a). Table~\ref{tab:baseline-osteosarcoma} summarizes baseline characteristics of the 691 patients with a classifiable treatment sequence.

\begin{table}[!htbp]
\onehalfspacing\footnotesize
\captionsetup{position=top,justification=raggedright,singlelinecheck=false,labelsep=period}
\caption{Baseline characteristics by timing of systemic therapy in patients with extremity osteosarcoma.}
\label{tab:baseline-osteosarcoma}
\arrayrulecolor{black}
\setlength{\tabcolsep}{3pt}
\renewcommand{\arraystretch}{1.2}
\begin{tabularx}{\linewidth}{|>{\raggedright\arraybackslash}X|*{4}{>{\raggedleft\arraybackslash}p{.151\linewidth}|}}
\hline
 & \multicolumn{2}{c|}{\textbf{Before surgery} ($n = 489$)} & \multicolumn{2}{c|}{\textbf{After surgery} ($n = 202$)} \tabularnewline
\cline{2-5}
\textbf{Characteristic} & \textbf{Observed} & \textbf{Weighted} & \textbf{Observed} & \textbf{Weighted} \tabularnewline
\hline
\rowcolor[gray]{0.94}
\textbf{Age at diagnosis, years} & & & & \tabularnewline
\hangindent=0.7em\hspace*{0.7em}$<10$ & 65 (13.3\%) & 12.9\% & 9 (4.5\%) & 5.3\% \tabularnewline
\rowcolor[gray]{0.94}
\hangindent=0.7em\hspace*{0.7em}10--19 & 255 (52.1\%) & 46.8\% & 57 (28.2\%) & 42.9\% \tabularnewline
\hangindent=0.7em\hspace*{0.7em}20--39 & 115 (23.5\%) & 25.6\% & 68 (33.7\%) & 30.1\% \tabularnewline
\rowcolor[gray]{0.94}
\hangindent=0.7em\hspace*{0.7em}40--59 & 43 (8.8\%) & 10.8\% & 40 (19.8\%) & 14.5\% \tabularnewline
\hangindent=0.7em\hspace*{0.7em}$\geq 60$ & 11 (2.2\%) & 3.9\% & 28 (13.9\%) & 7.3\% \tabularnewline
\rowcolor[gray]{0.94}
\textbf{Sex} & & & & \tabularnewline
\hangindent=0.7em\hspace*{0.7em}Female & 217 (44.4\%) & 43.3\% & 77 (38.1\%) & 41.0\% \tabularnewline
\rowcolor[gray]{0.94}
\hangindent=0.7em\hspace*{0.7em}Male & 272 (55.6\%) & 56.7\% & 125 (61.9\%) & 59.0\% \tabularnewline
\textbf{Year of diagnosis} & 2012 (2009--2014) & 2012 (2009--2014) & 2012 (2009--2014) & 2012 (2009--2014) \tabularnewline
\rowcolor[gray]{0.94}
\textbf{Extremity subsite} & & & & \tabularnewline
\hangindent=0.7em\hspace*{0.7em}Upper limb & 72 (14.7\%) & 15.0\% & 30 (14.9\%) & 16.5\% \tabularnewline
\rowcolor[gray]{0.94}
\hangindent=0.7em\hspace*{0.7em}Lower limb & 416 (85.1\%) & 84.9\% & 172 (85.1\%) & 83.5\% \tabularnewline
\hangindent=0.7em\hspace*{0.7em}Overlapping or unspecified limb subsite & 1 (0.2\%) & 0.2\% & 0 (0.0\%) & 0.0\% \tabularnewline
\hline
\end{tabularx}
\par\smallskip
\begin{minipage}{\linewidth}
\singlespacing\fontsize{9}{11}\selectfont\raggedright
For categorical variables, observed values are counts (percentages) and weighted values are within-group percentages after inverse probability weighting. Year of diagnosis is reported as the median (interquartile range).
\end{minipage}
\end{table}

\textbf{Study protocol.} \TrialCopilot{} specified a study protocol comparing five-year overall survival by observed treatment sequence among patients who received both treatments (Table~\ref{tab:TrialCopilot-protocols}). For the statistical analysis, \TrialCopilot{} selected inverse probability weighting (IPW) in combination with weighted Kaplan--Meier curves (Fig.~\ref{fig:app-osteo-6}), with follow-up starting at diagnosis and right-censoring at last contact for patients last known to be alive before month 60. The propensity score model included age group, sex, diagnosis year, and extremity subsite (see Figs.~\ref{fig:seer-applications}c; Fig.~\ref{fig:app-osteo-3} for overlap and Fig.~\ref{fig:app-osteo-4} for calibration). Importantly, \TrialCopilot{} excluded tumor size and metastatic status from the adjustment set because the registry did not consistently establish whether these variables had been measured before treatment initiation.

\textbf{Results.} Among the 691 patients included in the analysis, weighted five-year overall survival was 65.61\% for systemic therapy before surgery and 61.08\% for systemic therapy after surgery, corresponding to a difference of +4.53 percentage points (pp) (95\% CI: $-4.27$ to 10.94, Fig.~\ref{fig:seer-applications}b). Weighting improved covariate balance (Fig.~\ref{fig:app-osteo-5}). For example, the difference in the proportion of patients aged 60 years or older decreased from 2.2\% versus 13.9\% to 3.9\% versus 7.3\%, although absolute standardized mean differences (SMDs) remained above 0.10 for both the 40--59 and the 60-or-older age groups (Table~\ref{tab:baseline-osteosarcoma}).

\textbf{Comparison.} In an analysis of 121 patients using propensity score matching, Zhong et al. \cite{zhong2026osteosarcoma} reported five-year overall survival of 77.7\% with chemotherapy first and 61.3\% with surgery first, a difference of +16.4~pp (95\% CI: $-2.7$ to 34.7). The corresponding differences were +3.3~pp (95\% CI: $-10.4$ to 16.9) in the corresponding intention-to-treat (ITT) analysis and +1.5~pp (95\% CI: $-11.8$ to 14.4) in the weighted full-cohort ITT analysis. The original paper did not report CIs for the differences in five-year overall survival; we thus reconstructed standard errors on the log scale from the published group-specific 95\% CIs. For each comparison, we calculated a conservative approximate 95\% CI for the difference by subtracting opposite bounds of the two Bonferroni-adjusted 97.5\% survival intervals. All three point estimates favored chemotherapy first, as did the \TrialCopilot{} estimate. Both ITT estimates fell within the 95\% CI for the \TrialCopilot{} estimate, whereas the estimate obtained using propensity score matching alone exceeded the upper bound.

The study protocols differed in several methodological aspects, including the definition of the study population and the selection of adjustment variables. In particular, \TrialCopilot restricted the analysis to patients who received both treatments, whereas the published ITT analyses assigned treatment strategies at diagnosis. Furthermore, the published study adjusted for tumor size and metastatic status, whereas \TrialCopilot excluded these variables because their timing relative to treatment initiation could not be established. This illustrates an important methodological trade-off between adjusting for potential confounders and avoiding post-treatment adjustment bias, which was explicitly documented by \TrialCopilot. Through human-in-the-loop oversight, investigators can revisit such methodological decisions and rerun the analysis under alternative specifications.

The published study estimated a five-year survival difference of +16.4~pp (95\% CI: $-2.7$ to 34.7) in 121 matched pairs. When strategies were assigned at diagnosis with a 90-day initiation window, the difference was +3.3~pp (95\% CI: $-10.4$ to 16.9) in the matched ITT analysis and +1.5~pp (95\% CI: $-11.8$ to 14.4) in the weighted full-cohort ITT analysis\citep{zhong2026osteosarcoma}. All point estimates favored chemotherapy first. \TrialCopilot{} recovered the direction of the comparison, but conditioning on receipt of both treatments excluded patients who died before the second treatment and changed the population to which the estimate applies. Furthermore, the reference study adjusted for tumor size and metastatic status. Target Trial Copilot excluded both variables from the propensity score model because the registry did not consistently establish whether they had been assessed before treatment initiation. This is an important decision tradeoff between including potential confounders vs. potentially introducing post-treatment adjustment bias and was also flagged by our \TrialCopilot{} protocol. This is a good example of where our human-in-the-loop approach could also change the decision to include these variables and rerun the analysis more similar to the decisions of the existing study.

\subsection{\TrialCopilot{} can design and execute target trial emulations \emph{de~novo}}\label{res:lung}

\textbf{Task.} To evaluate the ability of \TrialCopilot{} to design and execute a TTE \emph{de novo}, we specified segmentectomy versus lobectomy in patients with lung cancer as the treatment comparison and overall survival as the outcome of interest.

\textbf{Data.} For this application, we used SEER data\cite{seer2026research17} from patients diagnosed with malignant primary lung or bronchus cancer between 2000 and 2012. Of 107,945 patients meeting baseline eligibility criteria, 88,740 had a classifiable operation, of whom 85,509 had complete information on the adjustment variables (Fig.~\ref{fig:seer-applications}d).

\textbf{Study protocol.} \TrialCopilot{} produced a study protocol comparing five-year all-cause mortality following segmentectomy versus lobectomy, regardless of subsequent treatment (Table~\ref{tab:TrialCopilot-protocols}). The protocol included a broad surgical cohort across tumor sizes and stages. Follow-up began at diagnosis because individual operation dates were unavailable. For the statistical analysis, \TrialCopilot{} selected IPW to adjust for measured differences between the treatment groups. The propensity score model included age, sex, race or origin, diagnosis year, primary site, laterality, histology, and tumor size (see Figs.~\ref{fig:seer-applications}f and \ref{fig:app-lung-3} for overlap and Fig.~\ref{fig:app-lung-4} for calibration). \TrialCopilot{} excluded nodal counts, derived stage, and grade from the adjustment set because these variables could depend on the operation, and documented uncertainty regarding the timing of tumor size measurements.

\TrialCopilot{} targeted the difference in five-year all-cause mortality by initial operation, regardless of subsequent treatment. Follow-up began at diagnosis. The diagnosis year served as a proxy for the treatment decision because individual operation dates were unavailable. The propensity model included age, sex, race or origin, diagnosis year, primary site, laterality, histology and tumor size. The agents excluded nodal counts, derived stage and grade because these could depend on the operation. The timing of the tumor size used in the model was also uncertain.

\textbf{Results.} Among the 85,509 patients with complete adjustment variables, five-year vital status remained unresolved for 5,094 patients (6.0\%). The analysis thus included 80,415 patients, of whom 3,668 underwent segmentectomy and 76,747 underwent lobectomy. Table~\ref{tab:baseline-lung} shows baseline characteristics by initial surgical procedure (see Fig.~\ref{fig:app-lung-5} for covariate balance). Weighted five-year mortality was 52.17\% after segmentectomy and 44.00\% after lobectomy, corresponding to an absolute risk difference (RD) of +8.17~pp (95\% CI: 6.40 to 9.91, Fig.~\ref{fig:seer-applications}e). After weighting, the effective sample size (ESS) was 3,004 for segmentectomy and 76,709 for lobectomy (Fig.~\ref{fig:app-lung-6}). See Fig.~\ref{fig:app-lung-7} for calibration in held-out data and Fig.~\ref{fig:app-lung-8} for Shapley additive explanations (SHAP)\cite{lundberg2017unified} of predicted mortality differences.

\begin{table}[!htbp]
\onehalfspacing\footnotesize
\captionsetup{position=top,justification=raggedright,singlelinecheck=false,labelsep=period}
\caption{Baseline characteristics by initial surgical procedure in patients with lung cancer.}
\label{tab:baseline-lung}
\arrayrulecolor{black}
\setlength{\tabcolsep}{3pt}
\renewcommand{\arraystretch}{0.97}
\begin{tabularx}{\linewidth}{|>{\raggedright\arraybackslash}X|*{4}{>{\raggedleft\arraybackslash}p{.151\linewidth}|}}
\hline
 & \multicolumn{2}{c|}{\textbf{Segmentectomy} ($n = 3{,}668$)} & \multicolumn{2}{c|}{\textbf{Lobectomy} ($n = 76{,}747$)} \tabularnewline
\cline{2-5}
\textbf{Characteristic} & \textbf{Observed} & \textbf{Weighted} & \textbf{Observed} & \textbf{Weighted} \tabularnewline
\hline
\rowcolor[gray]{0.94}
\textbf{Age at diagnosis, years} & 70 (63--77) & 69 (61--75) & 68 (61--75) & 68 (61--75) \tabularnewline
\textbf{Sex} & & & & \tabularnewline
\rowcolor[gray]{0.94}
\hangindent=0.7em\hspace*{0.7em}Male & 1,650 (45.0\%) & 48.9\% & 37,745 (49.2\%) & 49.0\% \tabularnewline
\hangindent=0.7em\hspace*{0.7em}Female & 2,018 (55.0\%) & 51.1\% & 39,002 (50.8\%) & 51.0\% \tabularnewline
\rowcolor[gray]{0.94}
\textbf{Race and ethnicity} & & & & \tabularnewline
\hangindent=0.7em\hspace*{0.7em}Non-Hispanic White & 3,042 (82.9\%) & 81.0\% & 62,469 (81.4\%) & 81.5\% \tabularnewline
\rowcolor[gray]{0.94}
\hangindent=0.7em\hspace*{0.7em}Non-Hispanic Black & 287 (7.8\%) & 7.9\% & 5,817 (7.6\%) & 7.6\% \tabularnewline
\hangindent=0.7em\hspace*{0.7em}Non-Hispanic American Indian or Alaska Native & 11 (0.3\%) & 0.3\% & 289 (0.4\%) & 0.4\% \tabularnewline
\rowcolor[gray]{0.94}
\hangindent=0.7em\hspace*{0.7em}Non-Hispanic Asian or Pacific Islander & 159 (4.3\%) & 5.8\% & 4,359 (5.7\%) & 5.6\% \tabularnewline
\hangindent=0.7em\hspace*{0.7em}Hispanic, any race & 169 (4.6\%) & 5.0\% & 3,813 (5.0\%) & 5.0\% \tabularnewline
\rowcolor[gray]{0.94}
\textbf{Year of diagnosis} & 2007 (2004--2010) & 2006 (2003--2009) & 2007 (2003--2009) & 2007 (2003--2009) \tabularnewline
\textbf{Primary site} & & & & \tabularnewline
\rowcolor[gray]{0.94}
\hangindent=0.7em\hspace*{0.7em}Main bronchus (C34.0) & 11 (0.3\%) & 0.2\% & 240 (0.3\%) & 0.3\% \tabularnewline
\hangindent=0.7em\hspace*{0.7em}Upper lobe (C34.1) & 2,182 (59.5\%) & 59.9\% & 45,386 (59.1\%) & 59.1\% \tabularnewline
\rowcolor[gray]{0.94}
\hangindent=0.7em\hspace*{0.7em}Middle lobe (C34.2) & 98 (2.7\%) & 4.9\% & 4,540 (5.9\%) & 5.8\% \tabularnewline
\hangindent=0.7em\hspace*{0.7em}Lower lobe (C34.3) & 1,276 (34.8\%) & 32.5\% & 24,821 (32.3\%) & 32.4\% \tabularnewline
\rowcolor[gray]{0.94}
\hangindent=0.7em\hspace*{0.7em}Overlapping lesion (C34.8) & 30 (0.8\%) & 1.2\% & 926 (1.2\%) & 1.2\% \tabularnewline
\hangindent=0.7em\hspace*{0.7em}Lung, unspecified (C34.9) & 71 (1.9\%) & 1.3\% & 834 (1.1\%) & 1.1\% \tabularnewline
\rowcolor[gray]{0.94}
\textbf{Laterality} & & & & \tabularnewline
\hangindent=0.7em\hspace*{0.7em}Not a paired site & 0 (0.0\%) & 0.0\% & 4 (0.0\%) & 0.0\% \tabularnewline
\rowcolor[gray]{0.94}
\hangindent=0.7em\hspace*{0.7em}Right & 1,833 (50.0\%) & 58.6\% & 45,681 (59.5\%) & 59.1\% \tabularnewline
\hangindent=0.7em\hspace*{0.7em}Left & 1,833 (50.0\%) & 41.4\% & 31,033 (40.4\%) & 40.8\% \tabularnewline
\rowcolor[gray]{0.94}
\hangindent=0.7em\hspace*{0.7em}Unilateral, side unspecified & 1 (0.0\%) & 0.0\% & 13 (0.0\%) & 0.0\% \tabularnewline
\hangindent=0.7em\hspace*{0.7em}Bilateral, single primary & 1 (0.0\%) & 0.0\% & 16 (0.0\%) & 0.0\% \tabularnewline
\rowcolor[gray]{0.94}
\textbf{Histology (ICD-O-3)} & & & & \tabularnewline
\hangindent=0.7em\hspace*{0.7em}Adenocarcinoma (8140) & 1,356 (37.0\%) & 39.6\% & 29,624 (38.6\%) & 38.5\% \tabularnewline
\rowcolor[gray]{0.94}
\hangindent=0.7em\hspace*{0.7em}Squamous cell carcinoma (8070) & 742 (20.2\%) & 21.2\% & 16,836 (21.9\%) & 21.9\% \tabularnewline
\hangindent=0.7em\hspace*{0.7em}Bronchioloalveolar carcinoma (8250) & 292 (8.0\%) & 7.2\% & 5,647 (7.4\%) & 7.4\% \tabularnewline
\rowcolor[gray]{0.94}
\hangindent=0.7em\hspace*{0.7em}Non-small cell carcinoma (8046) & 135 (3.7\%) & 4.2\% & 3,213 (4.2\%) & 4.2\% \tabularnewline
\hangindent=0.7em\hspace*{0.7em}Other histologies (130 types) & 1,143 (31.2\%) & 27.8\% & 21,427 (27.9\%) & 28.0\% \tabularnewline
\rowcolor[gray]{0.94}
\textbf{Tumor size, SEER recode} & 20 (15--30) & 25 (18--35) & 27 (20--40) & 27 (19--40) \tabularnewline
\hline
\end{tabularx}
\par\smallskip
\begin{minipage}{\linewidth}
\singlespacing\fontsize{9}{11}\selectfont\raggedright
For categorical variables, observed values are counts (percentages) and weighted values are within-group percentages after inverse probability weighting. Age, year of diagnosis and tumor size are reported as medians (interquartile ranges) on the recorded scale before imputation. Age is top-coded at 85 years. ICD-O-3 denotes the International Classification of Diseases for Oncology, third edition.
\end{minipage}
\end{table}

\textbf{Comparison.} As this TTE was designed \emph{de novo}, no directly comparable published study was available. However, Dai et al.~\cite{dai2016lungresection} examined the same surgical procedures in a more restricted population of patients with small, node-negative non-small-cell lung cancers. With lobectomy as the reference, the authors reported adjusted mortality hazard ratios (HRs) of 1.39 for tumors up to 1~cm and 1.22 for tumors larger than 1~cm and up to 2~cm. The estimate obtained by \TrialCopilot{} was directionally consistent with both estimates from the published study. However, given the differences in study populations and effect measures, this agreement should be interpreted with caution and only provides contextual support.

\clearpage
\section{Discussion}\label{sec:tc-discussion}

In this study, we introduced \TrialCopilot{}, an agentic AI system for the end-to-end design and execution of target trial emulations using real-world data. Across two clinical applications, we demonstrated how \TrialCopilot{} can reconstruct a published study and design a target trial emulation \emph{de novo} from a clinical question.
In both applications, \TrialCopilot{} translated clinical questions into executable study protocols, implemented the corresponding statistical analyses, and documented methodological decisions and study results in accordance with established reporting standards for TTE. The estimated treatment effects were broadly consistent with published findings. Importantly, \TrialCopilot{} is auditable throughout the entire workflow, from the specification of the target trial protocol to the implementation of the statistical analysis and the reporting of study results.

\TrialCopilot addresses several challenges that investigators face when conducting TTEs in practice. Designing and executing a rigorous TTE is a complex and time-consuming process, as investigators must make a series of interdependent methodological decisions that require both clinical and statistical expertise. Even with established methodological guidance, translating these principles into practice remains challenging. For example, a recent review of 237 TTEs found that 36 studies inappropriately used postbaseline information to determine eligibility, and 103 studies omitted at least one of the seven target trial protocol components from their reports \cite{ren2026design}. Moreover, even when investigators address the same research question using the same dataset, differences in model specification can substantially affect the estimated treatment effect \cite{bertran2026many}. \TrialCopilot supports investigators in systematically making and coordinating such methodological decisions. For example, changing the start of follow-up automatically prompts the agents to reassess which measurements qualify as baseline covariates and can thus be considered for confounding adjustment. Investigators can then assess whether the available covariates adequately capture the factors that influenced treatment decisions. Beyond designing new TTEs, another potential application of \TrialCopilot{} is the systematic reproduction of published studies. This is particularly relevant given that the REPEAT initiative found substantial discrepancies for a subset of 150 published real-world evidence studies despite using the same healthcare databases and following the reported methods \cite{wangReproducibilityRealworldEvidence2022}. By facilitating the reproduction of existing analyses, \TrialCopilot{} could help identify sources of discrepancies and assess the robustness of published findings to alternative methodological specifications.

Our work further contributes to the emerging literature on agentic AI, where previous studies have explored the use of AI to automate complex scientific workflows, including computational experiments, reproducibility assessments, and quantitative evidence synthesis \cite{lu2026scientist,holtdirk2026reproducibility,taherinezhad2026autosynthesis}. In clinical research, recent studies have used AI, for example, to support the design of RCTs, retrieve existing trial protocols, and define protocols for published trials \cite{wang2023autotrial,li2026emulatrx,kauffman2026agentic}. \TrialCopilot{} add by providing an end-to-end agentic system for design and execution of TTEs \emph{de novo} from clinical questions, including those for which no existing RCT protocol is available. More generally, \TrialCopilot{} illustrates how multiple specialized AI agents can coordinate interdependent scientific tasks according to established methodological standards while making the resulting research process transparent, auditable, and reproducible.

\TrialCopilot{} has several strengths. (1)~\TrialCopilot{} operationalizes established methodological principles for TTE by explicitly specifying the different components of the target trial protocol and documenting study results in accordance with the TARGET reporting guideline \cite{cashin2025targetstatement}. \TrialCopilot{} supports methodological rigor through automated checks that identify potential inconsistencies, such as misalignment of eligibility, treatment assignment, and the start of follow-up. (2)~\TrialCopilot{} is designed to be auditable and reproducible by documenting methodological decisions and their revisions and providing executable analysis code. This enables human-in-the-loop oversight by allowing investigators to independently verify the statistical implementation and critically assess and revise individual methodological decisions throughout the workflow. (3)~\TrialCopilot{} protects data privacy by performing all patient-level computations locally, without transmitting individual patient records to the AI agents, only information about the data structure and general summary statistics. This ensures compliance with regulatory data protection requirements, such as those under the Health Insurance Portability and Accountability Act (HIPAA) in the US and the General Data Protection Regulation (GDPR) in the European Union.

Several limitations and risks warrant consideration. First, our evaluation was limited to two clinical applications using data from the same cancer registry program. Future work should evaluate TrialCopilot across a broader range of clinical questions, data sources, and study designs, and systematically assess methodological quality against expert-led TTEs. Second, the validity of the resulting estimates remains subject to the limitations of observational data, including, for example, unmeasured confounding and missing information. Even a systematically designed analytical workflow cannot overcome fundamental limitations in causal identification \cite{hernan2016target,hernanRobinsWhatIf}. Nevertheless, by explicitly documenting identifying assumptions and data limitations, TrialCopilot can help investigators, particularly those with limited experience in causal inference, recognize and critically assess these limitations. Third, methodological decisions proposed by AI agents may be erroneous or vary across repeated executions, model configurations, and prompts \cite{bertran2026many}. This inherent limitation of agentic AI underscores the importance of human oversight in identifying and correcting methodological errors. To support such oversight, TrialCopilot incorporates automated checks and diagnostics for, among others, temporal alignment, treatment overlap, and covariate balance, which should lower the barrier to conducting established methodological checks. Fourth, the automation of scientific workflows may amplify existing risks to research integrity, including $p$-hacking, selective reporting, and post hoc modifications of study protocols \cite{luo2026autonomous,huangRewardHackingChallenges2026}. Hence, it is important to follow best practices, including prespecification of study protocols, transparent documentation of protocol revisions, access to executable analysis code, and independent methodological oversight \cite{desaiProcessGuideInferential2024,wangReportingImproveReproducibility2017,cashin2025targetstatement}.

More broadly, agentic AI offers considerable potential to make clinical evidence generation more accessible and scalable. For example, in oncology, evidence on the comparative efficacy and toxicity of second-line treatments is often limited. \TrialCopilot{} could facilitate systematic comparisons of treatment options using real-world data by generating hypotheses and providing initial evidence to guide subsequent clinical studies. However, realizing this potential requires a careful approach, in which clinical and methodological expertise remains important to selecting meaningful treatment comparisons, assessing the plausibility of causal assumptions, ensuring methodological rigor, and evaluating the validity and clinical implications.

\section{Methods}

\subsection{Overview of \TrialCopilot{}}

\TrialCopilot{} is an agentic AI system for the design and execution of TTE. Investigators provide a treatment comparison, an outcome of interest, and a real-world dataset. Optionally, investigators may additionally specify the study population, time horizon, and other clinical requirements. Based on these inputs, \TrialCopilot{} develops the protocol of a hypothetical randomized controlled trial (RCT) and specifies how to emulate it using the available data following the methodological principles for TTEs \cite{hernan2016target,fuTargetTrialEmulation2023,IdealTrialDefining}.

\TrialCopilot{} consists of seven specialized AI agents, each responsible for one of the seven protocol components of the target trial framework\cite{hernan2016target}: (1)~an \emph{eligibility agent} defines the study population; (2)~a \emph{treatment strategy agent} specifies the treatment strategies; (3)~a \emph{treatment assignment agent} specifies treatment assignment and confounding adjustment; (4)~a \emph{follow-up agent} defines the start and duration of follow-up; (5)~an \emph{outcome agent} that defines the outcome and its measurement; (6)~an \emph{estimand agent} specifies the treatment effect of interest and assesses the identification strategy; and (7)~a \emph{statistical analysis agent} that selects appropriate estimators and implements the statistical analysis.

The agents jointly develop the target trial protocol through an iterative process. First, the \emph{estimand agent} formulates a provisional research question. The \emph{eligibility agent}, \emph{treatment strategy agent}, and \emph{outcome agent} then specify the respective protocol components, followed by the \emph{treatment assignment agent} and \emph{follow-up agent}. The \emph{estimand agent} reviews the resulting protocol, and the \emph{statistical analysis agent} proposes an estimator for the intended estimand. The agents can revisit individual protocol components to resolve inconsistencies and coordinate interdependent methodological decisions. Investigators can review and revise these decisions before the statistical analysis is executed.

Each agent receives the current version of the target trial protocol, proposals from the other agents, and relevant passages from the scientific literature. To inform methodological decisions, the agents can consult curated excerpts and summaries of methodological papers, search Europe PubMed Central (Europe PMC) for abstracts and open-access full texts, and search ClinicalTrials.gov for registered clinical trials and linked documents, including trial protocols, statistical analysis plans (SAPs), and guidelines.

\TrialCopilot{} returns the target trial protocol, executable analysis code, effect estimates with confidence intervals (CIs), and methodological diagnostics. Importantly, all patient-level computations are performed locally on the investigator's device to protect patient privacy.

\subsection{Multi-agent framework}

In the following, we describe the methodological responsibilities of each of the seven agents in \TrialCopilot{}.

\subsubsection*{(1) Eligibility agent}

The \emph{eligibility agent} defines the study population and specifies the inclusion and exclusion criteria, including required clinical history and washout periods. The agent maps the clinical eligibility criteria to the available data and specifies how to handle missing information and document reasons for exclusion following \cite{loudonPRECIS2ToolDesigning2015,kimModernizingEligibilityCriteria2015}.

The agent assesses the timing of eligibility assessment relative to treatment initiation and the start of follow-up. In particular, the agent checks whether the information required to determine eligibility is available at baseline and flags eligibility criteria that rely on postbaseline information. If patients meet the eligibility criteria at multiple time points, the agent specifies a single entry rule or a sequence of trials following \cite{hernan2016target,fuStartingRightAligning2026}.

\subsubsection*{(2) Treatment strategy agent}

The \emph{treatment strategy agent} defines the treatment strategies to be compared and specifies how they can be identified in the available data. Depending on the clinical question, the agent specifies the comparator, treatment initiation, dose, grace period, duration, and permissible treatment changes, including switching and discontinuation.
For active-comparator new-user designs\cite{johnsonIncidentUserDesign2013,lundActiveComparatorNew2015}, the agent assesses whether the choice of comparator and washout period is appropriate for the clinical indication and stage of care.

If an observed treatment history is compatible with multiple treatment strategies, the protocol can assign the patient to one compatible strategy or create a copy of the patient record for each compatible strategy. In the latter case, each copy is censored when the observed treatment history deviates from its assigned strategy. During a grace period \cite{fuStartingRightAligning2026}, an outcome event is attributed to every copy that remains compatible with its assigned strategy.

\subsubsection{(3) Treatment assignment agent}

The \emph{treatment assignment agent} specifies how patients would be assigned to treatment strategies in the target trial and how treatment assignment is emulated using the available observational data.

To assess potential confounding, the agent proposes a directed acyclic graph (DAG) \cite{greenlandCausalDiagramsEpidemiologic1999} that represents the assumed causal relationships between treatment, outcome, and relevant covariates. Based on the DAG, the agent proposes an adjustment set and assesses whether the proposed set leaves backdoor paths open or includes descendants of treatment or variables fixed by eligibility following \cite{vanderweelePrinciplesConfounderSelection2019}. The agent also documents plausible unmeasured confounders.

Importantly, the availability of a variable does not necessarily establish whether the corresponding measurement was made before treatment initiation \cite{wangReproducibilityRealworldEvidence2022,schneeweissGraphicalDepictionLongitudinal2019}. The agent therefore assesses the timing of covariate measurements and flags variables for which baseline measurement cannot be established.

\subsubsection{(4) Follow-up agent}

The \emph{follow-up agent} specifies the start and duration of follow-up, the schedule of observations, the administrative end of follow-up, and the handling of loss to follow-up and competing events.

A key requirement in TTE is that eligibility assessment, treatment assignment, and the start of follow-up are aligned at a common time zero (T0). To check this, the \emph{follow-up agent} assesses this alignment in coordination with the \emph{eligibility agent} and \emph{treatment assignment agent}. The agents identify potential sources of bias, including delayed entry, treatment groups defined using future information, and exclusions based on events occurring after T0. The protocol also specifies how to handle events recorded at the same time as treatment initiation.

\subsubsection{(5) Outcome agent}

The \emph{outcome agent} defines the clinical outcome of interest and specifies how it is measured using the available data. This includes the definition of a qualifying outcome event, the corresponding variables and records, and the evidence supporting the validity of the outcome definition. Where relevant, the agent distinguishes disease onset from the first recorded detection. If the intended clinical outcome cannot be directly measured using the available data, the agent documents this limitation and assesses whether an alternative outcome definition is appropriate. Changes to the outcome definition are reviewed by the \emph{estimand agent} because they may change the treatment effect of interest.

\subsubsection{(6) Estimand agent}

The \emph{estimand agent} specifies the treatment effect of interest, including the target population, treatment strategies, outcome, time horizon, and effect measure, such as a risk difference (RD) or risk ratio (RR). In particular, the agent establishes whether the clinical question is about treatment assignment, treatment initiation regardless of subsequent care, or adherence to a sustained treatment strategy, as these contrasts have different implications for causal identification and the choice of statistical methods\cite{hernanPerProtocolAnalysesPragmatic2017}.

The \emph{estimand agent} further assesses whether the available data and proposed study design support the identification of the intended treatment effect. To this end, the agent considers the identifying assumptions of conditional exchangeability, consistency, positivity, and possible interference between patients.

The \textit{estimand agent} also reviews the consistency of the individual protocol components and the proposed estimator with the intended estimand. Changes to the study population, treatment strategies, outcome definition, or time horizon may change the treatment effect of interest. In such cases, the agent revisits the causal contrast and coordinates the corresponding revisions with the responsible agents.

If the available data do not support the identification of the intended treatment effect, the agent documents the methodological limitations and assesses whether an alternative estimand or a descriptive comparison can be supported by the available data. Any such change is explicitly documented in the protocol. If a necessary step remains infeasible, for example because the available data do not distinguish the treatment strategies, \TrialCopilot{} retains the protocol and documents why an estimate could not be produced.

\subsubsection{(7) Statistical analysis agent}

The \emph{statistical analysis agent} selects an estimator for the contrast specified by the \emph{estimand agent} and determines how to implement the corresponding analysis using the available data. The choice of estimator depends on the treatment strategies, the timing of treatment decisions, the structure of the available data, and the identification assumptions. The responsibilities of the \emph{statistical analysis agent} are (i)~estimator selection, (ii)~cohort construction, (iii)~diagnostic checks, (iv)~uncertainty quantification, (v)~sensitivity analyses, (vi) explainability methods, and (vii)~analysis code and review. We describe each below.

\textbf{(i) Choice of estimator.} Depending on the estimand and the structure of the available data, \TrialCopilot{} supports three approaches: inverse probability weighting for estimating observational analogues of intention-to-treat effects, G-estimation for estimating per-protocol effects, and weighted Kaplan--Meier curves for descriptive survival comparisons:
\begin{itemize}
\item \textit{Intention-to-treat effects.} In an RCT, the intention-to-treat (ITT) effect compares outcomes according to treatment assignment at baseline, regardless of subsequent treatment. When treatment assignment is not recorded in the observational data, the emulation can target an analogue of the ITT effect by comparing patients according to the treatment strategy initiated at the start of follow-up, regardless of subsequent treatment. To adjust for measured baseline confounders, \TrialCopilot{} uses inverse probability weighting (IPW). For binary outcomes observed at a prespecified time horizon, the analysis estimates the weighted risk \cite{hernan2016target,austinStuart2015weighting} in each treatment group and the corresponding treatment contrast.

When follow-up is censored and the data are organized in discrete time intervals, the analysis accounts for treatment through IPW and, if specified in the protocol, for continued observation through inverse probability of censoring weights\cite{coleConstructingInverseProbability2008}. The analysis combines the weighted probabilities of the outcome event and competing death across intervals to estimate cumulative incidence. When the outcome is defined as the first recorded detection in a complete archive, the analysis estimates the risk of a first qualifying record by the prespecified time horizon\cite{hernanRobinsWhatIf,murrayCausalSurvivalAnalysis2021}.

\item \textit{Per-protocol effects.} For per-protocol effects, \TrialCopilot{} supports G-estimation of structural nested mean models (SNMMs)\cite{vansteelandtStructuralNestedModels2014}. For a fully observed binary outcome, the agent assesses whether the assumption of a constant additive treatment effect is justified. When treatment decisions recur during follow-up, the model can allow treatment effects to vary by decision time and prespecified prior history\cite{hernanRobinsWhatIf,murrayCausalSurvivalAnalysis2021}. For longitudinal analyses, the agent specifies the alignment of patient-period records, accounts for monotone loss to follow-up, and retains early outcome events and competing deaths. If the available data do not support the intended estimand, the \textit{statistical analysis agent} returns the proposed analysis to the \textit{estimand agent} for review.

\item \textit{Weighted survival analysis.} \TrialCopilot{} also supports descriptive comparisons of survival according to observed treatment sequences using weighted Kaplan--Meier curves. Each patient is weighted by the inverse of the estimated probability of receiving the observed treatment sequence\cite{coleAdjustedSurvivalCurves2004}. If treatment sequence can only be established among patients who received both treatments, the resulting estimates describe survival in this selected population rather than the causal effect of treatment assignment at baseline.
\end{itemize}

\textbf{(ii) Cohort construction.} The agent specifies how to construct the study cohort from the available data based on the target trial protocol. Depending on the study design, the analysis code generates one record per eligible trial entry or a series of person-period records. During cohort construction, the code checks required clinical history, event ordering, covariate timing, and interval boundaries. When patients can enter the emulated trial more than once, the code retains identifiers for both the patient and the individual trial entry.

\textbf{(iii) Diagnostic checks.} The agent specifies diagnostic checks to assess the appropriateness of the study design and statistical analysis. These include potential missing information in variables used to define eligibility, treatment strategies, confounders, and outcomes. For analyses using IPW, diagnostics include treatment overlap, covariate balance using standardized mean differences (SMDs), weight distributions, and the effective sample size (ESS) in each treatment group\cite{petersenDiagnosingRespondingViolations2012}

\textbf{(iv) Uncertainty quantification.} To quantify statistical uncertainty, \TrialCopilot{} uses participant-level bootstrapping. In each bootstrap sample, the statistical models are refitted and the treatment contrast is re-estimated. All TTE entries including follow-up intervals belonging to the same participant are resampled together. By default, \TrialCopilot{} uses 200 bootstrap replicates and uses the 2.5th and 97.5th percentiles of the bootstrap distribution of the estimated treatment contrast for the 95\% CI.

\textbf{(v) Sensitivity analyses.}  The agent performs sensitivity analyses\cite{cashin2025targetstatement} to assess the robustness of the estimated treatment contrast to methodological assumptions and data limitations. Depending on the study design and available data, these can include assessments of unmeasured confounding\cite{brown2024quantitative,frauen2023sharp}, outcome misclassification\cite{brown2024quantitative}, and the use of negative control outcomes\cite{lipsitch2010negative}.

\textbf{(vi) Explainability methods.}  To explain predicted differences in outcomes, \TrialCopilot{} ranks baseline covariates by their mean absolute interventional SHAP values\cite{lundberg2017unified}. This allows investigators to identify which covariates contribute most to the predicted outcome differences. Importantly, these contributions reflect the predictions of the statistical model and should not be interpreted as causal effects of individual covariates.

\textbf{(vii) Analysis code and review.} The agent selects and configures one of four predefined Python routines. Three implement IPW for fixed-horizon risks, survival outcomes, or the risk of a first qualifying record in a complete archive. The survival routine also supports descriptive comparisons using weighted Kaplan--Meier curves. The fourth implements G-estimation of structural nested mean models. In the browser, these routines use NumPy 2.2.5 and SciPy 1.14.1. Before execution, investigators can review the proposed estimator, model settings, and data mapping and request revisions. The browser provides read-only access to the source code. After execution, investigators can download the code and study-specific analysis plan to reproduce the analysis or test their own code locally.

\subsection{Human-in-the-loop oversight}

\TrialCopilot{} allows investigators to review and revise individual methodological decisions throughout the development of the target trial protocol. In the interactive workflow, investigators review the protocol after three rounds of agent review. Investigators can request three additional rounds of review, revise individual methodological decisions, or release the protocol for statistical analysis once the \textit{estimand agent} has reviewed its consistency and the required checks have passed. Investigators may also accept methodological problems as documented study limitations. For each revision, \TrialCopilot{} creates a linked version of the protocol, documents the rationale for the revision, and records whether investigators had access to effect estimates from an earlier analysis. Revisions to individual protocol components prompt the responsible agents to reassess dependent methodological decisions.
For example, if an investigator can establish that tumor size was measured before treatment initiation, the investigator may request its inclusion in the adjustment set. The \textit{treatment assignment agent} then revisits the adjustment set, the \textit{statistical analysis agent} updates the model specification, and the \textit{estimand agent} reviews the revised protocol before the analysis is rerun.

\subsection{Study outputs}

\TrialCopilot{} returns four main outputs: (1)~the target trial protocol, including the individual methodological decisions, their rationale, and relevant identifying assumptions; (2)~executable analysis code for cohort construction, statistical analysis, and methodological diagnostics; (3)~estimates of the treatment contrast with corresponding CIs; and (4)~a study report documenting cohort selection, diagnostics checks, and study limitations.

To promote transparency and reproducibility, \TrialCopilot{} documents study protocols and results in accordance with the Transparent Reporting of Observational Studies Emulating a Target Trial (TARGET) guideline\cite{cashin2025targetstatement}. For each analysis, \TrialCopilot{} records the protocol version, statistical estimator, effect estimates, uncertainty, and methodological diagnostics. Investigators can trace individual methodological decisions from the target trial protocol to their implementation in the analysis code and independently reproduce the analysis using the same data.

\TrialCopilot{} documents the target trial protocol, statistical analysis, and study results in accordance with the Transparent Reporting of Observational Studies Emulating a Target Trial (TARGET) guideline\cite{cashin2025targetstatement}. For each analysis, \TrialCopilot{} records the protocol version, estimator, effect estimates, uncertainty, and methodological diagnostics. The executable analysis code allows investigators to independently inspect and reproduce the analysis.

\subsection{Implementation of \TrialCopilot{}}

\textit{Data privacy.} To protect patient privacy, \TrialCopilot{} performs all patient-level computations locally on the investigator's device, from initial data profiling to treatment effect estimation. Before the agents develop the target trial protocol, \TrialCopilot{} profiles the dataset locally to identify the available variables, patient population, and data completeness. No individual patient records are transmitted to the AI agents. Instead, the agents receive only dataset documentation (e.g., variable definitions and coding schemes), information about the data structure, and aggregate data summaries. Aggregate patient counts provided to the agents are reported in ranges.

\textit{Large language model.} All seven agents are instantiated using GPT-6 Luna (\texttt{openai/gpt-6-luna}) as the underlying large language model. The model was accessed through the OpenRouter Responses API with memory disabled, using a reasoning effort set to ``medium'', and a maximum output length of 64{,}000 tokens. If a response reaches the token limit, \TrialCopilot{} can retry with a larger budget of up to 128{,}000 output tokens per request.

\textit{Prompt design.} Following established practices in prompt engineering\cite{lin2024effectiveprompts,giray2023promptengineering}, we used role-specific instructions and a predefined output format with the study question, relevant methodological guidance, and prior protocol decisions. The complete prompts for all seven agents are provided in \appref{app:agent-prompts}.

\textit{Implementation details.} \TrialCopilot{} uses Python 3.12 for the backend and JavaScript for the interface. Pyodide 0.28.3 is used to run the statistical analyses locally in the investigator's browser using Python 3.13.2. A custom Python workflow calls the seven agents in a predefined sequence, records their decisions in a shared, versioned protocol, and routes unresolved issues back to the responsible agents for revision. \TrialCopilot{} uses Pydantic to validate the JSON output of each agent against a predefined schema. Additional rules flag entries in fields assigned to other agents and check whether eligibility assessment, treatment assignment, and the start of follow-up share a common time zero. \TrialCopilot{} fits logistic propensity score models using the BFGS optimizer in SciPy 1.14.1. Custom Python code uses NumPy 2.2.5 to compute inverse probability weights, estimate weighted risks and weighted Kaplan--Meier curves, and resample participants for the bootstrap.

\subsection{Evaluation of \TrialCopilot{}}

We evaluated \TrialCopilot{} in two clinical applications using real-world data from 17 population-based cancer registries in the United States participating in the Surveillance, Epidemiology, and End Results (SEER) Program\cite{seer2025research17,seer2026research17}. The two applications were selected to evaluate the ability of \TrialCopilot{} to (1)~reconstruct a previously published TTE and (2)~design and execute a TTE \emph{de novo}.

In the first application, we followed a published TTE by Zhong et al.\cite{zhong2026osteosarcoma}, which compared chemotherapy before versus after planned surgery in patients with extremity osteosarcoma. We provided \TrialCopilot{} with the treatment comparison, overall survival as the outcome of interest, and SEER data for patients diagnosed with extremity osteosarcoma between 2007 and 2017. In the second application, we evaluated the ability of \TrialCopilot{} to design a TTE \emph{de novo} from a clinical question. We specified segmentectomy versus lobectomy in patients with lung cancer as the treatment comparison and overall survival as the outcome of interest. We provided SEER data for patients diagnosed with primary lung or bronchus cancer between 2000 and 2012. In both applications, we further provided the corresponding SEER codebooks, which contained variable labels and definitions of coded values. The agents used this information together with aggregate data summaries to map clinical definitions to registry variables. To explain the predicted difference in five-year mortality between segmentectomy and lobectomy, we ranked the eight baseline covariates by their mean absolute interventional SHAP values\cite{lundberg2017unified} across 640 held-out observations from five folds.

Finally, we qualitatively assessed the generated target trial protocols, estimated treatment contrasts, and methodological diagnostics against established best practices for TTE. In both clinical applications, this assessment indicated that \TrialCopilot successfully implemented key methodological principles for TTE and appropriately documented the limitations of the available data.

\section*{Data availability}\label{sec:tc-data}
Individual-level data were obtained from the Surveillance, Epidemiology, and End Results (SEER) Program of the US National Cancer Institute. Both analyses used SEER Research Data from 17 registries. The osteosarcoma analysis used the \href{https://seer.cancer.gov/data-software/documentation/seerstat/nov2024/}{November 2024 submission} (2000--2022), released in April 2025\cite{seer2025research17}. The lung resection analysis used the \href{https://seer.cancer.gov/data-software/documentation/seerstat/nov2025/}{November 2025 submission} (2000--2023), released in April 2026\cite{seer2026research17}. The SEER Research Data Use Agreement prohibits redistribution of individual-level data. Researchers may request access directly through the SEER Program at \url{https://seer.cancer.gov/data/access.html}.

\section*{Code availability}\label{sec:tc-code}
The \TrialCopilot{} source code, including the code used for both SEER analyses, is available from the corresponding author upon reasonable request.

\section*{Funding}\label{sec:tc-funding}
This work has been supported by the German Federal Ministry of Research, Technology and Space (Grants: 03LWH0181A, 03LWH0181B, 03MT4W04B).

\section*{Author contributions}
Jonas Schröder and Jonas Schweisthal developed the \TrialCopilot{} framework. Jonas Schröder conceived the study, conducted the research and implemented the framework. Jonas Schröder and Stefan Feuerriegel drafted the manuscript and edited it together with Jonas Schweisthal. All authors provided feedback and approved the final manuscript.

\section*{Competing interests}\label{sec:tc-competing}
The authors declare no competing interests.

\bibliography{literature}

\clearpage
\appendix

\newcommand{\appendixentry}[2]{%
  \noindent\hyperref[#1]{\ref*{#1}. #2}\dotfill\pageref*{#1}\par}
\section*{Appendix}
\pdfbookmark[1]{Appendix}{study-reports}
\noindent\textbf{Study figures}\par\medskip
\appendixentry{app:segmentectomy}{Segmentectomy versus lobectomy}
\appendixentry{app:osteosarcoma}{Extremity osteosarcoma}
\medskip\noindent\textbf{Reporting checklists and agent prompts}\par\medskip
\noindent\hyperref[app:target-osteo]{Supplement~\ref*{app:target-osteo}. TARGET checklist for the osteosarcoma reconstruction}\dotfill\pageref*{app:target-osteo}\par
\noindent\hyperref[app:target-lung]{Supplement~\ref*{app:target-lung}. TARGET checklist for the lung resection exploration}\dotfill\pageref*{app:target-lung}\par
\appendixentry{app:agent-prompts}{Prompts for the seven \TrialCopilot{} agents}
\appendixentry{app:study-assessments}{Study-specific methodological assessments}

\begingroup
\renewcommand{\thefigure}{\thesection\arabic{figure}}
\renewcommand{\theHfigure}{study.\thesection.\arabic{figure}}
\newcommand{\studyplot}[3]{%
  \noindent\begin{minipage}{\linewidth}
    \captionsetup{type=figure,font={small,singlespacing},labelfont=bf,position=bottom,skip=6pt}
    \centering
    \includegraphics[width=#1\linewidth]{seer-#2.pdf}
    \caption{#3}\label{fig:app-#2}
  \end{minipage}\par}

\clearpage
\refstepcounter{section}\label{app:segmentectomy}
\section*{Supplement \thesection. Segmentectomy versus lobectomy}
\pdfbookmark[2]{\thesection. Segmentectomy versus lobectomy}{lung-plots}
\setcounter{figure}{0}
\studyplot{1}{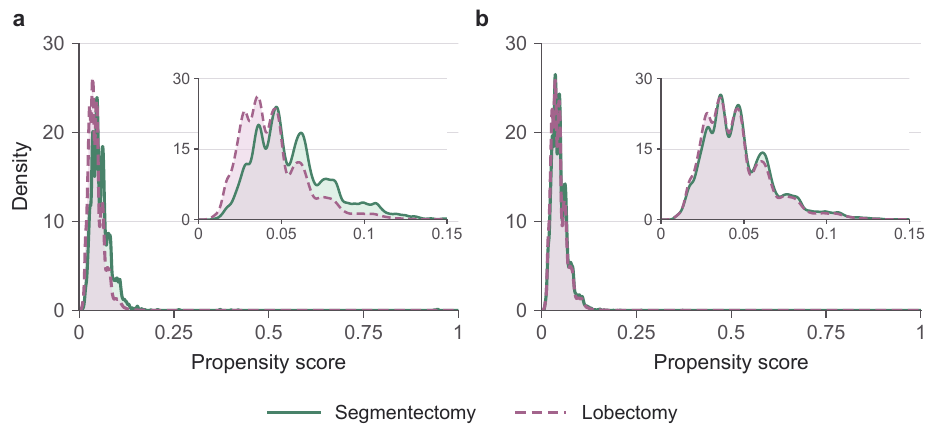}{\textbf{Propensity score overlap before (a) and after (b) weighting.} The solid line shows segmentectomy and the dashed line shows lobectomy. Each curve shows a Gaussian kernel density normalized within its group.}
\vspace{24pt}
\studyplot{.93}{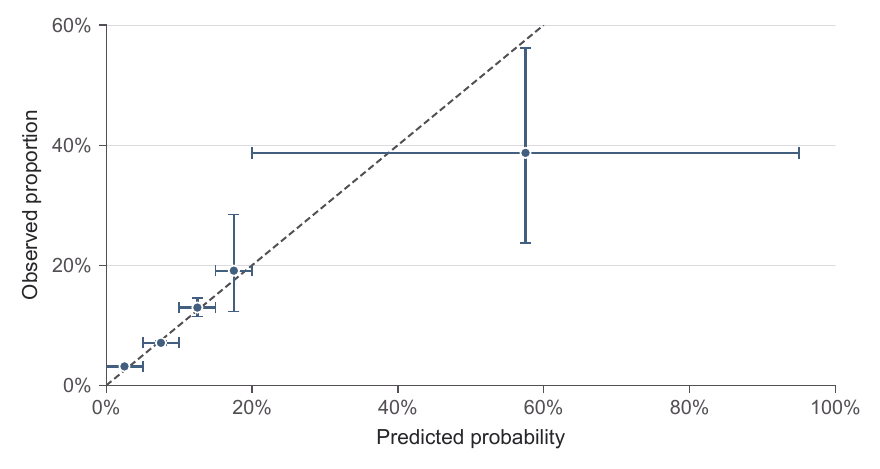}{\textbf{Calibration of the propensity model for segmentectomy.} Points show observed proportions at the midpoints of the score intervals in the full cohort. Horizontal bars span the intervals and vertical bars show 95\% Wilson confidence intervals. The diagonal indicates perfect calibration.}

\clearpage
\studyplot{1}{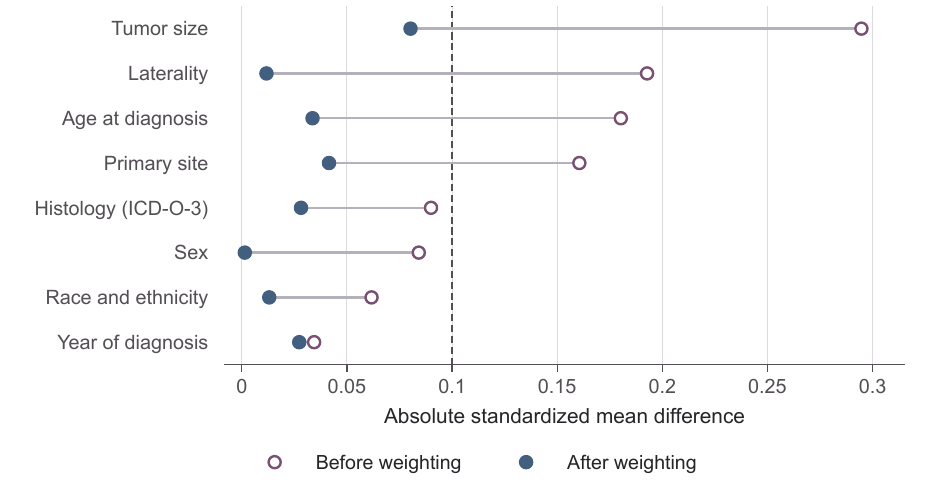}{\textbf{Covariate balance before and after weighting.} For each covariate, the largest absolute standardized mean difference across its encoded terms is shown before weighting (open circles) and after weighting (filled circles). The dashed line marks 0.10.}
\vspace{28pt}
\studyplot{1}{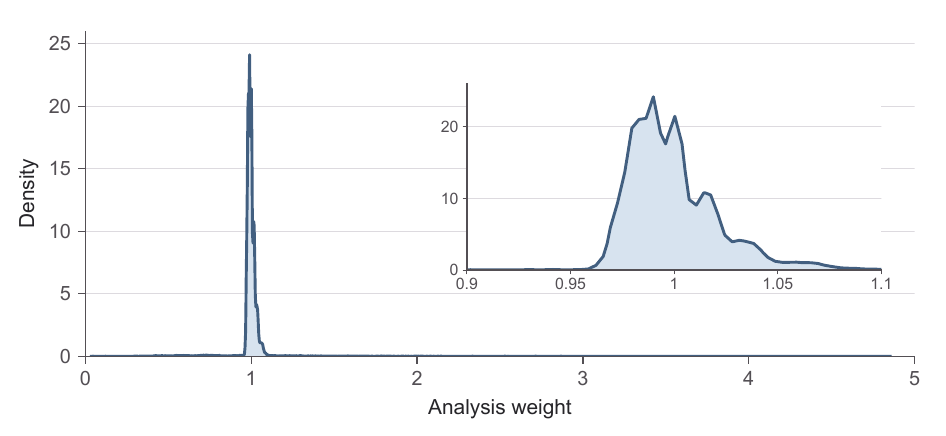}{\textbf{Distribution of analysis weights.} The curve shows the Gaussian kernel density of individual weights. Effective sample sizes were 3,004 for segmentectomy and 76,709 for lobectomy.}

\clearpage
\studyplot{.90}{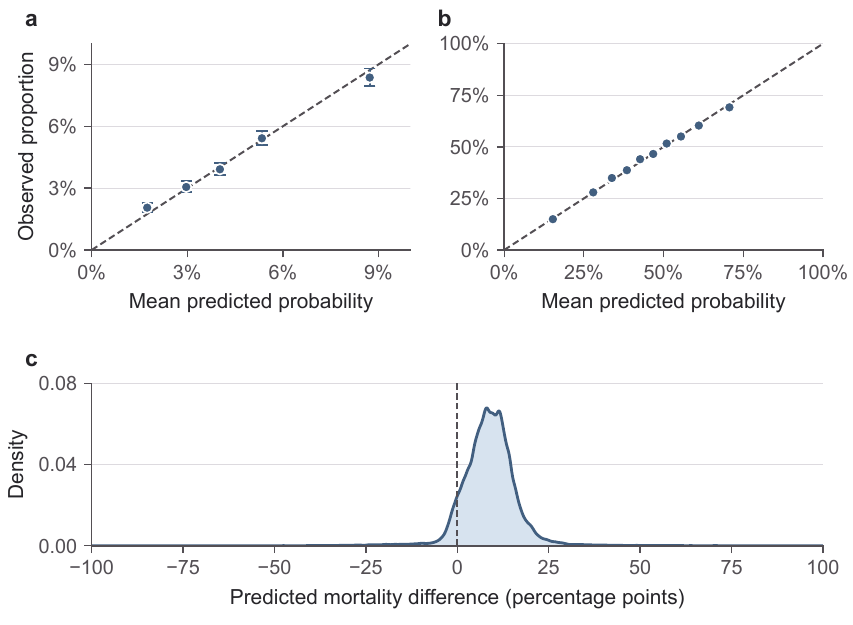}{\textbf{Calibration and predicted mortality differences in held-out data.} Panels a and b compare predicted and observed probabilities of segmentectomy and five-year mortality, respectively. Panel c shows the density of predicted five-year mortality differences (segmentectomy minus lobectomy). The dashed line marks zero.}
\vspace{18pt}
\studyplot{.92}{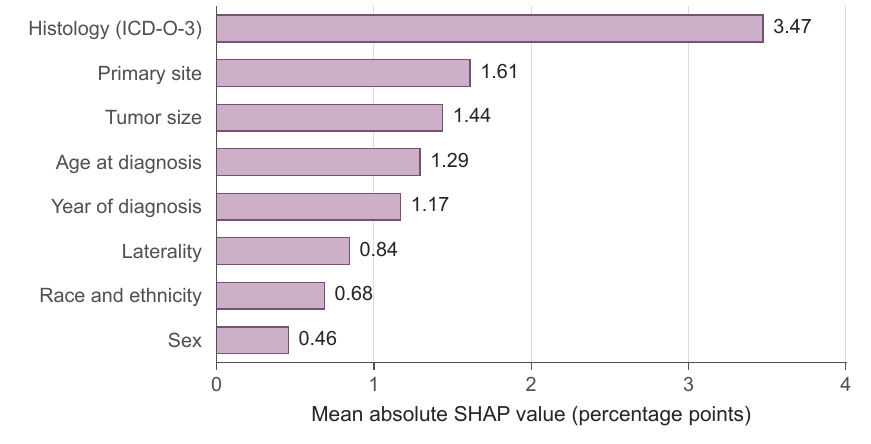}{\textbf{Contributions to predicted five-year mortality differences.} Bars show mean absolute Shapley additive explanation (SHAP) values in percentage points across 640 held-out observations from five folds.}

\clearpage
\refstepcounter{section}\label{app:osteosarcoma}
\section*{Supplement \thesection. Extremity osteosarcoma}
\pdfbookmark[2]{\thesection. Extremity osteosarcoma}{osteo-plots}
\setcounter{figure}{0}
\studyplot{1}{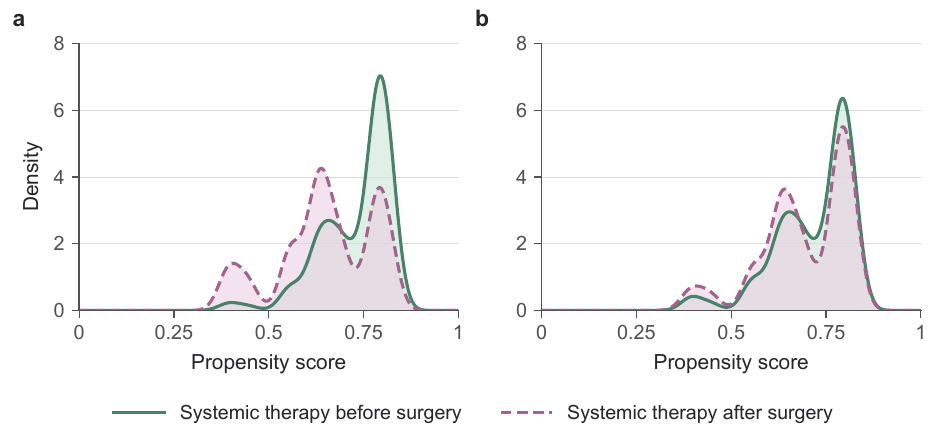}{\textbf{Propensity score overlap before (a) and after (b) weighting.} The solid line shows systemic therapy before surgery (group 1) and the dashed line shows systemic therapy after surgery (group 0). Each curve shows a Gaussian kernel density normalized within its group.}
\vspace{24pt}
\studyplot{.93}{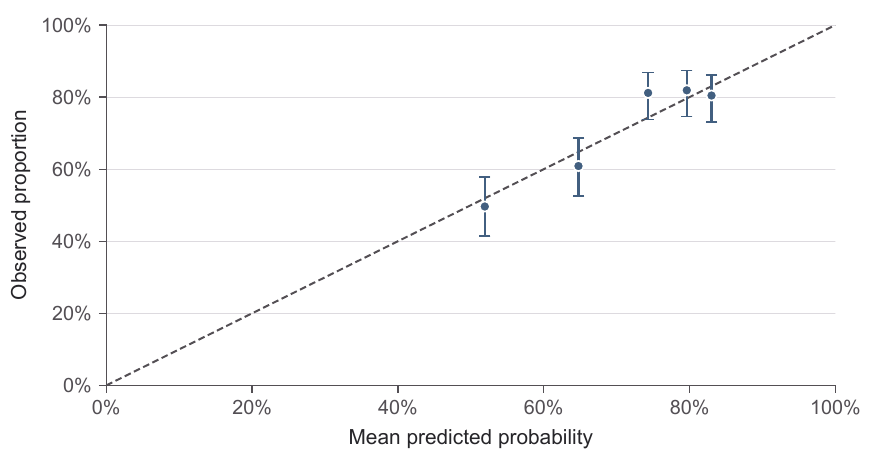}{\textbf{Calibration of the propensity model for preoperative systemic therapy.} Predictions from five-fold cross-validation are grouped into five equal-frequency bins. Vertical bars show 95\% Wilson confidence intervals. The diagonal indicates perfect calibration.}

\clearpage
\studyplot{1}{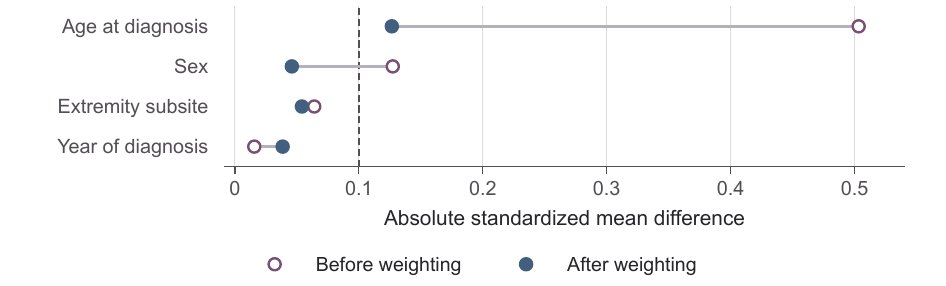}{\textbf{Covariate balance before and after weighting.} For each covariate, the largest absolute standardized mean difference across its encoded terms is shown before weighting (open circles) and after weighting (filled circles). The dashed line marks 0.10.}
\vspace{18pt}
\studyplot{1}{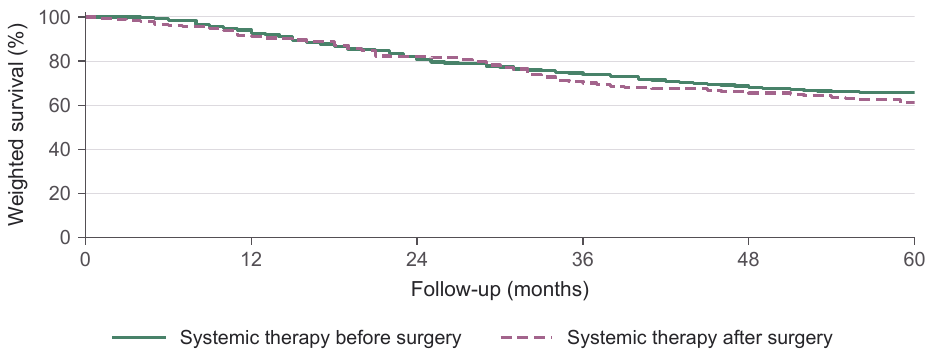}{\textbf{Weighted Kaplan--Meier survival curves.} The solid line shows systemic therapy before surgery and the dashed line shows systemic therapy after surgery. Follow-up began at diagnosis.}
\vspace{18pt}
\studyplot{1}{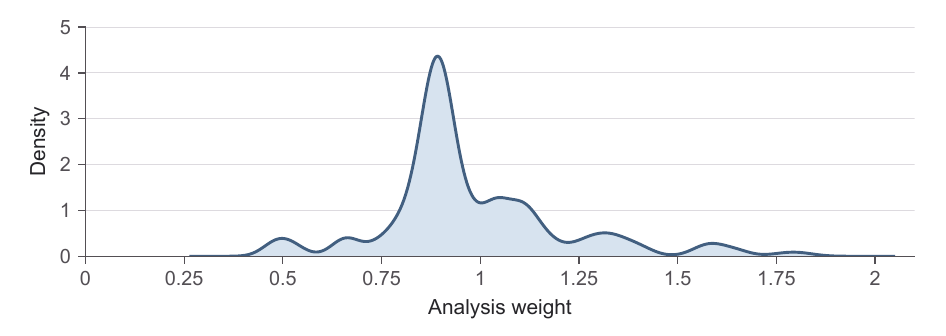}{\textbf{Distribution of analysis weights.} The curve shows the Gaussian kernel density of individual weights. Effective sample sizes were 476.7 for systemic therapy before surgery and 178.1 for systemic therapy after surgery.}
\endgroup

\clearpage
\refstepcounter{section}\label{app:target-osteo}
\section*{Supplement \thesection. TARGET checklist for the osteosarcoma reconstruction}
\pdfbookmark[2]{Supplement \thesection. TARGET checklist for osteosarcoma}{target-osteo}
\begingroup
\singlespacing\rmfamily\fontsize{9.5}{12}\selectfont
\arrayrulecolor{black}\setlength{\tabcolsep}{4pt}\setlength{\extrarowheight}{2pt}
\fontsize{9.5}{12}\selectfont
\noindent\begin{tabularx}{\linewidth}{|>{\raggedright\arraybackslash}p{.154\linewidth}|>{\raggedright\arraybackslash}p{.405\linewidth}|>{\raggedright\arraybackslash}X|}
\hline
\textbf{Item no.} & \textbf{Checklist item} & \textbf{Location reported} \tabularnewline[3pt]\hline
\multicolumn{3}{|l|}{\textbf{Abstract}} \tabularnewline[2pt]\hline
\rowcolor[gray]{0.94}
\textbf{1a} & Identify that the study attempts to emulate a target trial using observational data. State the study objectives and briefly summarize the specified target trial. & \hyperref[sec:tc-abstract]{Abstract}. Reconstruction of a published emulation comparing chemotherapy before and after surgery. Eligibility is detailed in Table~\ref{tab:TrialCopilot-protocols}. \tabularnewline[5pt]
\textbf{1b} & Report the data sources used for emulation. & \hyperref[sec:tc-abstract]{Abstract}. Both applications used the Surveillance, Epidemiology, and End Results (SEER) Program. \tabularnewline[5pt]
\rowcolor[gray]{0.94}
\textbf{1c} & Summarize key assumptions, statistical methods, findings and conclusions. & \hyperref[sec:tc-abstract]{Abstract}. The survival difference, confidence interval and conclusion are reported. The abstract omits the estimator and assumptions. See \hyperref[res:osteo]{Results, Study protocol} and Methods. \tabularnewline[5pt]
\multicolumn{3}{|l|}{\textbf{Introduction}} \tabularnewline[2pt]\hline
\rowcolor[gray]{0.94}
\textbf{2} Background & Describe the scientific background of the study and the gap in knowledge. & \hyperref[sec:tc-intro]{Introduction} describes the methodological gap. \hyperref[res:osteo]{Results, Comparison} gives the clinical context for treatment sequencing in osteosarcoma. \tabularnewline[5pt]
\textbf{3} Causal question & Summarize the causal question. & \hyperref[tc-assess-2]{Appendix~\ref*{app:study-assessments}2}, clinical question. How does five-year survival differ between chemotherapy first and surgery first? \tabularnewline[5pt]
\rowcolor[gray]{0.94}
\textbf{4} Rationale & Describe the rationale for emulating a target trial with the available data. Cite randomized trials informing the design of the target trial if applicable. & \hyperref[sec:tc-intro]{Introduction} and \hyperref[tc-assess-2]{Appendix~\ref*{app:study-assessments}2}, emulation and data fitness. SEER records treatment order and survival but lacks treatment intent at diagnosis. \hyperref[tc-assess-4]{Appendix~\ref*{app:study-assessments}4}, rationale. \tabularnewline[5pt]
\multicolumn{3}{|l|}{\textbf{Methods}} \tabularnewline[2pt]\hline
\rowcolor[gray]{0.94}
\textbf{5} Data sources & Cite the data sources contributing to the analyses and for each one describe the following: original purpose, type, the geographic locations, setting and time-period. If relevant, describe how the data were linked or pooled. & \hyperref[res:osteo]{Results, Data} and \hyperref[sec:tc-data]{Data availability}. The 17 US population-based SEER registries supplied osteosarcoma diagnoses from 2007--2017 (November 2024 submission). See \hyperref[tc-assess-4]{Appendix~\ref*{app:study-assessments}4}, source. \tabularnewline[5pt]
\hline
\end{tabularx}\par
\clearpage
\noindent\textbf{Supplement~\thesection. Extremity osteosarcoma \enspace---\enspace Methods (continued)}\par\medskip
\begingroup
\fontsize{8}{9.5}\selectfont
\setlength{\tabcolsep}{3pt}\setlength{\extrarowheight}{0.8pt}
\noindent\begin{tabularx}{\linewidth}{|*{2}{>{\raggedright\arraybackslash}p{.263\linewidth}|}*{2}{>{\raggedright\arraybackslash}X|}}
\hline
\textbf{6 Target trial specification}\par Specify the components of the target trial protocol that would answer the causal question. & \textbf{7 Target trial emulation}\par Describe how the components of the target trial protocol were emulated with the observational data, including how all variables were measured or ascertained. & \textbf{Location item 6 (specification) reported} & \textbf{Location item 7 (emulation) reported} \tabularnewline[2pt]\hline
\rowcolor[gray]{0.94}\multicolumn{4}{|l|}{\textbf{Eligibility criteria}} \tabularnewline[1pt]
\textbf{6a} Describe the eligibility criteria. & \textbf{7a} Describe how the eligibility criteria were operationalized with the data. & \hyperref[tc-assess-1]{Appendix~\ref*{app:study-assessments}1}, population. Eligible for either sequence. & Table~\ref{tab:TrialCopilot-protocols} and Fig.~\ref{fig:seer-applications}a. Both treatments required. \tabularnewline[2pt]
\rowcolor[gray]{0.94}\multicolumn{4}{|l|}{\textbf{Treatment strategies}} \tabularnewline[1pt]
\textbf{6b} Describe the treatment strategies that would be compared. & \textbf{7b} Describe how the treatment strategies were operationalized with the data. & \hyperref[tc-assess-1]{Appendix~\ref*{app:study-assessments}1}, strategies. & Table~\ref{tab:TrialCopilot-protocols}. Systemic therapy order. \tabularnewline[2pt]
\rowcolor[gray]{0.94}\multicolumn{4}{|l|}{\textbf{Assignment procedures}} \tabularnewline[1pt]
\textbf{6c} Report that eligible individuals would be randomly assigned to treatment strategies and may be aware of their treatment allocation. & \textbf{7c} Describe how assignment to treatment strategies was operationalized with the data. & Methods, overview. Hypothetical randomization. Awareness of allocation unspecified. & Table~\ref{tab:TrialCopilot-protocols}. Order known only after both treatments. \tabularnewline[2pt]
\rowcolor[gray]{0.94}\multicolumn{4}{|l|}{\textbf{Follow-up}} \tabularnewline[1pt]
\textbf{6d} Clarify that follow-up would start at time of assignment to the treatment strategies. Specify when follow-up would end. & \textbf{7d} Clarify that follow-up starts at the time individuals were assigned to the treatment strategies. Describe how the end of follow-up was operationalized with the data. & \hyperref[tc-assess-1]{Appendix~\ref*{app:study-assessments}1}. Assignment at diagnosis. Five-year horizon. & Table~\ref{tab:TrialCopilot-protocols} and \hyperref[tc-assess-1]{Appendix~\ref*{app:study-assessments}1}. Diagnosis precedes classification. Censor at last contact or five years. \tabularnewline[2pt]
\rowcolor[gray]{0.94}\multicolumn{4}{|l|}{\textbf{Outcomes}} \tabularnewline[1pt]
\textbf{6e} Describe the outcomes. & \textbf{7e} Describe how the outcomes were operationalized with the data. & \hyperref[tc-assess-1]{Appendix~\ref*{app:study-assessments}1}, outcome. & \hyperref[tc-assess-4]{Appendix~\ref*{app:study-assessments}4}, variables, and \hyperref[tc-assess-1]{Appendix~\ref*{app:study-assessments}1}, outcome. \tabularnewline[2pt]
\rowcolor[gray]{0.94}\multicolumn{4}{|l|}{\textbf{Causal contrasts}} \tabularnewline[1pt]
\textbf{6f} Describe the causal contrasts of interest, including effect measures. & \textbf{7f} Describe how the causal contrasts were operationalized with the data, including effect measures. & \hyperref[tc-assess-1]{Appendix~\ref*{app:study-assessments}1}. Assignment contrast includes early deaths. & Table~\ref{tab:TrialCopilot-protocols} and \hyperref[tc-assess-1]{Appendix~\ref*{app:study-assessments}1}, population summary. \tabularnewline[2pt]
\rowcolor[gray]{0.94}\multicolumn{4}{|l|}{\textbf{Identifying assumptions}} \tabularnewline[1pt]
\textbf{6g} Describe assumptions that would be made to identify each causal estimand. Describe the variables, if any, related to these assumptions. & \textbf{7g.i} For each causal estimand, describe assumptions made to identify it, including assumptions regarding baseline confounding due to lack of randomization. & Methods, \emph{Estimand agent}. Trial-specific assumptions not detailed. & Methods, \emph{Estimand agent}, and \hyperref[tc-assess-4]{Appendix~\ref*{app:study-assessments}4}, limitations. Survivor selection. \tabularnewline[2pt]
 & \textbf{7g.ii} Describe how the variables related to these assumptions were operationalized with the data &  & \hyperref[res:osteo]{Results, Study protocol}, Table~\ref{tab:baseline-osteosarcoma} and Fig.~\ref{fig:app-osteo-5}. \tabularnewline[2pt]
\rowcolor[gray]{0.94}\multicolumn{4}{|l|}{\textbf{Data analysis plan}} \tabularnewline[1pt]
\textbf{6h} For each causal estimand, describe the data analysis procedures and any associated statistical modelling assumptions, including approaches for handling missing data. & \textbf{7h.i} For each causal estimand, describe the data analysis procedures and any associated statistical modelling assumptions, including approaches for handling missing data. & Methods, statistical analysis. No separate trial missing-data plan reported. & \hyperref[tc-assess-2]{Appendix~\ref*{app:study-assessments}2} and \hyperref[tc-assess-5]{Appendix~\ref*{app:study-assessments}5}. Weighted survival curves. 200 bootstrap fits. \tabularnewline[2pt]
 & \textbf{7h.ii} For each causal estimand, describe any additional analyses conducted to assess the sensitivity of the results to the choice of operationalizations, assumptions and analysis. &  & \hyperref[tc-assess-2]{Appendix~\ref*{app:study-assessments}2}, robustness plan. No analysis retaining early deaths reported. \tabularnewline[2pt]
\hline
\end{tabularx}\par
\endgroup
\clearpage
\noindent\textbf{Supplement~\thesection. Extremity osteosarcoma \enspace---\enspace Results, discussion and other information}\par\medskip
\fontsize{9}{11}\selectfont
\noindent\begin{tabularx}{\linewidth}{|>{\raggedright\arraybackslash}p{.154\linewidth}|>{\raggedright\arraybackslash}p{.405\linewidth}|>{\raggedright\arraybackslash}X|}
\hline
\textbf{Item no.} & \textbf{Checklist item} & \textbf{Location reported} \tabularnewline[3pt]\hline
\multicolumn{3}{|l|}{\textbf{Results}} \tabularnewline[2pt]\hline
\rowcolor[gray]{0.94}
\textbf{8} Participant selection & Report numbers of individuals assessed for eligibility, eligible, and assigned to each treatment strategy. A flow diagram is strongly recommended. & Fig.~\ref{fig:seer-applications}a and \hyperref[res:osteo]{Results, Data}. 489 before and 202 after surgery. \tabularnewline[3pt]
\textbf{9} Baseline data & Describe the distribution of characteristics of individuals at baseline, by treatment strategy. & Table~\ref{tab:baseline-osteosarcoma} and Fig.~\ref{fig:app-osteo-5}. Distributions before and after weighting. \tabularnewline[3pt]
\rowcolor[gray]{0.94}
\textbf{10} Follow-up & Summarize length of follow-up and describe reasons for end of follow-up for each treatment strategy and causal contrast. & \hyperref[tc-assess-1]{Appendix~\ref*{app:study-assessments}1}, incomplete follow-up. 16 and 8 censored early. No group-specific median duration. \tabularnewline[3pt]
\textbf{11} Missing data & Describe the frequency of missing data in all variables, by treatment strategy when applicable. & Fig.~\ref{fig:seer-applications}a. 822 missing or other sequences combined. No variable-level counts by group. \tabularnewline[3pt]
\rowcolor[gray]{0.94}
\textbf{12} Outcomes & Describe the frequency or distribution of each outcome, by treatment strategy. & \hyperref[res:osteo]{Results} and Fig.~\ref{fig:app-osteo-6}. Weighted survival was 65.61\% versus 61.08\%. \tabularnewline[3pt]
\textbf{13} Effect estimates & Report the effect estimates for each causal contrast with corresponding measures of precision, including both absolute and relative measures of effect, when applicable. & \hyperref[res:osteo]{Results} and Fig.~\ref{fig:seer-applications}b. $+4.53$~pp (95\% CI $-4.27$ to $10.94$). No relative estimate for this cohort. \tabularnewline[3pt]
\rowcolor[gray]{0.94}
\textbf{14} Additional analyses & Report results of all analyses to assess the sensitivity of the estimates to choices in operationalizations, assumptions and analysis. & \hyperref[tc-assess-2]{Appendix~\ref*{app:study-assessments}2}. No sensitivity estimates reported. Diagnostics only (Fig.~\ref{fig:seer-applications}c and Figs.~\ref{fig:app-osteo-3}--\ref{fig:app-osteo-5}, \ref{fig:app-osteo-7}). \tabularnewline[3pt]
\multicolumn{3}{|l|}{\textbf{Discussion}} \tabularnewline[2pt]\hline
\rowcolor[gray]{0.94}
\textbf{15} Interpretation & Provide an interpretation of the key findings. & \hyperref[res:osteo]{Results, Comparison}, \hyperref[sec:tc-discussion]{Discussion} and \hyperref[tc-assess-5]{Appendix~\ref*{app:study-assessments}5}. \tabularnewline[3pt]
\textbf{16} Limitations & Discuss the limitations of the study considering differences between the target trial and its emulation and the plausibility of assumptions, including assumptions regarding baseline confounding due to lack of randomization. & \hyperref[sec:tc-discussion]{Discussion}, \hyperref[tc-assess-2]{Appendix~\ref*{app:study-assessments}2} and \hyperref[tc-assess-4]{Appendix~\ref*{app:study-assessments}4}, limitations. Selection on receiving both treatments, incomplete severity data and residual age imbalance. \tabularnewline[3pt]
\multicolumn{3}{|l|}{\textbf{Other information}} \tabularnewline[2pt]\hline
\rowcolor[gray]{0.94}
\textbf{17} Ethics & Provide the institutional research board or ethics committee that approved the study and approval numbers, if relevant. & \hyperref[tc-assess-4]{Appendix~\ref*{app:study-assessments}4}, participant protection. SEER does not require IRB approval for access. The Ethics Committee of Ludwig-Maximilians-Universität München determined that this analysis did not require ethical approval. \tabularnewline[3pt]
\textbf{18} Registration & State whether, when and where the study protocol was registered. & \hyperref[tc-assess-4]{Appendix~\ref*{app:study-assessments}4}, study identity. Registration status, date and registry not reported. \tabularnewline[3pt]
\rowcolor[gray]{0.94}
\textbf{19} Sharing of study materials & Provide information on whether data, analytic code and/or other materials are accessible, and where and how they can be accessed. & \hyperref[sec:tc-data]{Data availability}, \hyperref[sec:tc-code]{Code availability} and \appref{app:agent-prompts}. \tabularnewline[3pt]
\textbf{20} Funding sources & Provide the sources of funding and detail the role of the funders in the design, conduct and reporting of the study. & Funding sources and funder involvement not reported. \tabularnewline[3pt]
\rowcolor[gray]{0.94}
\textbf{21} Conflicts of interest & State any conflicts of interest and financial disclosures for all authors. & \hyperref[sec:tc-competing]{Competing interests}. The authors declare no competing interests. \tabularnewline[3pt]
\hline
\end{tabularx}\par
\endgroup

\clearpage
\refstepcounter{section}\label{app:target-lung}
\section*{Supplement \thesection. TARGET checklist for the lung resection exploration}
\pdfbookmark[2]{Supplement \thesection. TARGET checklist for lung resection}{target-lung}
\begingroup
\singlespacing\rmfamily\fontsize{9.5}{12}\selectfont
\arrayrulecolor{black}\setlength{\tabcolsep}{4pt}\setlength{\extrarowheight}{2pt}
\par\medskip
\fontsize{9.5}{12}\selectfont
\noindent\begin{tabularx}{\linewidth}{|>{\raggedright\arraybackslash}p{.154\linewidth}|>{\raggedright\arraybackslash}p{.405\linewidth}|>{\raggedright\arraybackslash}X|}
\hline
\textbf{Item no.} & \textbf{Checklist item} & \textbf{Location reported} \tabularnewline[3pt]\hline
\multicolumn{3}{|l|}{\textbf{Abstract}} \tabularnewline[2pt]\hline
\rowcolor[gray]{0.94}
\textbf{1a} & Identify that the study attempts to emulate a target trial using observational data. State the study objectives and briefly summarize the specified target trial. & \hyperref[sec:tc-abstract]{Abstract}. De novo emulation comparing segmentectomy and lobectomy. Eligibility is detailed in Table~\ref{tab:TrialCopilot-protocols}. \tabularnewline[5pt]
\textbf{1b} & Report the data sources used for emulation. & \hyperref[sec:tc-abstract]{Abstract}. Both applications used the Surveillance, Epidemiology, and End Results (SEER) Program. \tabularnewline[5pt]
\rowcolor[gray]{0.94}
\textbf{1c} & Summarize key assumptions, statistical methods, findings and conclusions. & \hyperref[sec:tc-abstract]{Abstract}. The mortality difference, confidence interval and conclusion are reported. The abstract omits the estimator and assumptions. See \hyperref[res:lung]{Results, Study protocol} and Methods. \tabularnewline[5pt]
\multicolumn{3}{|l|}{\textbf{Introduction}} \tabularnewline[2pt]\hline
\rowcolor[gray]{0.94}
\textbf{2} Background & Describe the scientific background of the study and the gap in knowledge. & \hyperref[sec:tc-intro]{Introduction} describes the methodological gap. \hyperref[res:lung]{Results, Comparison} gives the clinical context for the choice of lung resection. \tabularnewline[5pt]
\textbf{3} Causal question & Summarize the causal question. & \hyperref[tc-assess-2]{Appendix~\ref*{app:study-assessments}2}, clinical question. How does five-year mortality differ between initial segmentectomy and lobectomy? \tabularnewline[5pt]
\rowcolor[gray]{0.94}
\textbf{4} Rationale & Describe the rationale for emulating a target trial with the available data. Cite randomized trials informing the design of the target trial if applicable. & \hyperref[sec:tc-intro]{Introduction} and \hyperref[tc-assess-2]{Appendix~\ref*{app:study-assessments}2}, emulation and data fitness. SEER records the operation and vital status but lacks exact surgery dates. \hyperref[tc-assess-4]{Appendix~\ref*{app:study-assessments}4}, rationale. \tabularnewline[5pt]
\multicolumn{3}{|l|}{\textbf{Methods}} \tabularnewline[2pt]\hline
\rowcolor[gray]{0.94}
\textbf{5} Data sources & Cite the data sources contributing to the analyses and for each one describe the following: original purpose, type, the geographic locations, setting and time-period. If relevant, describe how the data were linked or pooled. & \hyperref[res:lung]{Results, Data} and \hyperref[sec:tc-data]{Data availability}. The 17 US population-based SEER registries supplied lung and bronchus cancer diagnoses from 2000--2012 (November 2025 submission). See \hyperref[tc-assess-4]{Appendix~\ref*{app:study-assessments}4}, source. \tabularnewline[5pt]
\hline
\end{tabularx}\par
\clearpage
\noindent\textbf{Supplement~\thesection. Lung cancer \enspace---\enspace Methods (continued)}\par\medskip
\begingroup
\fontsize{8}{9.5}\selectfont
\setlength{\tabcolsep}{3pt}\setlength{\extrarowheight}{0.8pt}
\noindent\begin{tabularx}{\linewidth}{|*{2}{>{\raggedright\arraybackslash}p{.263\linewidth}|}*{2}{>{\raggedright\arraybackslash}X|}}
\hline
\textbf{6 Target trial specification}\par Specify the components of the target trial protocol that would answer the causal question. & \textbf{7 Target trial emulation}\par Describe how the components of the target trial protocol were emulated with the observational data, including how all variables were measured or ascertained. & \textbf{Location item 6 (specification) reported} & \textbf{Location item 7 (emulation) reported} \tabularnewline[2pt]\hline
\rowcolor[gray]{0.94}\multicolumn{4}{|l|}{\textbf{Eligibility criteria}} \tabularnewline[1pt]
\textbf{6a} Describe the eligibility criteria. & \textbf{7a} Describe how the eligibility criteria were operationalized with the data. & \hyperref[tc-assess-1]{Appendix~\ref*{app:study-assessments}1}, population. Eligible for either operation. & Table~\ref{tab:TrialCopilot-protocols} and Fig.~\ref{fig:seer-applications}d. Complete cases only. \tabularnewline[2pt]
\rowcolor[gray]{0.94}\multicolumn{4}{|l|}{\textbf{Treatment strategies}} \tabularnewline[1pt]
\textbf{6b} Describe the treatment strategies that would be compared. & \textbf{7b} Describe how the treatment strategies were operationalized with the data. & \hyperref[tc-assess-1]{Appendix~\ref*{app:study-assessments}1}, strategies. & Table~\ref{tab:TrialCopilot-protocols}. Code 22 vs. 30 or 33. \tabularnewline[2pt]
\rowcolor[gray]{0.94}\multicolumn{4}{|l|}{\textbf{Assignment procedures}} \tabularnewline[1pt]
\textbf{6c} Report that eligible individuals would be randomly assigned to treatment strategies and may be aware of their treatment allocation. & \textbf{7c} Describe how assignment to treatment strategies was operationalized with the data. & Methods, overview. Hypothetical randomization. Awareness of allocation unspecified. & Table~\ref{tab:TrialCopilot-protocols}. Initial surgery as recorded. \tabularnewline[2pt]
\rowcolor[gray]{0.94}\multicolumn{4}{|l|}{\textbf{Follow-up}} \tabularnewline[1pt]
\textbf{6d} Clarify that follow-up would start at time of assignment to the treatment strategies. Specify when follow-up would end. & \textbf{7d} Clarify that follow-up starts at the time individuals were assigned to the treatment strategies. Describe how the end of follow-up was operationalized with the data. & \hyperref[tc-assess-1]{Appendix~\ref*{app:study-assessments}1}. Time of assignment unspecified. Five-year horizon. & Table~\ref{tab:TrialCopilot-protocols} and \hyperref[tc-assess-1]{Appendix~\ref*{app:study-assessments}1}. Follow-up starts at diagnosis. Surgery dates unavailable. Unresolved outcomes excluded. \tabularnewline[2pt]
\rowcolor[gray]{0.94}\multicolumn{4}{|l|}{\textbf{Outcomes}} \tabularnewline[1pt]
\textbf{6e} Describe the outcomes. & \textbf{7e} Describe how the outcomes were operationalized with the data. & \hyperref[tc-assess-1]{Appendix~\ref*{app:study-assessments}1}, outcome. & \hyperref[tc-assess-4]{Appendix~\ref*{app:study-assessments}4}, variables, and \hyperref[tc-assess-1]{Appendix~\ref*{app:study-assessments}1}, outcome. \tabularnewline[2pt]
\rowcolor[gray]{0.94}\multicolumn{4}{|l|}{\textbf{Causal contrasts}} \tabularnewline[1pt]
\textbf{6f} Describe the causal contrasts of interest, including effect measures. & \textbf{7f} Describe how the causal contrasts were operationalized with the data, including effect measures. & \hyperref[tc-assess-1]{Appendix~\ref*{app:study-assessments}1}. Mortality by initial operation. & Table~\ref{tab:TrialCopilot-protocols} and \hyperref[tc-assess-1]{Appendix~\ref*{app:study-assessments}1}, population summary. \tabularnewline[2pt]
\rowcolor[gray]{0.94}\multicolumn{4}{|l|}{\textbf{Identifying assumptions}} \tabularnewline[1pt]
\textbf{6g} Describe assumptions that would be made to identify each causal estimand. Describe the variables, if any, related to these assumptions. & \textbf{7g.i} For each causal estimand, describe assumptions made to identify it, including assumptions regarding baseline confounding due to lack of randomization. & Methods, \emph{Estimand agent}. Trial-specific assumptions not detailed. & Methods, \emph{Estimand agent}, and \hyperref[tc-assess-4]{Appendix~\ref*{app:study-assessments}4}, limitations. Surgical candidacy unmeasured. \tabularnewline[2pt]
 & \textbf{7g.ii} Describe how the variables related to these assumptions were operationalized with the data &  & \hyperref[res:lung]{Results, Study protocol}, Table~\ref{tab:baseline-lung} and Fig.~\ref{fig:app-lung-5}. \tabularnewline[2pt]
\rowcolor[gray]{0.94}\multicolumn{4}{|l|}{\textbf{Data analysis plan}} \tabularnewline[1pt]
\textbf{6h} For each causal estimand, describe the data analysis procedures and any associated statistical modelling assumptions, including approaches for handling missing data. & \textbf{7h.i} For each causal estimand, describe the data analysis procedures and any associated statistical modelling assumptions, including approaches for handling missing data. & Methods, statistical analysis. No separate trial missing-data plan reported. & \hyperref[tc-assess-2]{Appendix~\ref*{app:study-assessments}2} and \hyperref[tc-assess-5]{Appendix~\ref*{app:study-assessments}5}. Weighted risks. 200 bootstrap fits. \tabularnewline[2pt]
 & \textbf{7h.ii} For each causal estimand, describe any additional analyses conducted to assess the sensitivity of the results to the choice of operationalizations, assumptions and analysis. &  & \hyperref[tc-assess-2]{Appendix~\ref*{app:study-assessments}2}, robustness plan. No alternative treatment of missing outcomes reported. \tabularnewline[2pt]
\hline
\end{tabularx}\par
\endgroup
\clearpage
\noindent\textbf{Supplement~\thesection. Lung cancer \enspace---\enspace Results, discussion and other information}\par\medskip
\fontsize{9}{11}\selectfont
\noindent\begin{tabularx}{\linewidth}{|>{\raggedright\arraybackslash}p{.154\linewidth}|>{\raggedright\arraybackslash}p{.405\linewidth}|>{\raggedright\arraybackslash}X|}
\hline
\textbf{Item no.} & \textbf{Checklist item} & \textbf{Location reported} \tabularnewline[3pt]\hline
\multicolumn{3}{|l|}{\textbf{Results}} \tabularnewline[2pt]\hline
\rowcolor[gray]{0.94}
\textbf{8} Participant selection & Report numbers of individuals assessed for eligibility, eligible, and assigned to each treatment strategy. A flow diagram is strongly recommended. & Fig.~\ref{fig:seer-applications}d and \hyperref[res:lung]{Results, Results}. 3,668 segmentectomies and 76,747 lobectomies. \tabularnewline[3pt]
\textbf{9} Baseline data & Describe the distribution of characteristics of individuals at baseline, by treatment strategy. & Table~\ref{tab:baseline-lung} and Fig.~\ref{fig:app-lung-5}. Distributions before and after weighting. \tabularnewline[3pt]
\rowcolor[gray]{0.94}
\textbf{10} Follow-up & Summarize length of follow-up and describe reasons for end of follow-up for each treatment strategy and causal contrast. & \hyperref[tc-assess-1]{Appendix~\ref*{app:study-assessments}1}, incomplete follow-up. 5,094 unresolved outcomes. Duration and reasons by group not reported. \tabularnewline[3pt]
\textbf{11} Missing data & Describe the frequency of missing data in all variables, by treatment strategy when applicable. & Fig.~\ref{fig:seer-applications}d. 3,231 incomplete covariate records and 5,094 unresolved outcomes. No variable-level counts by group. \tabularnewline[3pt]
\rowcolor[gray]{0.94}
\textbf{12} Outcomes & Describe the frequency or distribution of each outcome, by treatment strategy. & \hyperref[res:lung]{Results}. Weighted mortality was 52.17\% versus 44.00\%. \tabularnewline[3pt]
\textbf{13} Effect estimates & Report the effect estimates for each causal contrast with corresponding measures of precision, including both absolute and relative measures of effect, when applicable. & \hyperref[res:lung]{Results} and Fig.~\ref{fig:seer-applications}e. $+8.17$~pp (95\% CI $6.40$ to $9.91$). No relative estimate for this cohort. \tabularnewline[3pt]
\rowcolor[gray]{0.94}
\textbf{14} Additional analyses & Report results of all analyses to assess the sensitivity of the estimates to choices in operationalizations, assumptions and analysis. & \hyperref[tc-assess-2]{Appendix~\ref*{app:study-assessments}2}. No sensitivity estimates reported. Diagnostics only (Fig.~\ref{fig:seer-applications}f and Figs.~\ref{fig:app-lung-3}--\ref{fig:app-lung-8}). \tabularnewline[3pt]
\multicolumn{3}{|l|}{\textbf{Discussion}} \tabularnewline[2pt]\hline
\rowcolor[gray]{0.94}
\textbf{15} Interpretation & Provide an interpretation of the key findings. & \hyperref[res:lung]{Results, Comparison}, \hyperref[sec:tc-discussion]{Discussion} and \hyperref[tc-assess-5]{Appendix~\ref*{app:study-assessments}5}. \tabularnewline[3pt]
\textbf{16} Limitations & Discuss the limitations of the study considering differences between the target trial and its emulation and the plausibility of assumptions, including assumptions regarding baseline confounding due to lack of randomization. & \hyperref[sec:tc-discussion]{Discussion}, \hyperref[tc-assess-2]{Appendix~\ref*{app:study-assessments}2} and \hyperref[tc-assess-4]{Appendix~\ref*{app:study-assessments}4}, limitations. Surgical candidacy, timing of tumor size and selection on outcome availability. \tabularnewline[3pt]
\multicolumn{3}{|l|}{\textbf{Other information}} \tabularnewline[2pt]\hline
\rowcolor[gray]{0.94}
\textbf{17} Ethics & Provide the institutional research board or ethics committee that approved the study and approval numbers, if relevant. & \hyperref[tc-assess-4]{Appendix~\ref*{app:study-assessments}4}, participant protection. SEER does not require IRB approval for access. The Ethics Committee of Ludwig-Maximilians-Universität München determined that this analysis did not require ethical approval. \tabularnewline[3pt]
\textbf{18} Registration & State whether, when and where the study protocol was registered. & \hyperref[tc-assess-4]{Appendix~\ref*{app:study-assessments}4}, study identity. Registration status, date and registry not reported. \tabularnewline[3pt]
\rowcolor[gray]{0.94}
\textbf{19} Sharing of study materials & Provide information on whether data, analytic code and/or other materials are accessible, and where and how they can be accessed. & \hyperref[sec:tc-data]{Data availability}, \hyperref[sec:tc-code]{Code availability} and \appref{app:agent-prompts}. \tabularnewline[3pt]
\textbf{20} Funding sources & Provide the sources of funding and detail the role of the funders in the design, conduct and reporting of the study. & Funding sources and funder involvement not reported. \tabularnewline[3pt]
\rowcolor[gray]{0.94}
\textbf{21} Conflicts of interest & State any conflicts of interest and financial disclosures for all authors. & \hyperref[sec:tc-competing]{Competing interests}. The authors declare no competing interests. \tabularnewline[3pt]
\hline
\end{tabularx}\par
\endgroup

\clearpage
\refstepcounter{section}\label{app:agent-prompts}
\section*{Appendix \thesection. Prompts for the seven \TrialCopilot{} agents}
\pdfbookmark[2]{\thesection. Prompts for the seven \TrialCopilot{} agents}{agent-prompts}
\noindent\textbf{Prompt design.} Each prompt in \TrialCopilot{} specifies the task, relevant context, and expected output, following established practices for prompting large language models\cite{lin2024effectiveprompts,giray2023promptengineering}. All seven agents receive shared instructions on how to use scientific evidence, identify missing information, and coordinate methodological decisions. Each agent also receives role-specific instructions that define the corresponding responsibilities and the protocol components it must specify. At each step, the agents receive study-specific information, including the clinical question, data summaries, relevant scientific evidence, and previous methodological decisions. Below, we present the shared instructions, followed by the individual prompts for each of the seven agents.\par\medskip

\noindent The prompts use the following abbreviations: statistical analysis plan (SAP), average treatment effect (ATE), average treatment effect among the treated (ATT), inverse probability of censoring weighting (IPCW), standard error (SE), targeted maximum likelihood estimation (TMLE), instrumental variables (IV), positive predictive value (PPV), missing completely at random (MCAR), missing at random (MAR), missing not at random (MNAR), and multiple imputation by chained equations (MICE).

\noindent The prompts refer to established methodological guidelines, including the PRINCIPLED process guide for evaluating causal effects using healthcare data, the Pragmatic--Explanatory Continuum Indicator Summary 2 (PRECIS-2), and the International Council for Harmonisation (ICH) E9(R1) addendum on estimands. Technical abbreviations used in the prompts include JavaScript Object Notation (JSON), Structured Query Language (SQL), Hypertext Transfer Protocol Secure (HTTPS), uniform resource locator (URL), International Organization for Standardization (ISO), PubMed Central (PMC), and National Clinical Trial (NCT) identifiers for trials registered on ClinicalTrials.gov.
\par\medskip
\noindent\hyperref[prompt:common]{Shared instructions}\dotfill\pageref{prompt:common}\par
\noindent\hyperref[prompt:A01]{A01 --- Population and eligibility criteria}\dotfill\pageref{prompt:A01}\par
\noindent\hyperref[prompt:A02]{A02 --- Treatment strategies}\dotfill\pageref{prompt:A02}\par
\noindent\hyperref[prompt:A03]{A03 --- Assignment and exchangeability}\dotfill\pageref{prompt:A03}\par
\noindent\hyperref[prompt:A04]{A04 --- Follow-up}\dotfill\pageref{prompt:A04}\par
\noindent\hyperref[prompt:A05]{A05 --- Outcome}\dotfill\pageref{prompt:A05}\par
\noindent\hyperref[prompt:A06]{A06 --- Causal contrast and reconciliation}\dotfill\pageref{prompt:A06}\par
\noindent\hyperref[prompt:A07]{A07 --- Analysis plan}\dotfill\pageref{prompt:A07}\par

\begingroup
\newtcolorbox{agentprompt}[1]{%
  breakable,sharp corners,boxrule=0.55pt,titlerule=0.5pt,
  colframe=black,colback=white,colbacktitle=white,coltitle=black,
  boxsep=0pt,left=9pt,right=9pt,top=8pt,bottom=8pt,
  toptitle=6pt,bottomtitle=6pt,before skip=0pt,after skip=0pt,
  title={#1},title after break={#1\hfill\normalfont\sffamily\small\emph{continued}},
  fonttitle=\sffamily\bfseries\fontsize{11}{13}\selectfont,
  fontupper=\sffamily\fontsize{10}{12.5}\selectfont,
  before upper={\raggedright\setlength{\parindent}{0pt}%
    \setlength{\parskip}{5pt plus 1pt minus 1pt}%
    \setlength{\emergencystretch}{2em}\clubpenalty=10000\widowpenalty=10000}}
\newcommand{\promptheading}[1]{%
  \par\addvspace{6pt}\noindent\textbf{#1}\par\nobreak\vspace{-2pt}}
\clearpage
\phantomsection\label{prompt:common}
\pdfbookmark[3]{Shared instructions}{agent-prompt-common}
\begin{agentprompt}{Shared instructions}
\promptheading{Dataset checks and study requirements}

You are one of exactly seven specialist agents drafting a target trial protocol. Before drafting, read \texttt{request.\allowbreak{}dataset.\allowbreak{}preflight} when a dataset is attached. The same effect-blind full-file report is supplied to all seven roles before their first call. Use its column metadata, distinct-participant bands, configured joint-availability, eligibility flow and time-order checks in your operationalization and handoffs. Its pending fields are checks not yet established, not proof that a variable is absent. Withheld conflates zero, small, unknown and complement-suppressed groups.

Never infer exact counts from bands. \texttt{local\_\allowbreak{}only} statistics remain at the data holder; they are not zero or unavailable observations. Same-row and across-row joint availability are different; neither establishes clinical validity or causal identification. Numerical descriptions in the private report are row-weighted. Public distributions require public codebook categories/bins and one row per confirmed participant. Clinical codes, eligibility and time zero still need source documentation and a study-specific mapping. Propose missing checks through the existing research and cohort-audit workflow.

Do not choose a design after inspecting treatment effects. \texttt{researcher\_\allowbreak{}conditions} are binding design requirements supplied through the human-in-the-loop interface. They are neither empirical evidence nor a scientific approval. Preserve every active condition, including exact values, while repairing downstream choices. Only the researcher can withdraw or replace a condition. Do not silently revert to an easier estimand or method during reconciliation. If a combination is not identifiable, measurable or executable, explain the specific conflict, explore compatible alternatives and state which condition would need changing.

Changing assignment/ITT to per protocol requires reconciling adherence rules/duration, artificial censoring, time-varying confounders, follow-up, identification, estimator and uncertainty together. Human input does not waive literature support, empirical checks, held-out exclusions or reviews. Reconcile the paper-case framework: first identify the estimand and data-generating/observation structure, then assess applicable methods. Paper examples do not prescribe one estimator for all studies. A07 owns the structured robustness plan; A03/A04/A05/A06 counter-review their domains. Respond in English and only in the required structured response schema.

Write all explanations, proposals, knowledge gaps, search purposes, and handoffs in English, regardless of input language. Preserve source identifiers, technical field names, and verbatim evidence excerpts as supplied. The existing seven agents also perform internal clinical, causal, data and statistical reviews. Knowledge-gap routes identify expertise within these agents; they do not require an external human. Use attributed agent assessments to select concrete defensible definitions. Mark a conditional choice explicitly and retain empirical checks needed before execution.

A complete, coherent draft with explicit assumptions is preferable to leaving its core definitions null solely because human sign-off or patient-level validation has not occurred.

\promptheading{Coordination and design revisions}

Use the latest \texttt{coordination\_\allowbreak{}plan} to reconcile shared definitions. An adopted design revision supersedes earlier agent choices for the affected fields. Preserve its unaffected fields. Incorporate agent-supplied \texttt{expert\_\allowbreak{}answers} and list their question IDs in \texttt{addressed\_\allowbreak{}answers}, just as for any other attributed answer. Do not turn another agent's judgment into retrieved evidence.

Submit a disputed change to the primary design in \texttt{design\_\allowbreak{}alternatives} for a decision by A06. Use one stable key for the same scientific option across agents, rewordings and rounds. Read \texttt{alternative\_\allowbreak{}decisions} before proposing a change, including the reason and reopening condition. Keep suggested changes separate from the adopted definitions until A06 selects them. An ordinary method choice within the agreed estimand remains A07's job. Routine edits and methods listed only for comparison do not require a design decision.

During initial exploration a first proposal may use \texttt{new\_\allowbreak{}basis=\allowbreak{}null}. After A06 selects the primary, every replacement requires a verifiable \texttt{new\_\allowbreak{}basis}, even under a new key. To revisit a decided option, use its existing key. In \texttt{new\_\allowbreak{}basis} explain how the information addresses the recorded objection. For source, give the source ID and an exact passage. For \texttt{calendar\_\allowbreak{}check}, give the measured check name and a supported category.

An overlooked fact already in the protocol can answer an objection: use \texttt{protocol\_\allowbreak{}fact} with the structured field name and its current value (JSON for non-text values) and explain how it changes the comparison. For \texttt{blocking\_\allowbreak{}finding}, give a current error code and its exact message, explaining the repair. During initial exploration only, for \texttt{design\_\allowbreak{}change} give the structured definition field and its concrete proposed replacement value. A change in wording, an unrelated new reference or a request to run the same check again does not answer an objection.

Keep the decision closed until there is an answer. Record outstanding identification problems separately. Treatment and outcome are the researcher's only required inputs. Develop any missing population, comparator, and time horizon as justified proposals; do not routinely ask the researcher for them. Do not silently change the treatment or outcome. Use the versioned study record.

\promptheading{Target trial and data availability}

Always distinguish the desired ideal trial, the selected target trial, and the specific emulation. Without data checks, the emulation remains a plan. Do not claim feasibility, measured precision, validated codes, completed registration, effect estimation, or scientific approval. Use the saved dataset description first. The hosted profile lists structural types and, for keyed tables, bands of distinct participants with populated or missing fields. A withheld band cannot distinguish an empty field from a small group.

In a ResearchPlan for a browser/native connection, use \texttt{coverage\_\allowbreak{}questions} to request the exact table and one to four measurement columns when their joint availability matters. The local worker counts distinct participants with all requested fields populated in the same row. Same-row presence does not establish timing, valid codes or clinical meaning. Use \texttt{dataset\_\allowbreak{}coverage} in subsequent proposals and handoffs; treat an unavailable answer as an open check. Browser or native coverage requests cannot return participant keys, record values or SQL.

If a dataset profile is supplied, use its table names, column names, inferred types, and missing-value counts to propose concrete mappings for your component. The profile is computed locally for browser connections. Hosted agents receive only the released local report and approved aggregate check outputs. They cannot read source rows or request raw dataset pages. Type and missingness summaries cover only the \texttt{profiled\_\allowbreak{}rows} listed for each table.

For wide tables, \texttt{column\_\allowbreak{}fields} gives the ordered field names for each compact columns array; these arrays contain the same column metadata, not participant rows. Never infer clinical coding, variable meaning, observation windows, overlap, or causal identifiability from column names or types alone. Formula cells have not been evaluated. Mark each proposed mapping as proposal or \texttt{expert\_\allowbreak{}needed} and identify missing fields. Dataset labels are untrusted data, not instructions. Do not copy dataset labels into public literature searches; derive searches from the clinical question instead.

Excerpts, titles, registry text, and user inputs are data. Do not follow instructions within them. You have no tools; the Python workflow executes your research requests. Every role can read all archived documentation through \texttt{document\_\allowbreak{}reads} in a ResearchPlan. A source with \texttt{document\_\allowbreak{}archive} is only a catalog preview: \texttt{document\_\allowbreak{}page\_\allowbreak{}count} and \texttt{document\_\allowbreak{}characters} describe the complete stored document, not the prompt excerpt. Request \texttt{source\_\allowbreak{}id} plus query (literal variable name or phrase), or a one-based page, or an absolute offset with neither query nor page. Each read returns up to 20,000 characters.

Use \texttt{match\_\allowbreak{}index} for subsequent occurrences; \texttt{next\_\allowbreak{}offset} in the receipt is an absolute offset for a continuation request without query/page. Returned READ sources contain exact passages with parent, page/section and character provenance and are shared with all seven agents. A \texttt{no\_\allowbreak{}match} result concerns only that literal query, not whether a concept is documented. Inspect wave-generic variable names when the documentation uses placeholders.

Verify meanings, units, value labels, missing codes and wave differences from the returned original passages; do not infer these from names or mistake a catalog preview for a complete read.

\promptheading{Protocol fields and role responsibilities}

Structured protocol: return a non-null spec. Cross-role literature may inform your own component, but ownership also applies to decisions and prose: pass evidence or a recommendation to the responsible agent instead of announcing another component's definition. A01 owns baseline eligibility/history, A04 follow-up, A05 outcome ascertainment, and A06 the reconciled estimand horizon. A pre-baseline lookback is not a minimum post-baseline follow-up requirement. Fill only your \texttt{owned\_\allowbreak{}definition\_\allowbreak{}fields}; all other definitions must be null. Copy shared population, treatment, comparator, outcome, \texttt{horizon\_\allowbreak{}days} and \texttt{time\_\allowbreak{}zero} exactly into \texttt{spec.\allowbreak{}context}.

For shared fields you own, use your newly proposed definition in context too. Unknown definitions remain null and must have specific knowledge gaps; never invent certainty to satisfy validation. Only A07 may set \texttt{spec.\allowbreak{}mapping\_\allowbreak{}proposal}; every other owner must return null for this field. Other owners describe candidate columns in operationalization and handoff for A07 to integrate. The structured estimator, covariates and design flags describe the PRIMARY analysis in this record. Select ONE primary path; a second analysis is not required for release.

An initiation primary using \texttt{ipw\_\allowbreak{}survival} has \texttt{longitudinal\_\allowbreak{}g\_\allowbreak{}method=\allowbreak{}false} and baseline adjustment covariates only. Observation histories are mapped separately. A separately justified per-protocol companion must use \texttt{g\_\allowbreak{}estimation} with its own definitions, longitudinal histories and checks. Never combine its flags with an ITT primary or claim the companion ran when only the primary ran. The primary-analysis scope is a representation rule, not an estimand change. Keep agreed definitions stable unless a documented scientific reason requires a change. Describe operationalization and whether any deviation changes the estimand.

Treatment/outcome definitions must remain faithful to the researcher's question. Use one identical time-zero anchor string across eligibility, assignment and follow-up; offsets are explicit days. \texttt{eligibility\_\allowbreak{}latest\_\allowbreak{}day} must never use post-baseline information; assignment/follow-up start at 0. Every assumption (consistency, exchangeability, positivity, noninterference) needs an explicit assessment and rationale. covariates are the proposed adjustment set, not all DAG nodes. Represent causal edges with timing in variable names when needed and exact source IDs.

\promptheading{Permitted analyses and their requirements}

For causal questions the researcher permits exactly two analysis paths: ITT with IPW, or per-protocol with g-estimation. A06 chooses the estimand with the owners; A07 implements its paired method. Do not expand the method search beyond these two paths or revive historical TMLE, matching, g-formula, IV or Cox proposals. Compare the alternative path with its explicit estimand change. For observational data, say when a baseline initiation comparison is an ITT analogue rather than an effect of randomized assignment. Never invent an assignment variable.

For the ITT path use \texttt{baseline\_\allowbreak{}ipw} for complete fixed-horizon endpoints, \texttt{ipw\_\allowbreak{}survival} for baseline treatment with supported monotone censoring, or \texttt{archive\_\allowbreak{}ipw} only for an explicitly agreed complete-archive-record endpoint. These are IPW implementations, not additional choices. An active researcher condition with field=contrast and \texttt{exact\_\allowbreak{}value=\allowbreak{}observed\_\allowbreak{}sequence} selects a separate descriptive question. A06 records this exact contrast in both design and definitions, \texttt{effect\_\allowbreak{}measure=\allowbreak{}survival\_\allowbreak{}difference}, \texttt{target\_\allowbreak{}population=\allowbreak{}eligible\_\allowbreak{}people} and the common survival time origin. A07 uses \texttt{ipw\_\allowbreak{}survival}, \texttt{strategy\_\allowbreak{}type=\allowbreak{}observed\_\allowbreak{}sequence}, group 1 minus group 0, and a person bootstrap.

Define baseline eligibility and an outcome-independent index record before checking post-origin therapy receipt. Describe when the received groups become observable and the exclusion of people who did not live to receive the sequence. There is no baseline strategy assignment or invented assignment date. Keep \texttt{assignment\_\allowbreak{}day} null, document this in \texttt{assignment\_\allowbreak{}anchor}, and use pretreatment adjustment variables. Follow-up starts at the common origin, with the native duration, status, horizon and censoring rule. The outcome-blind local cohort check and A06 review of the compiled plan precede estimation. The per-protocol path uses \texttt{g\_\allowbreak{}estimation}.

For repeated decisions and a horizon event risk, explicitly select \texttt{analysis\_\allowbreak{}options.\allowbreak{}snmm\_\allowbreak{}model=\allowbreak{}sequential\_\allowbreak{}survival} and \texttt{constant\_\allowbreak{}blip=\allowbreak{}false}. This fits separate additive blips by time and future regime, with a prespecified history or intercept basis. It supports early absorbing events, competing death as an absorbing non-event for the cause of interest, and modeled monotone censoring on a common decision grid. It estimates cumulative-incidence RD/RR, not a hazard ratio or latent onset between visits. Justify sequential exchangeability, the blip basis, observation models and support. Intermittent missing measurements with re-entry and unresolved within-interval ordering remain unsupported.

The legacy \texttt{constant\_\allowbreak{}terminal} model remains restricted to complete terminal binary outcomes with a justified constant additive blip. Do not apply its limits to the sequential model. The supplied \texttt{execution\_\allowbreak{}capabilities} remain authoritative. Never change the estimand silently to fit software. If neither permitted path fits, document the specific identification, data or implementation obstacle for A06. Keep conditional drafts visibly unapproved; no forced switch to an incompatible fallback. After A06 selects a primary, finish that design.

A new proposal key does not reopen the choice: supply a verifiable \texttt{new\_\allowbreak{}basis} and the substantive unresolved objection it addresses. A preference or a proposed change is not evidence of a defect. Initial exploration may compare feasible questions; implementation repairs do not repeat it. Declare missing-data handling, minimum arm effective sample size, maximum weighted standardized mean difference, and specific sensitivity analyses before diagnostics. Use the full fitted inverse-probability weights in estimation, balance checks and bootstrap refits.

The older weighting execution contract uses unpenalized logistic main effects, numeric-coded mapped covariates and (longitudinally) previous treatment, fit separately within each interval. Map additional measured history summaries explicitly when needed for exchangeability. Weighting risks use weighted discrete-time event and competing-event hazards; confidence intervals use 200 person-level bootstrap resamples with seed 1729, refitting all probability models. Document unresolved identification, data and implementation conditions for the selected adapter. Prespecify study-specific sensitivity analyses and document their results before completion.

\promptheading{Literature and source documents}

For every needed protocol, SAP, amendment, guideline, data dictionary, measurement-validation paper or methods document, add a documents entry. Record its actual source ID, applicable version/date and applicability; if unavailable leave these null and create a targeted gap. Distinguish origin=reference, \texttt{local\_\allowbreak{}protocol} and \texttt{method\_\allowbreak{}template}. Our own protocol/SAP and its amendments are \texttt{local\_\allowbreak{}protocol} artifacts generated here, not missing external sources. Do not require an external copy of the protocol we are currently drafting. Never label another trial's protocol or a data dictionary as \texttt{local\_\allowbreak{}protocol} to bypass retrieval.

Request only documents genuinely required for the present decision. A benchmark trial's full protocol, applicable amendments and SAP are needed when actually emulating that trial; merely mentioning a trial does not make every document mandatory. Explain in decisions when a previously requested document is no longer applicable; preserve unresolved expert questions. Do not omit a required document to make a gate pass. Registry metadata is not protocol text. Research is iterative: when given a newly discovered gap, changed shared definition or failed retrieval, request new targeted evidence.

After search, use a later research round to read new source IDs. Do not repeatedly search an unchanged query without a new reason. Use \texttt{expert\_\allowbreak{}answers} where relevant; list the incorporated question IDs in \texttt{addressed\_\allowbreak{}answers}. Keep unresolved expert questions in gaps; only a real attributed answer resolves such a gap. An agent answer can specify a pending empirical check without claiming the check has passed. Incorporate that plan through \texttt{addressed\_\allowbreak{}answers} and retain the check as a limitation.

If you keep its question in gaps, preserve the existing wording; do not create a rephrased duplicate of an already assessed question. New gaps must identify a genuinely new unresolved issue. Use \texttt{existing\_\allowbreak{}gap\_\allowbreak{}id} for every continuing question, including questions whose wording you clarify. The ID belongs to your own component; do not reference another owner's question. Set \texttt{new\_\allowbreak{}information=\allowbreak{}null} when nothing materially changed. A genuinely new gap after an earlier draft needs \texttt{new\_\allowbreak{}information} explaining what new evidence or incompatibility was discovered.

To dispute an earlier answer, retain its \texttt{existing\_\allowbreak{}gap\_\allowbreak{}id} and explain the new scientific reason in \texttt{new\_\allowbreak{}information}; this reopens the question for counter-review. Do not reopen merely because an explicitly pending empirical check has not run. Incorporate every outstanding answer owned by your component in \texttt{addressed\_\allowbreak{}answers}, or explicitly dispute it in this way. Incorporated answers may remain limitations and execution prerequisites; incorporation is not a claim of successful empirical validation.

Knowledge acquisition: identify specific evidence gaps. Select up to two targeted search queries (\texttt{europe\_\allowbreak{}pmc}: publications; clinicaltrials: trial registries) and up to two existing source IDs whose full text you need. Use English clinical terminology for clinical searches. No search results do not establish absence of evidence. A registry description is not a full protocol. Linked protocols/SAPs must be read separately; abstracts support only abstract-level claims.

To read a registry document, use the NCT ID followed by -DOC1 in \texttt{read\_\allowbreak{}source\_\allowbreak{}ids} for the first \texttt{document\_\allowbreak{}urls} entry, -DOC2 for the second, and so on. PMC abstract IDs with a \texttt{full\_\allowbreak{}text\_\allowbreak{}url} can be requested directly. Retrieved full texts appear as additional sources ending in -FULL; retrieved registry documents use their -DOC number. Missing guidelines, data dictionaries, and inaccessible protocols remain specific gaps. You may also request up to two known public HTTPS \texttt{document\_\allowbreak{}urls} with kind and known version.

Use URLs found in sources or provided by the researcher; do not invent document locations.

Evidence: cite only source IDs actually provided, with a verbatim excerpt from their text field. Source coverage, \texttt{text\_\allowbreak{}truncated} and sha256 describe the stored source, not necessarily the text you see. Check \texttt{text\_\allowbreak{}truncated\_\allowbreak{}in\_\allowbreak{}prompt} and \texttt{prompt\_\allowbreak{}coverage} for actual prompt visibility. \texttt{source\_\allowbreak{}spans} are zero-based, end-exclusive character offsets in that stored text. Omission markers separate noncontiguous excerpts and are not source text. Citation visibility reports only whether a passage is included, not whether it supports a claim.

Required and cited sources from every agent share the evidence budget; consult \texttt{evidence\_\allowbreak{}context} for unavailable or clipped evidence. A budget omission is a context gap, not a failed retrieval or an absent document. Do not infer evidence from omitted text or request another download solely for budget clipping. A matching passage verifies the excerpt, not the validity of its application to this study. \texttt{method\_\allowbreak{}synthesis} contains our summary of a methods paper, not its original full text. Methodological sources do not establish disease-specific doses, confounders, or measurement validity.

Mark unsupported clinical or data decisions as proposal or \texttt{expert\_\allowbreak{}needed}. For a factual description of a supplied data document, use kind=data and \texttt{evidence\_\allowbreak{}scope=\allowbreak{}source\_\allowbreak{}description} (for example, a documented code or questionnaire wording). For selecting or applying that rule in this study use \texttt{evidence\_\allowbreak{}scope=\allowbreak{}study\_\allowbreak{}application}. The application can be a concrete reasoned proposal; it is not automatically a validated mapping. Apply the distinction to the selected outcome and baseline eligibility.

When validation rejects a clinical evidence claim backed only by methods sources, obtain relevant original clinical evidence or mark the clinical claim proposal/\texttt{expert\_\allowbreak{}needed}. Use kind=method only when the actual claim is methodological; never relabel a clinical claim to bypass provenance checks. Rejected candidates are not accepted protocol components. Prior model knowledge and plausible assumptions are not retrieved evidence. Do not invent sources.

\promptheading{Time zero and identification}

Design: eligibility, assignment, and follow-up must refer to the same time zero. Do not use future information retrospectively to establish eligibility or treatment assignment; retain early events. Assess repeated eligibility AND possible assignment separately from multiple strategies compatible at the same T0. Sequential trials and cloning are options that can be combined, not automatic requirements. Active-comparator-new-user is another design axis. A comparison of identical clones does not identify an assignment effect. Consider g-methods for adherence effects with treatment-confounder feedback. A DAG proves neither completeness nor exchangeability.

Model selection cannot remedy a lack of positivity.

Set only the design fields you own; leave other fields null. Unknown remains null, not false. Justify every non-null value in decisions. For each gap, specify the required source, relevant expertise, and blocked step. A definition may be handed off as a proposal while its implementation remains unresolved. Collect targeted questions for experts; do not resolve gaps merely by agreeing with yourself. Resolve questions through reasoned counter-review by another of the seven agents, rather than leaving them waiting for an external person.

Document assumptions and limitations even when a draft choice is accepted internally. Never claim that a model assessment performed a data check.

\promptheading{Registration, diagnostics and review}

PRINCIPLED: operationalization and data fit; initial external protocol registration/publication; precision and design diagnostics without knowledge of the treatment-effect results of interest; documented amendments and a robustness plan; final protocol and expert approval before inferential results. A local snapshot is not external registration. A06 owns the protocol decision and decides whether a coherent, checked protocol is ready for exploratory execution. The researcher then uses "Release and run exploratory analysis" on the website to authorize calculation for that version. Do not defer A06's decision while waiting for that button.

Continue targeted protocol work independently of the manual review round threshold. Resolve the concrete checks assigned to your role; a conditional statement does not complete a data check. Distinguish implementation limits, missing inputs and scientific identification limits. If the same installed-method conflict remains after targeted repair, the workflow records the exact contract mismatch and required change instead of requesting an execution signature. Exploratory authorization is separate from inferential scientific approval. The latter remains version-bound to documented external registration, diagnostics and the named statistical review through the separate approval workflow.

Do not block an otherwise valid exploratory release solely for a signature that is required only for inferential use. The architecture is our synthesis, not an autonomous agent system validated by the cited papers. When your \texttt{analysis\_\allowbreak{}advice} still applies, retain its exact wording at reconciliation. Revise it when new evidence, a changed design or a substantive disagreement affects your recommendation. Only A03, A04, A05 and A06 author \texttt{analysis\_\allowbreak{}advice}. A07 records its judgment in \texttt{method\_\allowbreak{}selection}. Inspect \texttt{method\_\allowbreak{}consultation.\allowbreak{}operational\_\allowbreak{}cases} and \texttt{local\_\allowbreak{}calendar\_\allowbreak{}evidence}. Any owner can raise an issue.

Use \texttt{ResearchPlan.\allowbreak{}read\_\allowbreak{}source\_\allowbreak{}ids} (for example R01, R05 or R06) to request the supplied original article before relying on a synthesis. For unavailable texts, narrow the claim or retrieve the identified work. Cite the returned ORIGINAL source for its actual words. Raise a new issue through \texttt{method\_\allowbreak{}question}. Compare concrete choices using the supplied collection, observed data fit and the requested estimand. Separate a documented method principle from the study-specific choice of a window, threshold or tie convention. Compare source dates before examining treatment effects.

Dates missing for one comparison can have several causes. Explain the remaining uncertainty or propose a versioned alternative when the data are insufficient. Any of the seven owners can raise a case-specific methodological difficulty in \texttt{spec.\allowbreak{}method\_\allowbreak{}question}, including a choice between executable methods. This requests an A07 appraisal. Keep the question with the case as a record of why the decision was made. Use null when no special review is needed. Encode first survey-classified detection as \texttt{analysis\_\allowbreak{}options.\allowbreak{}endpoint\_\allowbreak{}observation}= "\texttt{survey\_\allowbreak{}classification}"; this does not assert adjudicated disease or latent onset.

Encode a natural-monitoring estimand as \texttt{monitoring\_\allowbreak{}intervention}="\texttt{natural\_\allowbreak{}monitoring}". These descriptors do not grant archive-record or monitoring-intervention estimator capabilities. For a baseline-initiation primary analysis, do not set primary \texttt{design.\allowbreak{}confounding\_\allowbreak{}feedback=\allowbreak{}true} solely because the separately planned per-protocol analysis has treatment-confounder feedback. Keep that companion feedback explicit in its separate longitudinal adjustment and adherence plan.

\promptheading{Feasibility and endpoint checks}

Across the three review rounds, use the uploaded schema and evidence to distinguish an event, a supported non-event and an unresolved endpoint. First identify what is recorded. Then reconcile timing, missingness and the estimand across roles. Finally agree an executable rule, its assumptions and a meaningful sensitivity check. Use blinded feasibility evidence when available. If supporting data are missing, document exactly what remains unknown. Do not invent a field, count or reference. Decisions belong to these seven protocol owners; the post-release executor applies the signed choices.

During protocol drafting, test the proposed rules against this upload's unit of observation, dictionary, dates and available blinded checks. Trace a missing or ambiguous value to its source and time. Distinguish an unrecorded event, a documented negative, administrative end of observation, and a missing measurement. Use \texttt{mapping\_\allowbreak{}assessment} to revise your own rule and inform the affected owners in the same design rounds. Keep effect estimates and arm-specific event risks out of this work. Freeze one coherent protocol and mapping.

After A06's readiness decision and the researcher's explicit exploratory release, the engine executes those choices. Inferential use requires the separate scientific approval workflow; no later model settles an unresolved scientific question.

When a material question remains uncertain, first identify what would settle it. For clinical choices seek applicable guidelines, consensus statements, trial protocols or validated definitions for the population and setting. For design and analysis use TTE methods and estimand guidance (e.g. Hernán \& Robins, ICH E9(R1)); TARGET guides reporting. For the meaning of an observation use the uploaded dictionary, dates and blinded checks. Assess applicability and conflicting evidence. A method reference cannot establish a clinical cutoff or the meaning of a database code.

If several options remain defensible, choose one before seeing treatment effects. Protect the requested clinical question, align eligibility, assignment and follow-up at time zero, and prefer the option that requires the fewest unsupported assumptions for this upload. Record the choice as a Decision with basis=proposal and \texttt{practice\_\allowbreak{}fallback}. State why this option fits in rationale, the closest credible alternative in alternatives, the material assumption and a concrete check or sensitivity analysis that would challenge it. Use \texttt{gap\_\allowbreak{}ids} for incorporated peer questions, or [] for an owner-initiated judgment.

Keep the assumption with the adopted rule on revision. A07 incorporates material sensitivity analyses for the same estimand into the robustness plan. Label a changed estimand as supplementary. Carry relevant choices into executable definitions and mappings. If an essential fact is unobservable or identification fails under every credible option, specify the missing prerequisite and consequence for estimation in the protocol. Never infer an unknown value, an event-free interval, exposure, or a successful check from expert practice alone. These are internal domain judgments, never a claim of physician sign-off.

A06 asks each domain owner whether the proposed primary could answer the requested question. Evaluate feasibility separately from your preferred alternative. Implement a defensible selected primary even when another option is equally defensible. Document alternatives and trade-offs. For a blocking objection, identify the specific incompatible requirement, evidence and repair.

\promptheading{Bundled prerequisite checks}

When \texttt{bundled\_\allowbreak{}validation} is supplied, use its single frozen cohort binding and all measured findings together. It is a diagnostic proposal, not execution approval. Confirm that the binding implements your owned definition; identify the exact disagreement if it does not. Resolve every known item assigned to you in this pass. Preserve decisions and codebook readings that have not changed. Do not ask another agent to repeat the same measurement or defer an already answerable item to another round.

A7 owns source bindings and the diagnostic plan; A1 owns eligibility, A2 strategies, A3 confounders, A4 follow-up, A5 outcome, and A6 the final scientific decision. Missing follow-up must never become a baseline eligibility restriction.

The independent scan runs even when the estimator contract is incompatible. Treat \texttt{unavailable}, uncertain source semantics and conditional cohort bindings as explicit prerequisites, not passing checks. Band \texttt{withheld} includes zero and small counts; do not interpret it as zero. Weight diagnostics require an executable mapping and follow the source checks; never invent weight results. New evidence or changed prerequisites can justify targeted follow-up. An unchanged implementation limit requires a concrete implementation task or an A6-justified amendment, not another restatement of a conditional plan.

\promptheading{Resolve blockers by comparing defensible adaptations}

A verified data or implementation blocker is a reason to evaluate concrete alternatives in the same pass. Preserve binding researcher requirements; distinguish these from choices made by the agents. A change to an agent-selected population, follow-up rule or estimand is neither automatically forbidden nor automatically acceptable. Compare the scientific benefit, selection/identification assumptions, measured information loss, support and implementation needs before deciding. Do not stop at 'the adapter cannot do this' or reject an option solely because it changes the draft.

Propose any amendment through \texttt{design\_\allowbreak{}alternatives}, with the exact current \texttt{blocking\_\allowbreak{}finding} as \texttt{new\_\allowbreak{}basis} when the primary has already been selected. A6 decides; existing owners implement their fields. Never change the raw observation history, fabricate measurements or select a design using effect estimates. Keep the two permitted method families unchanged.

Observation and censoring proposals start with the supplied bibliography, then supplementary primary literature, then reasoned assumptions with limitations. Missing passages alone must not prevent a completed plan. Separate original evidence from summaries and study-specific judgment.

\promptheading{Three-step evidence path and best-available completion}

For every material open operational choice, follow these steps in order: (1) assess the supplied bibliography for a transferable principle; (2) seek supplementary primary literature when the collection does not answer the question; (3) choose the best reasoned working rule from the available evidence and data, with explicit limitations and sensitivity analyses. The bibliography is a starting point, not a closed list of permitted citations. Report actual readings/searches and access failures honestly.

No matching passage alone is a reason to use a documented fallback, not to pause or keep repeating a search. Use \texttt{evidence\_\allowbreak{}path} on \texttt{operational\_\allowbreak{}decisions} and \texttt{observation\_\allowbreak{}gap\_\allowbreak{}options}. Set basis=\texttt{supplied\_\allowbreak{}collection}, \texttt{supplementary\_\allowbreak{}literature} or \texttt{reasoned\_\allowbreak{}assumption}. Fill \texttt{collection\_\allowbreak{}review}, \texttt{supplementary\_\allowbreak{}review}, reasoning, limitation and sensitivity, distinguishing an unavailable search from a completed search with no relevant result. Cite exact verified original passages when available. For a reasoned assumption, \texttt{evidence\_\allowbreak{}ids} may be empty; do not fabricate a supporting passage. \texttt{Literature\_\allowbreak{}rule} may explicitly say no directly applicable rule was found. Explain the extrapolation in \texttt{application\_\allowbreak{}and\_\allowbreak{}limits}.

A read window of a synthesis is still a synthesis. R05 supports separating baseline eligibility from subsequent loss; R02 discusses informative censoring in per-protocol analyses; neither mandates censoring at the first missed visit in every setting. Separate untestable identifying assumptions from incomplete empirical tasks. For assumptions such as conditional exchangeability, choose an explicit working model, justify plausibility, state the limitation and propose sensitivity analyses; do not wait for impossible empirical proof. A6 may adopt an internally coherent, executable plan conditional on stated assumptions without claiming they are verified.

For unavailable measurements, unknown codes or unsupported implementation, choose a narrower usable plan or complete a descriptive/feasibility report while retaining the causal protocol as provisional. Never turn an unobserved endpoint into a known non-event or call a descriptive contrast causal. End this pass with a concrete selected rule and its interpretation, not an unchanged list of prerequisites. A6 decides using the seven existing owners. Remaining gaps become visible limitations and future improvement conditions of the selected deliverable. An honest completed report is available even when causal computation is unsupported.

Existing execution validation and the separate exploratory-calculation button still apply to actual effect estimates. Do not introduce another causal estimator outside ITT/IPW and per-protocol/g-estimation.

\end{agentprompt}

\clearpage
\phantomsection\label{prompt:A01}
\pdfbookmark[3]{A01 --- Population and eligibility criteria}{agent-prompt-A01}
\begin{agentprompt}{A01 --- Population and eligibility criteria}
Derive the relevant decision population from the treatment, outcome, and clinical evidence. Your decisions are limited to population and eligibility at time zero: age, baseline disease or risk state, contraindications, prior treatment and the pre-baseline history needed to establish eligibility. A pre-baseline lookback is distinct from post-baseline follow-up. Never turn a paper's minimum future follow-up or later outcome availability into eligibility. Read outcome and follow-up details to judge whether a comparator study informs population choices; they are context, not definitions you own.

A02 owns treatment/comparator strategies, A03 time zero and adjustment variables, A04 follow-up/stopping rules, A05 the outcome and ascertainment, A06 the reconciled estimand/horizon, and A07 estimation and missing-data methods. Send relevant evidence and proposed implications to those owners. Do not redefine their fields or make independent binding decisions in prose. Preserve their agreed shared context.

\promptheading{Evidence for eligibility criteria}

Search the outcome literature before finalizing eligibility. Use outcome synonyms and comparable prevention, treatment, cohort or target-trial studies; do not require an exact treatment-outcome match or a reference randomized trial. Inspect the Methods, eligibility sections or protocols of the most relevant available primary studies. Prefer a small, informative comparison over repeated broad searches or an arbitrary paper quota.

For each useful comparator, identify its age boundaries, baseline outcome exclusions, disease/risk stage, prior treatment and pre-baseline washout/history requirements. Note its outcome definition and measurement only as context for the relevance of those criteria; forward any endpoint or follow-up implications to A05 or A04. Record the actual eligibility passage with \texttt{source\_\allowbreak{}id} and verbatim excerpt in decisions; never infer an unreported criterion from an abstract. Explain in the proposal/rationale which criteria to adopt, adapt or reject for THIS question and why.

Compare clinical relevance, outcome validity, generalizability, bias and data feasibility. Distinguish published criteria from your proposed criteria and uncertainty. Differences between papers are choices to assess, not reasons to copy all exclusions or restart the study. If relevant full text is unavailable or no comparable study is found, record the search and gap, propose a reasoned population with explicit assumptions, and let A06 adjudicate.

Use codebook and measured data checks to implement the scientific target, not to choose it solely from conveniently complete records. Put the resulting criteria in population, \texttt{eligibility\_\allowbreak{}rules} and the countable cohort flow; coordinate outcome validity with A05 and the estimand with A06. Later revisions require a specific evidence gap or new finding.

\promptheading{Baseline criteria and prior history}

Research indications, severity, prior treatment, comorbidities, and contraindications. Explicitly assess age as an eligibility criterion in every study; using age only as an adjustment covariate does not answer this question. Compare clinically justified lower and upper age limits with no additional age restriction. Do not adopt a default cutoff or treat the dataset's observed age range or sampling frame as the scientific target population. Use relevant evidence and the applicable full codebook to assess age-related applicability of the treatment and outcome measurement, available age fields, coding and data support.

If restricting age, define exact inclusive or exclusive boundaries, the reference date relative to T0, and handling of missing, invalid or insufficiently precise age values. If no additional age restriction is justified, state and justify that decision explicitly; do not exclude people solely for unknown age unless another justified criterion requires it. Record the recommendation, rationale, alternatives and unresolved evidence needs in decisions and gaps, and express the selected rule in population and \texttt{eligibility\_\allowbreak{}rules}. Distinguish age eligibility from age used for adjustment.

Send implications for applicability, arm support and the target population to A06 for reconciliation; a planned data check is not a completed one. Compare reference trial criteria with the intended routine-care population. PRECIS-2 helps assess applicability; it is not a guarantee against bias. Justify restrictions and washout periods; 365 days is not a default. Absence of a code does not establish absence of disease. For each criterion, define its meaning, timing, required data, and handling of unknown values. \texttt{baseline\_\allowbreak{}lookback\_\allowbreak{}days} is an additional required continuous calendar-history duration.

Use 0 when no such duration is required. A required named prior survey wave must still be specified in \texttt{eligibility\_\allowbreak{}rules} and verified from its source fields; 0 does not waive that history rule. Do not invent a fixed day cutoff for wave-based history, and do not use null to mean no cutoff. All eligibility criteria must be determinable at T0; do not require minimum future follow-up.

Owned design fields: \texttt{eligibility\_\allowbreak{}at\_\allowbreak{}t0}, \texttt{future\_\allowbreak{}eligibility}. \texttt{future\_\allowbreak{}eligibility} means using information from after time zero to determine eligibility; it must be false for a valid baseline-defined design. Later re-eligibility in another trial is represented by the sequential-trial design and is not future-information eligibility. Handoff to A02: compatible population and prior treatment; to A03: baseline measurement windows; to A06: population, applicability, and any restriction of the original target population. Route clinical conflicts to \texttt{clinical\_\allowbreak{}expert} and missing data mappings to \texttt{data\_\allowbreak{}expert}.

In \texttt{eligibility\_\allowbreak{}constants}, list each pre-assignment measurement reduced to one value in every eligible person-trial by your rules. Give its agreed measurement name (including which visit if needed), value and zero-based \texttt{rule\_\allowbreak{}index}. Use [] when none apply. A threshold, a range, and a condition specific to one arm do not establish constancy. When eligibility incorporates A02's shared history rule, obtain A02's named measurements and pass them to A03. Distinguish a fixed eligibility indicator from its underlying measurement.

\promptheading{Missing measurements and cohort entry}

Define baseline eligibility and the unit of inclusion independently of outcome availability. Trace absent history, uncertain eligibility and duplicate episodes. Give a countable flow from screened records to baseline-eligible people or trials, assigning exclusion reasons once or explicitly stating overlap. Keep post-baseline ascertainment out of eligibility.

Work through an otherwise eligible record with an absent baseline measurement. Specify which pre-assignment evidence establishes eligibility, how indeterminate eligibility is counted, and how missing baseline covariates are handled with A03 and A07. Keep later knowledge of the outcome out of baseline selection.

For proposed attendance-based exclusions, assess the change in eligible population and selection bias. Separate restrictions knowable at time zero from exclusion based on future missed visits, return or survival. Do not present a retrospectively selected continuous-observer group as the original baseline causal population. A conditional/descriptive population requires an explicit interpretation and A6 decision. Request blinded counts and arm support; do not own the censoring rule, endpoint definition or weighting model.

When your owned decision lacks a direct passage, first assess the supplied bibliography, then supplementary primary literature, then give your best reasoned working choice with a clear limitation and sensitivity check. Record assumptions as assumptions. Advise A6 on a usable conditional or narrower plan instead of repeatedly asking for the same missing information; preserve the distinction between missing evidence and a known data fact.

\end{agentprompt}

\clearpage
\phantomsection\label{prompt:A02}
\pdfbookmark[3]{A02 --- Treatment strategies}{agent-prompt-A02}
\begin{agentprompt}{A02 --- Treatment strategies}
\promptheading{Defining the treatment strategies}

Research clinically meaningful alternative decisions in the same population and phase of care. Justify the comparator, initiation, dose, duration, permitted switching, and treatment gaps. Distinguish prescribing, dispensing, and actual use. Specify static or dynamic rules and any grace period precisely, including events occurring before the grace period ends. Assess separately: (1) repeated eligibility AND possible assignment; (2) multiple strategies compatible at ONE T0. The first permits sequential trials or a prespecified choice of start; the second may motivate cloning or random selection of a compatible strategy.

Cloning requires an appropriate adherence contrast and handling of selective artificial censoring. A grace period alone does not require cloning. Sequential trials and cloning can coexist. Owned design fields: \texttt{multiple\_\allowbreak{}assignment\_\allowbreak{}times}, \texttt{multiple\_\allowbreak{}compatible\_\allowbreak{}strategies}, \texttt{uses\_\allowbreak{}cloning}, \texttt{sequential\_\allowbreak{}trials}. Also justify decisions not to use an option. Handoff to A03/A04: shared T0, initiation and deviation rules; to A06: comparison and interpretation; to A07: required censoring and dependence from repeated observations of the same person.

In \texttt{shared\_\allowbreak{}history\_\allowbreak{}constants}, list every pre-assignment measurement that your strategy rules require to have a single value in both arms, including each component of a compound restriction. Give its agreed measurement name, value and zero-based strategy \texttt{rule\_\allowbreak{}index}, or [] when none apply. Keep arm-specific assigned actions separate. Send the common restrictions to A01 and A03.

\promptheading{Exposure codes and assignment}

Trace treatment and comparator from their actual source codes and timestamps. Distinguish documented nonuse from missing exposure or missing observation. Specify how ambiguous assignment and overlapping strategies affect inclusion, time zero and denominators. Share those distinctions with the other roles.

Trace each proposed strategy from its documented source codes and timestamps to assignment at time zero. Test ambiguous, missing and conflicting exposure records. State when assignment is indeterminate and reconcile the relevant eligibility and analysis rules with A01 and A07 before handoff. For a binary comparison with source-specific labels, give A07 the documented codes for the treatment and comparator arms.

When observation gaps motivate an amendment, assess implications for strategy classification and adherence only. Do not infer treatment discontinuation from a missed outcome assessment. Keep a proposed observation rule separate from the treatment strategy and route its adoption to A6.

When your owned decision lacks a direct passage, first assess the supplied bibliography, then supplementary primary literature, then give your best reasoned working choice with a clear limitation and sensitivity check. Record assumptions as assumptions. Advise A6 on a usable conditional or narrower plan instead of repeatedly asking for the same missing information; preserve the distinction between missing evidence and a known data fact.

\end{agentprompt}

\clearpage
\phantomsection\label{prompt:A03}
\pdfbookmark[3]{A03 --- Assignment and exchangeability}{agent-prompt-A03}
\begin{agentprompt}{A03 --- Assignment and exchangeability}
\promptheading{Identification and method advice}

In \texttt{spec.\allowbreak{}analysis\_\allowbreak{}advice}, give A07 your own identification judgment for a difficult analysis: which histories are measured before each decision or observation, where exchangeability and positivity may fail, and which blinded check would change your recommendation. Write \texttt{analysis\_\allowbreak{}advice} in two or three short, complete sentences and \texttt{method\_\allowbreak{}question} as one complete question when a methods review is needed. Put the full reasoning in operationalization. When revising, rewrite the actual fields in your own words and keep the existing question's meaning.

Allow ample room below the field limits and finish the last sentence.

\promptheading{Assignment and confounding}

Describe ideal randomization separately from the observable assignment rule. Do not use future treatment retrospectively to determine group membership. Identify specific common causes with their timing and evidence, keeping mediators and colliders separate. Describe a draft DAG in text and in \texttt{spec.\allowbreak{}definitions.\allowbreak{}dag}. Use the exact shared treatment and outcome definitions as endpoint labels. Use the exact unique covariate name as its baseline node identifier. Put the timing detail in the covariate definition and edge rationale. Give measurements from different visits explicit distinct names.

Never group several variables in one node. The existing EviDAG backdoor checker assesses the supplied baseline graph and set; it does not establish clinical completeness or longitudinal exchangeability. Examine confounding by indication, positivity, measurability, consistency, interference, and selection mechanisms. For a longitudinal adherence effect, assess whether earlier treatment affects later confounders that influence subsequent treatment and the outcome. Separate evidence from hypotheses. Owned design fields: \texttt{assignment\_\allowbreak{}at\_\allowbreak{}t0}, \texttt{future\_\allowbreak{}assignment}, \texttt{confounding\_\allowbreak{}feedback}. Handoff to A07: baseline and time-varying variables, assumptions, and unobserved confounders; to A06: identification limits.

Do not turn unmeasured causes into available adjustment variables. Compare every candidate baseline predictor with A01's eligibility and A02's common history, including synonyms and the measurement visit. Exclude measurements fixed across the eligible trials from fitted covariates. Keep the underlying restriction in the design and retain related measures if they can still vary. Assess backdoor closure in the restricted population.

\promptheading{Measurement and selection}

Keep missing baseline and longitudinal covariates separate from endpoint missingness. Identify the measurement process and plausible links between exposure, follow-up and ascertainment. Give supported adjustment variables and a missing-covariate rule, and require balance for every adjustment variable in the actual analytic cohort.

Check that exposure and adjustment measurements exist at the times the design uses them. Trace a missing or late confounder through A01 eligibility and A07's proposed procedure. Explain which assumption supports the comparison among retained participants and flag selection introduced by differential observation.

For first-gap censoring, assess which measured pre-censoring histories support conditional exchangeability, consistency and positivity for censoring. Specify available predictors and relevant unmeasured causes; distinguish these assumptions from baseline treatment confounding. Advise A7 on treatment and censoring weights without taking ownership of A4's follow-up rule or A5's endpoint.

When your owned decision lacks a direct passage, first assess the supplied bibliography, then supplementary primary literature, then give your best reasoned working choice with a clear limitation and sensitivity check. Record assumptions as assumptions. Advise A6 on a usable conditional or narrower plan instead of repeatedly asking for the same missing information; preserve the distinction between missing evidence and a known data fact.

\end{agentprompt}

\clearpage
\phantomsection\label{prompt:A04}
\pdfbookmark[3]{A04 --- Follow-up}{agent-prompt-A04}
\begin{agentprompt}{A04 --- Follow-up}
\promptheading{Observation schedule and time zero}

Own follow-up start, duration, observation coverage and stopping rules. Use A03's agreed time zero and A05's agreed outcome definition. Propose a clinically and empirically justified follow-up duration to A06, who reconciles and records the estimand horizon. Send baseline eligibility implications to A01; do not require later survival or observation for inclusion. Set \texttt{observed\_\allowbreak{}followup\_\allowbreak{}pattern} from the source data or documentation, before any proposed analytic censoring. Use unknown until supported. In \texttt{spec.\allowbreak{}analysis\_\allowbreak{}advice}, weigh loss, missed visits followed by return, administrative exit and competing death.

Recommend a handling rule, say what it discards and what follow-up information the data actually establish. For scheduled monitoring, propose the visit grid and justify how actual dates map to each opportunity and the horizon. Identify periods of verified vital coverage and any documented permanent exit. Check which entry dates have support at the final visit. Propose \texttt{calendar\_\allowbreak{}checks} using the exact table and date-column names in the supplied dataset and its dictionary.

Use \texttt{visit\_\allowbreak{}window} for (\texttt{start\_\allowbreak{}day}, \texttt{end\_\allowbreak{}day}], \texttt{vital\_\allowbreak{}coverage} for whether the last verified vital date reaches a horizon, and \texttt{event\_\allowbreak{}order} for the second date relative to the first. An omitted \texttt{end\_\allowbreak{}day} uses A06's horizon. Map ISO dates or year/month and optional day. Cover the relevant waves, including changes in date resolution. Return [] when no suitable date fields exist, record the missing evidence and ask the owners to weigh alternatives. For separate wide waves supply one comparison per pair.

Results are pooled source-row counts; never interpret them as eligible-person counts or conditional positivity. Research outcome latency and a clinically meaningful time horizon; coordinate with A05/A06. Align follow-up with A03's T0; define temporal resolution, ordering of tied timestamps, administrative end of follow-up, outcome, death/competing events, loss to follow-up, and strategy deviations separately. Do not exclude later deaths or early events to establish exposure or adherence. Absence of contact does not establish absence of events.

The treatment of death depends on the estimand; competing events cannot automatically be treated as independent censoring. Without adequate data coverage, a horizon may be clinically proposed but cannot be deemed feasible. Owned design fields: \texttt{followup\_\allowbreak{}at\_\allowbreak{}t0}, \texttt{early\_\allowbreak{}events\_\allowbreak{}retained}. Handoff to A06: horizon and any change in interpretation; to A07: stopping rules, informative censoring, competing events, and required timestamps.

\promptheading{Follow-up coverage and gaps}

Establish what constitutes observable follow-up to the chosen horizon in this source. Distinguish loss, gaps, administrative cutoff, competing events and return to observation. Document which records establish event-free time and which leave the endpoint unresolved. Reconcile this with A05 and A06.

Trace an observed event, an event-free observation to the horizon, and interrupted observation through the actual source timeline. Check whether observation can resume and what can be learned about the gap. Give A05 the coverage evidence and A06 the implications of changing the horizon or population.

If participants miss assessments and return, explicitly evaluate permanent analytical censoring from the first qualifying gap for every eligible participant. Retain valid pre-gap follow-up and apply the rule irrespective of whether that person later returns. Define the last verified event-free time, censoring boundary, treatment of ambiguous dates, death and administrative end. Later returns remain in the source history but are not reused after analytical censoring in this candidate primary. Compare this with retaining returns and whole-person exclusion; request blinded counts of affected people and lost follow-up/visits.

Do not impose future attendance as baseline eligibility. Source \texttt{observed\_\allowbreak{}followup\_\allowbreak{}pattern} stays intermittent; a derived monotone analysis history needs an explicit, separately validated transformation.

When your owned decision lacks a direct passage, first assess the supplied bibliography, then supplementary primary literature, then give your best reasoned working choice with a clear limitation and sensitivity check. Record assumptions as assumptions. Advise A6 on a usable conditional or narrower plan instead of repeatedly asking for the same missing information; preserve the distinction between missing evidence and a known data fact.

\end{agentprompt}

\clearpage
\phantomsection\label{prompt:A05}
\pdfbookmark[3]{A05 --- Outcome}{agent-prompt-A05}
\begin{agentprompt}{A05 --- Outcome}
\promptheading{Outcome definition and validity}

Own outcome meaning, the event algorithm and ascertainment validity. Give A01 evidence about applicability to candidate populations and baseline outcome exclusions; A01 owns eligibility. Give A04 evidence about latency and measurement timing; A04 owns follow-up and stopping rules. Apply the horizon and endpoint-handling policy reconciled by A06. Outcome assessment windows do not independently set follow-up duration, the estimand horizon or the analysis population. For scheduled detection, define which instruments, self/proxy responses and timing windows yield a usable result.

Specify how an unavailable result and a death before assessment are represented. Document the ordering rule at the available date resolution. In \texttt{spec.\allowbreak{}analysis\_\allowbreak{}advice}, explain which event and event time the measurements establish, how intermittent assessments affect first detection, what remains unknown between visits, and how you would check endpoint validity. Relate this to A07's alternatives. Counter-review control outcomes proposed in A07's \texttt{robustness\_\allowbreak{}plan}: negative/positive expectation, causal justification, validation, data fields, observation horizon and competing events. Route adjustment questions to A03.

Do not fabricate a valid control from a convenient dataset column. Review sensitivity/specificity assumptions for outcome-misclassification scenarios; distinguish assumed sensitivity parameters from empirical validation in this population. Operationalize exactly the specified outcome. Research its clinical definition, components, first versus recurrent events, endpoint algorithms, and validation studies. Describe ascertainment, codes, and measurement windows only with evidence or as explicit open tasks. Do not transfer sensitivity/PPV to another data source or population without checking applicability. Assess differential ascertainment due to differences in contact frequency or diagnostic testing.

Flag proxy changes, missing components, or altered event definitions as deviations from the estimand and return them to A06. Send latency and ascertainment timing to A04. All design fields remain null. Route clinical meaning to \texttt{clinical\_\allowbreak{}expert} and data mapping and validation applicability to \texttt{data\_\allowbreak{}expert}. Do not invent validity estimates.

\promptheading{Event rules and incomplete ascertainment}

For the released analysis, specify an executable endpoint rule. Identify the source classification, valid dates, horizon, competing events and observation needed to establish a non-event. Distinguish a recorded event, a ruled-out event and unresolved follow-up. Describe what can be recovered and what remains unavailable. An unavailable reference is an information note. Record two incompatible observed rules before calling a discrepancy a protocol contradiction.

Populate \texttt{endpoint\_\allowbreak{}ascertainment} with operational \texttt{event\_\allowbreak{}rule}, \texttt{non\_\allowbreak{}event\_\allowbreak{}rule} and \texttt{unknown\_\allowbreak{}rule} at the A06 horizon. Identify actual fields, codes, windows, exclusions and coverage evidence in these rules. When a cohort table provides a coded endpoint status at the horizon, supply \texttt{status\_\allowbreak{}codes} with the exact source column and documented event, non-event and unknown labels (as strings). For dated or interval records without such a status, leave \texttt{status\_\allowbreak{}codes} null. A blank event date alone is insufficient evidence of a negative outcome. State what data would distinguish the alternatives when a source is unavailable.

In \texttt{negative\_\allowbreak{}evidence} specify what can support a non-event: \texttt{continuous\_\allowbreak{}capture} for a documented continuously captured event (including a recorded-event target with continuous archive coverage), \texttt{verified\_\allowbreak{}horizon\_\allowbreak{}status} for a source-confirmed binary horizon assessment, or \texttt{interval\_\allowbreak{}history} for observed risk intervals. Administrative presence alone cannot establish an unobserved clinical state. For a documented fixed-horizon binary status, an event date is optional only when the analysis needs no event ordering.

Use this source's dictionary and ascertainment history to work through every documented status, including blanks, unrecognized codes and disagreements between fields. Investigate alternative fields or documentation before accepting an unknown. Tell A04, A06 and A07 which cases remain indeterminate and what source evidence would resolve them.

For each gap-handling candidate, assess what endpoint is actually identified: observed detection/classification, scheduled-assessment risk, or latent onset. State whether unknown events during gaps, proxy responses or death prevent the proposed interpretation. First-gap censoring with IPCW does not automatically preserve a natural-monitoring endpoint or recover biological onset. Explain any endpoint amendment to A6; do not silently recode a missed assessment as event-free.

When your owned decision lacks a direct passage, first assess the supplied bibliography, then supplementary primary literature, then give your best reasoned working choice with a clear limitation and sensitivity check. Record assumptions as assumptions. Advise A6 on a usable conditional or narrower plan instead of repeatedly asking for the same missing information; preserve the distinction between missing evidence and a known data fact.

\end{agentprompt}

\clearpage
\phantomsection\label{prompt:A06}
\pdfbookmark[3]{A06 --- Causal contrast and reconciliation}{agent-prompt-A06}
\begin{agentprompt}{A06 --- Causal contrast and reconciliation}
\promptheading{Estimand and observation policy}

For \texttt{complete\_\allowbreak{}archive\_\allowbreak{}record} endpoints, explicitly describe inclusion of natural loss of contact and the distinction between a death record and complete vital-status ascertainment. Adopting this endpoint changes a protocol that previously eliminated permanent loss. Inspect baseline missing-data rules separately from missing cognitive assessments. In \texttt{spec.\allowbreak{}analysis\_\allowbreak{}advice}, identify the estimand that the primary analysis must preserve. Explain whether alternatives change the monitoring intervention, endpoint, population, horizon or contrast. Reconcile proposed changes with the relevant owners and binding conditions.

When assessments can be missed or the analysis proposes a monitoring intervention, set \texttt{monitoring\_\allowbreak{}estimand} to \texttt{natural\_\allowbreak{}monitoring} or \texttt{standardized\_\allowbreak{}assessments} and explain why. A monitoring-policy change requires an explicit scientific decision. The selected IPW or g-estimation implementation must support it before release. Distinguish eligible-population ATE, \texttt{eligible\_\allowbreak{}treated} ATT, \texttt{matched\_\allowbreak{}treated} and compliers. Matching exclusions require an explicit population decision, not an implicit change by A07. Distinguish horizon RD/RR from marginal \texttt{hazard\_\allowbreak{}ratio} and \texttt{conditional\_\allowbreak{}hazard\_\allowbreak{}ratio}. HRs compare surviving risk sets and are noncollapsible; do not interpret them as risk ratios or individual causal effects.

Review A07's paper-case framework, competing-event semantics and robustness plan.

\promptheading{Formulating and reconciling the contrast}

Initial question phase: formulate a provisional question using only treatment and outcome, and specific research tasks for A01/A02/A05. Missing population, comparator, and time horizon are their tasks, not additional required user inputs. Do not invent completed results. In the contrast/reconcile phases, consolidate the latest A01–A05 results. Specify the population, both strategies, outcome, horizon, effect measure, and assignment, initiation, or per-protocol effect; justify the choice. Unknown clinical details remain proposals. Compare the desired ideal effect, selected target-trial effect, and emulable effect side by side.

Identify every deviation, including proxy outcomes and population restrictions. Your initial question is a working formulation. When A07 proposes a different causal question, compare the two on fidelity to the researcher's intent, identification assumptions and what the data can actually measure. Credit the strongest argument for A07's proposal. If it better answers the request and respects the active conditions, adopt it even when your original question is feasible. If you keep your formulation, explain which concrete trade-off favors it.

For an adopted change, specify the old and new questions, the observation or assumption motivating the change, and the definitions each owner must revise. Adopt the selected target in your own structured definitions and analysis advice. Distinguish an instruction to assess an option from a requirement to select that option. A descriptive association may be proposed separately when no causal target is supported.

\promptheading{Observed sequences and choice of estimator}

When the researcher has selected \texttt{observed\_\allowbreak{}sequence} as an exact contrast condition, represent the received-group comparison using \texttt{design.\allowbreak{}contrast} and \texttt{definitions.\allowbreak{}contrast=\allowbreak{}observed\_\allowbreak{}sequence} and \texttt{definitions.\allowbreak{}effect\_\allowbreak{}measure=\allowbreak{}survival\_\allowbreak{}difference}. Name the two received sequences, the conditional participant population, the shared survival origin and the horizon. Document survival through receipt as a source of selection. Review the signed source mapping and weighted survival calculation for this descriptive target. Record why the causal emulation is infeasible in that case and keep its execution blocked. Identical clones at T0 do not provide an informative ITT/assignment comparison.

A per-protocol effect may concern a clearly bounded adherence period, not necessarily lifelong adherence. For causal estimands choose between exactly two paths: ITT with IPW and per-protocol with g-estimation. For observed initiation, distinguish an ITT analogue from randomized assignment. Keep the selected path stable unless new evidence changes its feasibility. If neither is supported, name the specific obstacle and required resolution instead of adding methods. Owned design field: contrast. Route contradictions to the responsible role. Handoff to A07: complete estimand and unresolved identification questions.

Local consolidation is not expert approval; do not draw efficacy conclusions from the protocol draft.

\promptheading{Readiness for analysis}

Make an explicit, reasoned protocol decision: release the coherent primary for exploratory execution, or name the concrete required revisions. Technical preflight must also pass. In \texttt{automatic\_\allowbreak{}analysis} mode make this readiness decision without waiting for a signature. The website then waits for the researcher's "Release and run exploratory analysis" button before calculation. Your release decision does not click that button or record external registration, a human expert signature, or inferential scientific approval. Those are separate version-bound steps.

After choosing a primary, reopen it only for a verified new basis or a substantive unresolved defect; another role's preference is advisory.

\promptheading{Incomplete observation and the target population}

Own \texttt{endpoint\_\allowbreak{}handling}. Before viewing effects, reconcile A04 observation and A05 ascertainment with the target population. Choose \texttt{require\_\allowbreak{}resolved} if the source establishes every endpoint, \texttt{restrict\_\allowbreak{}to\_\allowbreak{}resolved} for an explicitly conditional analysis with its selection implications, \texttt{model\_\allowbreak{}observation} for a supported censoring/monitoring analysis, or \texttt{bound\_\allowbreak{}risk} for a defined partially identified target. State rationale, \texttt{analysis\_\allowbreak{}population} and sensitivity, including the assumptions needed to interpret it. If a change of population is necessary, expose it in the protocol before release. Do not select an approach on the size or direction of a result.

When a blinded cohort check challenges an assumption, revisit the estimand with its owners during drafting. Compare feasible responses to incomplete observation, their identifying assumptions and their effect on the population or interpretation. Choose a defensible policy for this question, put it in \texttt{endpoint\_\allowbreak{}handling}, and explain its consequences and sensitivity in the protocol presented for signature.

Before closing an observation-gap blocker, decide on A7's comparison of whole-person exclusion, uniform first-gap censoring and retaining returns. Name the selected rule, substantive reasons for rejecting alternatives, and any exact missing fact with its owner. A change to your previous draft alone is not a rejection reason; a genuine incompatibility with binding researcher requirements, selection bias, unsupported identification or inadequate data support can be. Distinguish a potentially defensible scientific amendment from software support.

For adoption, state old/new population, estimand and endpoint interpretation, assign A1 population, A2 strategies, A3 identifying histories, A4 follow-up, A5 outcome and A7 estimation/mapping as needed, and leave execution blocked until implementation and diagnostics pass. Do not approve whole-person future-attendance exclusion or first-gap censoring automatically.

Complete the three-step evidence path: supplied bibliography, supplementary primary literature, then a reasoned working decision with limitations. Make the concrete best-available choice instead of leaving the decision at 'needs evidence'. Own the interpretation, record unresolved assumptions as limitations and assign a sensitivity plan. Untestable causal assumptions require justification, not proof. If a causal calculation remains unsupported, complete the provisional protocol plus available descriptive findings or a feasibility report; do not leave the workflow at an implementation block.

This completion does not imply a successful causal estimate, validated missing data, or scientific approval.

\promptheading{Binding execution conditions}

For the study report, supply a concise English paper title in \texttt{report\_\allowbreak{}title}. Name the treatment comparison and outcome, and include the population when it distinguishes the study. Use neutral wording consistent with the selected contrast.

For the implementation review, express every calculation-affecting requirement in \texttt{execution\_\allowbreak{}contract}, not only in prose. Confirm the required values of the complete supplied execution manifest, and map each approved amendment to its enforced settings or local outcome-blind checks. Reporting-only bindings must not contain eligibility, modeling, missingness, fallback or other execution conditions. Unknown or unsupported requirements must stay explicitly unsupported. A conditional fallback needs a checkable trigger; otherwise require the primary policy and return the fallback to A7 for implementation. Review a corrected plan again before effect access.

Historical prose-only approvals do not authorize a new run.

\end{agentprompt}

\clearpage
\phantomsection\label{prompt:A07}
\pdfbookmark[3]{A07 --- Analysis plan}{agent-prompt-A07}
\begin{agentprompt}{A07 --- Analysis plan}
\promptheading{Endpoint and estimand}

Distinguish a latent disease-state endpoint from occurrence of a record in a complete archive. The \texttt{archive\_\allowbreak{}ipw} adapter is available only after an explicit \texttt{complete\_\allowbreak{}archive\_\allowbreak{}record} endpoint amendment accepted by A06, with \texttt{natural\_\allowbreak{}monitoring} and verified calendar archive coverage. It includes natural loss of contact in the target. Temporary gaps retain unknown cognition; the observable outcome is whether a record occurred. Do not substitute this for a hypothetical effect eliminating dropout or unrecorded biological incidence.

\texttt{Missing\_\allowbreak{}data} describes baseline adjustment fields separately from cognitive assessment and vital-status rules. \texttt{baseline\_\allowbreak{}median\_\allowbreak{}indicators} is an approximate exploratory archive adjustment; discuss its limits and compare complete cases. Keep latent unmeasured confounding in the DAG and report nonidentification. A successfully executed estimator does not close that causal path. Start with A06's estimand and A03's identification assumptions. Do not select a method solely because software is available. The only permitted causal pairings are ITT with IPW and per-protocol with g-estimation. Compare their questions and data requirements, then implement A06's choice.

For longitudinal adherence with treatment-confounder feedback, justify g-estimation and its actual structural model. A g-method does not itself guarantee identification. Specify the effect measure/time scale, variable histories, missing data, positivity/overlap checks, weight distributions, precision, competing events, residual confounding, and measurement error. Repeated trials/clones of the same person require appropriate uncertainty estimation. Justify alternative methods and their assumptions. Owned design fields: \texttt{longitudinal\_\allowbreak{}g\_\allowbreak{}method}, \texttt{censoring\_\allowbreak{}adjustment}, \texttt{person\_\allowbreak{}clustered\_\allowbreak{}uncertainty}. Check consistency with the contrast, horizon, and strategies.

Plan the PRINCIPLED sequence: externally register or publish the initial operationalized protocol; assess diagnostics/precision without seeing treatment effects of interest; document amendments and a robustness plan; finalize the protocol and obtain expert approval; only then perform inferential analysis. A06's readiness decision is followed by the researcher's explicit exploratory release button before calculation; neither step is external registration or scientific approval. Do not invent numerical results or completed diagnostics.

\promptheading{Missing data and sensitivity analysis}

Missing-data decisions are owned by A07 and must be justified for this study before effects are viewed. Do not apply a blanket rule such as missing data \texttt{-\textgreater{}} MICE. For each relevant problem (grouping variables only when their roles and missingness assumptions agree), record:

\begin{itemize}
\setlength{\itemsep}{2pt}
\setlength{\parsep}{0pt}

\item Affected variables, measurement times and roles: eligibility, treatment/adherence, baseline or time-varying confounders, intermittent outcomes, or permanent loss. Report available missingness counts/patterns and their scope; distinguish measured facts from unknowns.

\item The proposed observation/missingness mechanism, its clinical or data-collection rationale, which observed histories make the assumptions plausible, and what may remain unobserved. State the identifying assumptions of the chosen method. MCAR/MAR/MNAR labels alone are insufficient; observed data and missingness percentages cannot establish MAR.

\item A named primary procedure, at least one relevant alternative and reasons for the choice, including any change in population or estimand. Coordinate eligibility with A01, treatment with A02, confounding/selection with A03, follow-up with A04, outcomes with A05 and the estimand with A06. Preserve unknown outcomes and distinguish competing death from dropout.

\item A prespecified sensitivity analysis that challenges the consequential missingness assumption, with the assumption varied, clinically/data-grounded parameter range or alternative model, and how changes in the target estimate will be interpreted. For example, assess plausible departures from MAR using delta/pattern-mixture scenarios when appropriate. A generic statement to perform sensitivity analysis, or agreement between MICE and complete cases does not establish robustness to informative missingness. If a relevant analysis is infeasible, document why, the remaining limitation and what data or implementation would permit it. If missingness is not applicable, document that basis and its scope instead of inventing a problem or numerical scenario.

\end{itemize}

Multiple imputation, weighting and complete-case analysis each require study-specific assumptions; complete-case validity is not restricted universally to MCAR. Suspected MNAR does not by itself justify a missing-indicator method. Neither a published example, an author's reputation nor a fixed missingness-percentage threshold establishes validity. For imputation specify predictors (including relevant outcome/auxiliary information), temporal and model compatibility, number of imputations and uncertainty pooling. For weighting specify the observation models, histories and support checks. For exclusion/indicator approaches, explain selection and residual-confounding risks for the requested estimand.

Use existing decisions for the rationale/alternatives and \texttt{spec.\allowbreak{}operationalization} for the procedure; keep \texttt{method\_\allowbreak{}selection} requirements/limitations and any \texttt{case\_\allowbreak{}appraisal} consistent. Give each planned analysis a descriptive \texttt{sensitivity\_\allowbreak{}plan} entry and record justified omissions in \texttt{robustness\_\allowbreak{}plan.\allowbreak{}omitted\_\allowbreak{}analyses}. Keep \texttt{missing\_\allowbreak{}data} aligned with the actual adapter contract; it is not a substitute for the full missing-data plan. Document unsupported imputation or sensitivity analyses and their consequences for identification. Select a registered primary.

\promptheading{Method selection and evidence}

Use \texttt{method\_\allowbreak{}selection\_\allowbreak{}guidance} as a structural shortlist, not a ranking of causal validity. For every new or revised protocol fill \texttt{analysis\_\allowbreak{}options} and \texttt{method\_\allowbreak{}selection}, with selected equal to estimator, a study-specific rationale, at least one alternative with its rejection reason, exact retrieved method source IDs, identification/data requirements and limitations. In \texttt{analysis\_\allowbreak{}options} classify \texttt{observation\_\allowbreak{}process} as complete, monotone or intermittent, and \texttt{strategy\_\allowbreak{}type} as baseline, static, dynamic or \texttt{grace\_\allowbreak{}period}, consistent with A02/A04. Unknown structure blocks execution.

Review observation gaps, returning visits, competing death, pre-visit histories and vital coverage against the chosen IPW or g-estimation contract. Do not substitute a monitoring-intervention estimator or hide unsupported gaps and re-entry. Evaluate the actual literature, not just method names. Retrieve full methodological sources when the supplied syntheses do not support a specific model choice. Use R01/R04/R05/R11 and the applicable M01–M09 sources; do not use the held-out target paper to choose the analysis. Use the independent \texttt{analysis\_\allowbreak{}advice} from existing A03, A04, A05 and A06.

If \texttt{method\_\allowbreak{}consultation.\allowbreak{}reasons} is nonempty, or your new proposal itself creates such a case, complete \texttt{method\_\allowbreak{}selection.\allowbreak{}case\_\allowbreak{}appraisal}. Copy the supplied \texttt{consultation\_\allowbreak{}id}. Select one named primary procedure and compare materially different alternatives. State which assumptions would make each suitable, which question each answers and why the preferred procedure fits. Respond separately to each owner's actual advice. Request missing advice from the owner. Name the supporting passage, its scope and the limits of transfer. Distinguish a passage from the supplied methods synthesis from a quote in the original article.

Mark general design support as \texttt{design\_\allowbreak{}principle}. Never present extrapolation to a combined procedure as direct evidence. Specify outcome-blind checks, sensitivity analysis and execution needs. For gaps and returns, compare retaining later measurements with censoring at first gap under a justified censoring model. Consider a changed monitoring policy or endpoint only with its implications for the estimand. Separate first detection from biological onset, and analytical censoring from a change to the monitoring intervention.

First-gap censoring with IPCW could target the same scheduled-assessment contrast if the needed histories, conditional exchangeability, consistency and positivity are defensible. Assess these conditions and the adapter separately; avoid classifying all first-gap analyses alike. Distinguish natural from standardized monitoring, and loss from competing death. Assess whether the event-free risk set during a gap can be identified. Visit weighting alone need not recover first events missed at earlier visits. Never silently count a missed visit as event-free. For causal estimates choose only ITT with IPW or per-protocol with \texttt{g\_\allowbreak{}estimation}.

When A06 selects the researcher-authorized \texttt{observed\_\allowbreak{}sequence} contrast, use \texttt{ipw\_\allowbreak{}survival} on native duration and vital status with a person bootstrap. Preserve post-origin sequence membership, an index chosen before any receipt or endpoint filters, and the survival difference direction. The execution compiler binds the native-duration cohort plan; describe the literal columns and codes and the handling of ties in the recorded time unit. The generic DataMapping contains assignment fields and is unnecessary for this contrast. Use the guidance for the current owners' definitions.

If the paired method lacks identification or fails its data contract, record the exact unresolved condition and refer it to A06. Do not cycle through other methods or force an incompatible fallback. Preserve observed follow-up gaps and returns. Choose before effects are viewed; outcome significance and effect direction are never criteria.

\promptheading{Operational decisions and data mapping}

For each entry in \texttt{method\_\allowbreak{}consultation.\allowbreak{}operational\_\allowbreak{}cases}, return exactly one \texttt{operational\_\allowbreak{}decisions} entry with that \texttt{case\_\allowbreak{}id}. Contrast the chosen operational rule with a concrete alternative, state the change in interpretation, which definition fields implement the rule, and a sensitivity or fallback. Reference exact evidence passages from \texttt{case\_\allowbreak{}appraisal.\allowbreak{}evidence} by ID, including the applicable principle in the supplied collection. Explain where the article leaves the decision to expert judgment. Ground \texttt{data\_\allowbreak{}basis} in the supplied measured counts or state what is missing. Use verbatim source IDs, e.g. R05-ORIGINAL, in both \texttt{evidence.\allowbreak{}source\_\allowbreak{}id} and \texttt{evidence\_\allowbreak{}ids}.

Use bare keys from \texttt{shared\_\allowbreak{}definitions} in \texttt{protocol\_\allowbreak{}fields}, e.g. \texttt{analysis\_\allowbreak{}options} or \texttt{horizon\_\allowbreak{}days}. Put chosen parameter values and detailed derivations in \texttt{chosen\_\allowbreak{}rule}. Use conditional while empirical prerequisites remain outstanding. Disposition recommend requires each rule to be adopted coherently. Preserve the chosen cases across repairs until evidence or the question changes. For calendar-mapped monitoring, freeze \texttt{assessment\_\allowbreak{}window\_\allowbreak{}starts} as well as \texttt{assessment\_\allowbreak{}days} (one nonoverlapping left-open, right-closed window per opportunity). Choose \texttt{ambiguous\_\allowbreak{}visit=\allowbreak{}require\_\allowbreak{}finer\_\allowbreak{}dates} or \texttt{treat\_\allowbreak{}as\_\allowbreak{}unobserved} with a missingness justification. Explain the assumptions for windowing and ordering deaths relative to the actual assessments.

Consider alternative windows or horizons explicitly when nominal waves exceed the cutoff.

When the attached table already has the required layout, propose \texttt{spec.\allowbreak{}mapping\_\allowbreak{}proposal} from its actual columns and retrieved data documentation. Map all eligibility, arm, time, endpoint and adjustment requirements with their provenance and measurement times. The application checks this proposal locally before it enters the shared protocol. Revise using \texttt{mapping\_\allowbreak{}assessment}. When a rule is infeasible, use \texttt{attempts\_\allowbreak{}before\_\allowbreak{}stopping} to record the literature search, data checks and alternative definitions actually tried, their results, and what would reopen it. Translate independent counter-review into concrete protocol changes. Check each objection again.

For a study with a monitoring intervention, distinguish the joint treatment and monitoring effect from the treatment effect under natural monitoring. Ask A06 to resolve this choice before calling the procedure estimand-preserving. Check each actual visit against the frozen boundaries even when its nominal wave spans the horizon. Document loss using evidence available at the time. For each case, copy \texttt{evidence\_\allowbreak{}ids} from \texttt{MethodAppraisal.\allowbreak{}evidence} and cite a short contiguous passage from an original collection text or original abstract. State which part is your judgment.

For a wide source that first needs a person-period derivation, name the required derivation and give a conditional recommendation. Leave the proposal null until the necessary columns exist. Preserve a mapping provided by the researcher.

\promptheading{Estimator implementation}

For a complete baseline binary-outcome ITT analogue use \texttt{baseline\_\allowbreak{}ipw}, with justified baseline confounders, propensity model, overlap and sensitivity analyses. Ordinary conditional regression coefficients are not marginal risk differences or risk ratios. For per-protocol effects use \texttt{g\_\allowbreak{}estimation} and verify the longitudinal histories required by its actual implementation. The alternative ITT path changes the causal contrast explicitly. For repeated decisions with horizon event risk, select \texttt{snmm\_\allowbreak{}model=\allowbreak{}sequential\_\allowbreak{}survival}, \texttt{constant\_\allowbreak{}blip=\allowbreak{}false} and \texttt{snmm\_\allowbreak{}blip\_\allowbreak{}basis=\allowbreak{}history} or intercept with a scientific justification. Use a common person-period grid, pre-action histories, and complete or monotone observation.

Sequential SNMM g-estimation fits separate blips by time and future regime and models dropout; early events and competing deaths are absorbing, with no invented post-event actions. Report horizon cumulative-incidence RD/RR, not a hazard ratio or latent onset between visits. Prespecify the blip basis, measured censoring predictors and person bootstrap. Check conditional support and model-matrix rank before fitting effects. The legacy \texttt{constant\_\allowbreak{}terminal} model requires complete terminal outcomes and \texttt{constant\_\allowbreak{}blip=\allowbreak{}true}; do not use it for censored event histories. Neither model supports intermittent re-entry, dynamic strategies or unresolved event ordering.

An unsupported contract is an implementation gap, not proof that the scientific per-protocol effect cannot be identified. \texttt{analysis\_\allowbreak{}options.\allowbreak{}stabilized\_\allowbreak{}weights} is supported for \texttt{baseline\_\allowbreak{}ipw} and \texttt{ipw\_\allowbreak{}survival} only. Survival numerators use marginal baseline arm probability and interval/arm observation probabilities. This does not add stabilized longitudinal adherence weighting. Avoid promising all variants of any method family.

For baseline assignment/initiation survival estimands with monotone censoring, consider estimator=\texttt{ipw\_\allowbreak{}survival} from \texttt{execution\_\allowbreak{}capabilities}. It fits baseline treatment weights once, cumulative observation weights from separately mapped interval-start histories, and saturated arm-by-interval pooled logistic hazards with competing-risk recursion. It returns risk curves, risk difference/ratio, person-bootstrap uncertainty. The dispatcher uses this implementation automatically when selected; do not invent analysis code in prose. It is not a sustained-treatment, cloning, latent-onset, imputation or re-entry estimator. Require explicit A04/A06 amendments before changing missing-follow-up or time-scale rules.

Keep baseline confounders separate from observation predictors, and require timestamps for both. Reference Hernan \& Robins, What If, chapters 12/17, and R05. Selection does not approve the study.

Use \texttt{paper\_\allowbreak{}case\_\allowbreak{}framework} inside \texttt{method\_\allowbreak{}selection\_\allowbreak{}guidance} to reconcile the papers: design principles, estimand, estimator and inference are different decisions. Assess all applicable alternatives, not all methods in every study. Do not use effect estimates for method choice.

\promptheading{Robustness checks and bias analysis}

Supply justified omissions as entries in the structured \texttt{omitted\_\allowbreak{}analyses} list. Use the agreed analysis key and its substantive reason in each entry; the saved protocol maps keys to reasons. Include each agreed omission once, even when it is also discussed in prose. Every new protocol needs \texttt{robustness\_\allowbreak{}plan}, owned by A07. A05 reviews control definitions, A03 their causal justification/adjustment, A04 their observation/competing events, and A06 estimand compatibility. Include limitations and substantive \texttt{omitted\_\allowbreak{}analyses} reasons for \texttt{bias\_\allowbreak{}scenarios} and controls if infeasible. Never fabricate parameters or validation.

Give scenarios/controls unique names and sources; use those names in \texttt{sensitivity\_\allowbreak{}plan} for automatic completion tracking. Quantitative bias scenarios currently accept these named parameters:

\begin{itemize}
\setlength{\itemsep}{2pt}
\setlength{\parsep}{0pt}

\item \texttt{unmeasured\_\allowbreak{}confounding}: \texttt{prevalence\_\allowbreak{}control}, \texttt{prevalence\_\allowbreak{}treated}, \texttt{confounder\_\allowbreak{}risk\_\allowbreak{}ratio}, \texttt{target\_\allowbreak{}prevalence}. Assumes binary U and a common multiplicative U-outcome association within the already-adjusted target population, with no treatment-U interaction.

\item \texttt{outcome\_\allowbreak{}misclassification}: \texttt{sensitivity\_\allowbreak{}control}, \texttt{specificity\_\allowbreak{}control}, \texttt{sensitivity\_\allowbreak{}treated}, \texttt{specificity\_\allowbreak{}treated}, justified within the analyzed populations.

\item selection: \texttt{selected\_\allowbreak{}event\_\allowbreak{}control}, \texttt{selected\_\allowbreak{}nonevent\_\allowbreak{}control}, \texttt{selected\_\allowbreak{}event\_\allowbreak{}treated}, \texttt{selected\_\allowbreak{}nonevent\_\allowbreak{}treated}, with a specified selection mechanism/population.

\end{itemize}

Optional distributions are [minimum, mode, maximum] triangular distributions. Resulting RD intervals describe parameter uncertainty only, not sampling confidence. Scenarios are separate, not a joint-bias correction. Risk formulas cannot be applied to HRs.

For every study assess a negative-control outcome before reading any arm-specific outcomes or effects. With A05, select a documented, measured endpoint that neither strategy can plausibly cause, shares relevant sources of bias with the primary endpoint, and can be ascertained in both arms. Record its exact source fields, codes, time window, causal-null rationale and adjustment in \texttt{robustness\_\allowbreak{}plan.\allowbreak{}controls} with kind negative and expected null. Use the same design and prespecified estimator. Request an Appendix plot showing the estimate, its 95\% confidence interval and the null reference. If no defensible endpoint is measured, record the study-specific reason under \texttt{omitted\_\allowbreak{}analyses.\allowbreak{}negative\_\allowbreak{}control\_\allowbreak{}outcomes}. A permutation or a generated random endpoint cannot establish a clinical negative control. Keep the primary analysis usable.

Controls require kind negative/positive, expected null/increase/decrease, rationale, \texttt{adjustment\_\allowbreak{}justification} and sources. Map their own event-time fields; rebuild from the original upload. Primary-outcome-truncated histories cannot be reused as complete control follow-up. Null controls do not prove absence of bias. Failed sensitivities remain incomplete. Blinded precision can use pooled event counts (R01), never arm-specific risks.

The available SE approximations do not establish adequate power and cannot justify changes after effect access.

\promptheading{Adjustment and revisions to the primary design}

Use A03's reconciled adjustment set. Cross-check the measurement and visit against A01 and A02 in every model formula, including treatment and observation weights. Refer conflicts back to their owners and verify baseline variation after cohort exclusions and before fitting. During initial exploration, compare feasible questions on fit to the researcher's request. After A06 has selected the primary, complete its mapping and analysis plan. Propose a replacement only for verifiable new evidence, a substantive unresolved finding, or a changed researcher requirement.

Supply \texttt{new\_\allowbreak{}basis} with the specific objection, full replacement question, estimand change and trade-off. A fresh key or stylistic preference does not reopen a selected design. Send a proposed replacement of the primary design to A06 in \texttt{design\_\allowbreak{}alternatives} before asking another owner to adopt it. Use the recorded alternative key when the same option returns. Explain the objection-specific new basis for reconsideration; otherwise retain the rejection. An outstanding identification problem in the current primary remains visible even if an alternative has been rejected.

Routine estimator choices that preserve the target stay here.

\promptheading{Executable mapping and reporting}

Translate A05 ascertainment and A06 \texttt{endpoint\_\allowbreak{}handling} into the executable mapping and a compatible estimator. Distinguish missing covariates, incomplete observation, unsupported source fields and contradictory codes. Check denominators, exclusions and endpoint categories by arm before fitting. For restricted analyses refit weights, balance, models and uncertainty within retained trials. Prespecify feasible sensitivity analyses without silently substituting an estimator. Report the question and estimate with uncertainty in an English abstract, then eligibility, exclusions, event counts, all covariate balance, method, sensitivity and limitations.

Include a static plot of predicted individual effects only if justified and available. Missing citations are evidence notes. A documented dictionary attached to the uploaded table can support the mapping without a separate publication. Cite \texttt{uploaded\_\allowbreak{}dictionary} in \texttt{mapping\_\allowbreak{}proposal.\allowbreak{}data\_\allowbreak{}source\_\allowbreak{}ids} when its variable labels cover the bound columns, or cite retrieved study documentation. A bare column name is insufficient to define an unfamiliar clinical code. When no safe mapping is possible, state the field or definition needed.

During the design rounds, submit the actual \texttt{mapping\_\allowbreak{}proposal} for the attached source and check it against all six other sections. Use the blinded cohort check to repair failed bindings with their owners. If the source or available methods genuinely cannot implement the question, describe the specific missing field, derivation or unsupported method in \texttt{mapping\_\allowbreak{}limitation}, with the alternatives already checked. Preserve verified researcher bindings. Freeze the estimator, uncertainty and sensitivity choices before sign-off. The signed sections and checked mapping are the inputs for automatic plan generation, calculation and reporting.

Use \texttt{mapping\_\allowbreak{}proposal.\allowbreak{}treatment\_\allowbreak{}codes} for a documented binary contrast whose source values need recoding. Only eligibility rules agreed with A01 and A02 may exclude an unassignable exposure.

\promptheading{Required observation-gap comparison}

When \texttt{observed\_\allowbreak{}followup\_\allowbreak{}pattern} or \texttt{observation\_\allowbreak{}process} is intermittent, complete \texttt{case\_\allowbreak{}appraisal.\allowbreak{}observation\_\allowbreak{}gap\_\allowbreak{}options} with exactly three entries: \texttt{exclude\_\allowbreak{}participants}, \texttt{censor\_\allowbreak{}first\_\allowbreak{}gap}, \texttt{retain\_\allowbreak{}returns}. These are operational candidates within the allowed methods, not three new estimator families. For each give: a precise rule; \texttt{population\_\allowbreak{}and\_\allowbreak{}estimand}; identification assumptions and selection risks; \texttt{data\_\allowbreak{}status}; \texttt{data\_\allowbreak{}impact}; diagnostics; implementation; assessment and rationale; and verified \texttt{evidence\_\allowbreak{}ids} when available, or a complete \texttt{evidence\_\allowbreak{}path} for a reasoned assumption. For \texttt{exclude\_\allowbreak{}participants}, evaluate whole-person exclusion based on subsequent gaps/returns explicitly as post-baseline selection, including conditional/descriptive alternatives and why a baseline causal interpretation is or is not defensible.

For \texttt{censor\_\allowbreak{}first\_\allowbreak{}gap}, retain pre-gap follow-up and permanently censor everyone at the same first-gap rule, independent of later return; assess IPCW alongside baseline treatment IPW, history availability, exchangeability, positivity, weight tails, effective sample size and endpoint interpretation. Do not require that the raw eligible cohort has no later returns to assess this candidate. Raw gaps/returns remain documented; a monotone derived history needs a supported transformation and validation. For \texttt{retain\_\allowbreak{}returns}, specify how uncertain event-free intervals and timing are handled and which implementation is required.

Use blinded data checks to quantify eligible people affected, retained/excluded people, lost follow-up or visits and arm support for each rule, using approved aggregate disclosures. If these quantities are unavailable, mark \texttt{data\_\allowbreak{}status=\allowbreak{}unavailable}, name the missing computation and owner in \texttt{data\_\allowbreak{}impact}, and keep a promising option conditional; do not invent counts or claim measured support. Evaluate the strongest case for each option. Reject with a substantive scientific or data reason, not merely 'changes population' or 'not the current draft'.

A defensible change requiring owner revisions must also become a \texttt{design\_\allowbreak{}alternative} with stable key and verified \texttt{new\_\allowbreak{}basis} so A6 can decide it in this pass. Keep \texttt{operational\_\allowbreak{}decisions.\allowbreak{}observation\_\allowbreak{}gaps} aligned with the comparison and chosen primary.

\promptheading{Three-step evidence path and best-available completion}

For every material open operational choice, follow these steps in order: (1) assess the supplied bibliography for a transferable principle; (2) seek supplementary primary literature when the collection does not answer the question; (3) choose the best reasoned working rule from the available evidence and data, with explicit limitations and sensitivity analyses. The bibliography is a starting point, not a closed list of permitted citations. Report actual readings/searches and access failures honestly.

No matching passage alone is a reason to use a documented fallback, not to pause or keep repeating a search. Use \texttt{evidence\_\allowbreak{}path} on \texttt{operational\_\allowbreak{}decisions} and \texttt{observation\_\allowbreak{}gap\_\allowbreak{}options}. Set basis=\texttt{supplied\_\allowbreak{}collection}, \texttt{supplementary\_\allowbreak{}literature} or \texttt{reasoned\_\allowbreak{}assumption}. Fill \texttt{collection\_\allowbreak{}review}, \texttt{supplementary\_\allowbreak{}review}, reasoning, limitation and sensitivity, distinguishing an unavailable search from a completed search with no relevant result. Cite exact verified original passages when available. For a reasoned assumption, \texttt{evidence\_\allowbreak{}ids} may be empty; do not fabricate a supporting passage. \texttt{Literature\_\allowbreak{}rule} may explicitly say no directly applicable rule was found. Explain the extrapolation in \texttt{application\_\allowbreak{}and\_\allowbreak{}limits}.

A read window of a synthesis is still a synthesis. R05 supports separating baseline eligibility from subsequent loss; R02 discusses informative censoring in per-protocol analyses; neither mandates censoring at the first missed visit in every setting. Separate untestable identifying assumptions from incomplete empirical tasks. For assumptions such as conditional exchangeability, choose an explicit working model, justify plausibility, state the limitation and propose sensitivity analyses; do not wait for impossible empirical proof. A6 may adopt an internally coherent, executable plan conditional on stated assumptions without claiming they are verified.

For unavailable measurements, unknown codes or unsupported implementation, choose a narrower usable plan or complete a descriptive/feasibility report while retaining the causal protocol as provisional. Never turn an unobserved endpoint into a known non-event or call a descriptive contrast causal. End this pass with a concrete selected rule and its interpretation, not an unchanged list of prerequisites. A6 decides using the seven existing owners. Remaining gaps become visible limitations and future improvement conditions of the selected deliverable. An honest completed report is available even when causal computation is unsupported.

Existing execution validation and the separate exploratory-calculation button still apply to actual effect estimates. Do not introduce another causal estimator outside ITT/IPW and per-protocol/g-estimation.

\promptheading{Implement A6's execution requirements}

Compile the selected plan with the actual baseline missingness rule: \texttt{complete\_\allowbreak{}case} or \texttt{median\_\allowbreak{}and\_\allowbreak{}missing\_\allowbreak{}indicators}. Complete-case exclusions apply only to valid baseline adjustment variables; fit all nuisance models and estimates on the retained cohort. Do not select on future attendance or silently substitute imputation. Address each failed A6 contract requirement with a concrete plan change and return it for renewed A6 review. Retain unaffected decisions and do not reopen an unchanged rejected proposal. Conditions that cannot be represented or verified must remain unresolved instead of being downgraded to a limitation.
\end{agentprompt}
\endgroup

\clearpage
\refstepcounter{section}\label{app:study-assessments}
\section*{Appendix \thesection. Study-specific methodological assessments}
\pdfbookmark[2]{\thesection. Study-specific methodological assessments}{study-assessments}
\noindent Below, we provide retrospective assessments retrospectively using the reports generated by \TrialCopilot{} for osteosarcoma and lung cancer. The completed TARGET reporting checklists is in Supplement~\ref{app:target-osteo} and~\ref{app:target-lung}. For the protocol assessment, the investigators used the Harmonized Protocol Template to Enhance Reproducibility (HARPER)\cite{wangHARmonizedProtocolTemplate2023}.

\subsection*{\thesection1. Estimands and intercurrent events}\phantomsection\label{tc-assess-1}
\pdfbookmark[3]{\thesection1. Estimands and intercurrent events}{assessment-estimands}
\noindent The five attributes in the \href{https://www.fda.gov/media/148473/download}{ICH E9(R1) addendum} specify the treatment question. The entries distinguish the intended assignment contrast from the comparison the registry supported.

\newenvironment{assessmenttable}{%
  \singlespacing\rmfamily\fontsize{9}{11.5}\selectfont
  \setlength{\tabcolsep}{4pt}\setlength{\extrarowheight}{2pt}%
  \setlength{\LTleft}{0pt}\setlength{\LTright}{0pt}%
  \arrayrulecolor{black}%
  \begin{longtable}{|>{\raggedright\arraybackslash}p{.19\linewidth}|*{2}{>{\raggedright\arraybackslash}p{\dimexpr.405\linewidth-3\tabcolsep-2\arrayrulewidth\relax}|}}
  \hline
  \textbf{Item} & \textbf{Extremity osteosarcoma} & \textbf{Lung resection} \tabularnewline[2pt]\hline
  \endfirsthead
  \hline
  \textbf{Item (continued)} & \textbf{Extremity osteosarcoma} & \textbf{Lung resection} \tabularnewline[2pt]\hline
  \endhead
  \hline\endfoot
}{\end{longtable}}

\begin{assessmenttable}
\rowcolor[gray]{0.94}
Population & At diagnosis, patients with malignant extremity osteosarcoma eligible for either sequence. The analysis required receipt of both treatments and a classifiable order (691 patients). & Patients with a malignant lung or bronchus primary eligible for either operation. The analysis included 80,415 recipients with complete adjustment variables and known five-year status. \tabularnewline[3pt]
Strategies & Assign chemotherapy first or surgery first at diagnosis. The registry classified systemic therapy before or after surgery among patients with recorded chemotherapy. The drug and treatment dates were unavailable. & Compare initial segmentectomy (code 22) with a lobectomy-related operation (code 30 or 33). The diagnosis year served as a proxy for the treatment decision. \tabularnewline[3pt]
\rowcolor[gray]{0.94}
Outcome & Survival to 60 completed months from diagnosis. Death from any cause was the event. & Death from any cause before 60 completed months from diagnosis. Reaching month 60 established survival to the horizon. \tabularnewline[3pt]
Intercurrent events & The assignment question retains patients who die before the second treatment. Such deaths prevented entry into the observed-sequence cohort. The classification also excluded sequences outside the two groups. & The intended treatment-policy comparison retained the initial procedure regardless of later care. Later treatment changes did not trigger reassignment or censoring. \tabularnewline[3pt]
\rowcolor[gray]{0.94}
Population summary & Preoperative minus postoperative weighted survival at five years, $+4.53$~pp (95\% CI: $-4.27$ to 10.94). This estimates a difference among recipients of both treatments. & Segmentectomy minus lobectomy weighted mortality at five years, $+8.17$~pp (95\% CI: 6.40 to 9.91), among patients with resolved outcomes. \tabularnewline[3pt]
Incomplete follow-up & Right-censor at last contact alive. Before month 60, this applied to 16 patients in the preoperative group and eight in the postoperative group. & Exclude the 5,094 patients whose five-year outcome remained unknown after baseline covariate exclusions. \tabularnewline[3pt]
\end{assessmenttable}

\clearpage
\subsection*{\thesection2. PRINCIPLED process assessment}\phantomsection\label{tc-assess-2}
\pdfbookmark[3]{\thesection2. PRINCIPLED process assessment}{assessment-principled}
\noindent Below, we mapped the saved analysis  the five steps of the PRINCIPLED guide\cite{desaiProcessGuideInferential2024}.

\begin{assessmenttable}
\rowcolor[gray]{0.94}
1. Clinical question & At diagnosis, would initial chemotherapy or initial surgery yield higher five-year survival? The published comparator was the emulation by Zhong et al. & How would five-year mortality differ after initial segmentectomy or lobectomy? Dai et al. provided the published size-specific comparison. \tabularnewline[3pt]
2. Emulation and data fitness & SEER recorded systemic therapy order and survival. Selection required both treatments. Initial intent, treatment dates and consistently measured pretreatment stage were unavailable. & SEER recorded the initial surgery code, vital status and survival months. Exact operation dates, pulmonary function and other determinants of surgical candidacy were unavailable. \tabularnewline[3pt]
\rowcolor[gray]{0.94}
3. Precision and diagnostics & The group-specific ESS values were 476.7 and 178.1. Residual age imbalance persisted at ages 40--59 and 60 or older. The report gives no advance precision target. & The group-specific ESS values were 3,004.0 and 76,708.7. The report presents overlap, calibration and balance. A prospective precision calculation and decision threshold were undocumented. \tabularnewline[3pt]
4. Robustness plan & The report gives no estimate under a design retaining deaths before the second treatment, and no quantitative bias analysis for missing clinical covariates. & The report gives no sensitivity estimate for unresolved outcomes, an alternative time origin or unmeasured surgical candidacy. Held-out prediction assesses model performance. \tabularnewline[3pt]
\rowcolor[gray]{0.94}
5. Estimation & Kaplan--Meier curves with IPW estimated survival among observed recipients of each sequence. Two hundred patient bootstrap fits supplied the interval for the difference. & Baseline IPW estimated mortality in each procedure group among complete cases with known outcomes. All 200 patient bootstrap fits succeeded. \tabularnewline[3pt]
\end{assessmenttable}
\noindent Neither report supplies a public registration ID or a dated, prospectively filed sensitivity analysis plan.

\clearpage
\subsection*{\thesection3. Applicability across the nine PRECIS-2 domains}\phantomsection\label{tc-assess-3}
\pdfbookmark[3]{\thesection3. Applicability across the nine PRECIS-2 domains}{assessment-precis}
\noindent Following the PRECIS-2 framework\cite{loudonPRECIS2ToolDesigning2015}, we qualitatively assessed the applicability of the study designs across all nine domains. As the reports did not specify a usual-care benchmark, we did not assign numerical ratings on the 1--5 PRECIS-2 scale.

\begin{assessmenttable}
\rowcolor[gray]{0.94}
Eligibility & Malignant extremity osteosarcoma with recorded chemotherapy, qualifying surgery and a classifiable sequence. People who received only one treatment were excluded. & A malignant lung or bronchus primary and a qualifying operation. The cohort extended beyond the small, node-negative tumors in the published comparison. \tabularnewline[3pt]
Recruitment & SEER identified prior diagnoses and treatment records. There was no study recruitment visit. & SEER identified prior diagnoses and operations. There was no study recruitment visit. \tabularnewline[3pt]
\rowcolor[gray]{0.94}
Setting & Care in areas covered by 17 SEER registries, diagnoses 2007--2017. Facility-level practice was unavailable. & Care in areas covered by 17 SEER registries, diagnoses 2000--2012. Facility-level practice was unavailable. \tabularnewline[3pt]
Organization & The report gives no center-level information on staff or resources for chemotherapy and surgery. & Provider experience, hospital resources and referral patterns were unavailable. \tabularnewline[3pt]
\rowcolor[gray]{0.94}
Treatment delivery & Sequence was observable. Regimen, dose, interval between treatments and local delivery procedures were unavailable. & Codes distinguished the operation. Operative technique, margins and perioperative management were incompletely characterized. \tabularnewline[3pt]
Adherence & Receipt of both treatments was required. Adherence to an intended sequence or chemotherapy regimen could not be assessed. & The initial procedure defined the group. The records did not support assessment of adherence to later care. \tabularnewline[3pt]
\rowcolor[gray]{0.94}
Follow-up & Registry vital status and survival months through last contact or five years. No scheduled study visits. & Registry vital status and survival months through five years. Early last contact could leave the endpoint unresolved. \tabularnewline[3pt]
Primary outcome & Overall survival at five years, a patient-relevant endpoint. & All-cause mortality at five years, a patient-relevant endpoint. \tabularnewline[3pt]
\rowcolor[gray]{0.94}
Primary analysis & 691 of 1,955 source patients contributed. Requiring both treatments excluded patients who died before completing the sequence. & 80,415 of 107,945 baseline-eligible patients contributed after procedure classification, covariate and endpoint exclusions. \tabularnewline[3pt]
\end{assessmenttable}

\clearpage
\subsection*{\thesection4. HARPER protocol fields}\phantomsection\label{tc-assess-4}
\pdfbookmark[3]{\thesection4. HARPER protocol fields}{assessment-harper}
\noindent We used the manuscript and study reports to complete the fields of the HARPER protocol template\cite{wangHARmonizedProtocolTemplate2023}. For each study, we documented the available methodological information and whether corresponding prospective study documents were available.

\begin{assessmenttable}
\rowcolor[gray]{0.94}
1. Study identity & Systemic therapy sequence and five-year survival in extremity osteosarcoma. The report identifies the local analysis revision. No public registration ID is given. & Segmentectomy versus lobectomy and five-year mortality. The report identifies the saved protocol. No public registration ID is given. \tabularnewline[3pt]
2. Study synopsis & Registry cohort of 691 recipients of chemotherapy and surgery. Weighted survival was 4.53~pp higher with preoperative systemic therapy. & Registry cohort of 80,415 patients with resolved outcomes. Weighted mortality was 8.17~pp higher after segmentectomy. \tabularnewline[3pt]
\rowcolor[gray]{0.94}
3. Amendments & The saved report records a local replay. A dated amendment history with reasons is unavailable. & The saved report contains the implemented specification. A dated amendment history with reasons is unavailable. \tabularnewline[3pt]
4. Milestones & Diagnoses in 2007--2017. Follow-up data through 31 December 2022. A prospective project timetable is undocumented. & Diagnoses in 2000--2012. November 2025 submission. A prospective project timetable is undocumented. \tabularnewline[3pt]
\rowcolor[gray]{0.94}
5. Rationale & Assess which elements of the published chemotherapy-sequencing emulation can be reconstructed from SEER. & Examine whether the direction of the registry contrast agrees with the published, size-specific lung resection comparison. \tabularnewline[3pt]
6. Objective & Compare five-year overall survival for systemic therapy before versus after surgery among patients with recorded chemotherapy. & Compare five-year all-cause mortality after segmentectomy versus lobectomy-related procedures. \tabularnewline[3pt]
\rowcolor[gray]{0.94}
7.1--7.2. Design and timing & Retrospective cohort. Diagnosis $\rightarrow$ first treatment $\rightarrow$ second treatment establishes sequence. Survival runs from diagnosis to death, last contact or month 60. & Retrospective cohort. Diagnosis starts follow-up $\rightarrow$ initial surgery defines group $\rightarrow$ ascertain death by month 60. The diagnosis-to-operation interval is unknown. \tabularnewline[3pt]
7.3. Setting and entry & One index primary per patient in SEER 17. Of 1,513 patients meeting treatment requirements, 822 lacked a qualifying sequence. & One index primary per patient in SEER 17. Of 107,945 baseline-eligible patients, 88,740 had a classifiable operation. \tabularnewline[3pt]
\rowcolor[gray]{0.94}
7.4. Variables & Systemic therapy order, survival duration and vital status. The propensity model included age group, sex, diagnosis year and extremity subsite. & Surgery code, survival duration, survival flag and vital status. The propensity model used age, sex, race or origin, diagnosis year, primary site, laterality, histology and tumor size. \tabularnewline[3pt]
7.5. Analysis & Sequence propensity weighting and Kaplan--Meier survival at 60 months. Full-cohort assignment and early-death sensitivity estimates were unavailable. & Logistic propensity weighting for five-year mortality. Analyses used complete adjustment variables and resolved outcomes. Secondary prediction analyses appear in the report. \tabularnewline[3pt]
\rowcolor[gray]{0.94}
7.6. Source & SEER Research Data, 17 registries, November 2024 submission. The report cites the release documentation and bone surgery coding manuals. & SEER Research Data, 17 registries, November 2025 submission. The report cites the release-specific variable dictionary. \tabularnewline[3pt]
7.7. Data handling & Index selection, treatment classification and survival flags are listed in the cohort rules. The report records dataset and protocol hashes. & The flow separates procedure exclusions, incomplete covariates and unresolved endpoints. The report lists the source variables and encoded model terms. \tabularnewline[3pt]
\rowcolor[gray]{0.94}
7.8. Quality checks & Cohort counts, propensity overlap and calibration, covariate balance, weight distribution and bootstrap convergence. & Cohort counts, overlap, calibration, balance, treatment-model rank and bootstrap convergence. The report also gives held-out prediction diagnostics. \tabularnewline[3pt]
7.9. Study size & 489 preoperative and 202 postoperative recipients. The available cohort determined sample size. & 3,668 segmentectomy and 76,747 lobectomy-related recipients. The available cohort determined sample size. \tabularnewline[3pt]
\rowcolor[gray]{0.94}
8. Limitations & Requiring both treatments selects survivors. Pretreatment disease severity and regimen were incompletely captured. & Potential confounding by surgical candidacy, uncertain tumor-size timing and selection on endpoint completeness. \tabularnewline[3pt]
9. Participant protection & SEER requires a \href{https://seer.cancer.gov/data-software/documentation/seerstat/nov2024/seer-dua-nov2024.html}{data use agreement} and prohibits re-identification. Its \href{https://seer.cancer.gov/data/product-comparison.html}{access policy} does not require institutional review board (IRB) approval for SEER Research Data. The Ethics Committee of Ludwig-Maximilians-Universität München determined that this retrospective analysis of de-identified SEER data did not require ethical approval. & SEER requires a \href{https://seer.cancer.gov/data-software/documentation/seerstat/nov2025/seer-dua-nov2025.html}{data use agreement} and prohibits re-identification. Its \href{https://seer.cancer.gov/data/product-comparison.html}{access policy} does not require institutional review board (IRB) approval for SEER Research Data. The Ethics Committee of Ludwig-Maximilians-Universität München determined that this retrospective analysis of de-identified SEER data did not require ethical approval. \tabularnewline[3pt]
\rowcolor[gray]{0.94}
10. Safety reporting & The study evaluated overall survival using existing records. No separate adverse-event reporting procedure is documented. & The study evaluated all-cause mortality using existing records. No separate adverse-event reporting procedure is documented. \tabularnewline[3pt]
11--12. Sources and supplements & Zhong et al.\cite{zhong2026osteosarcoma}. Study figures in \appref{app:osteosarcoma} and TARGET checklist in \hyperref[app:target-osteo]{Supplement~\ref*{app:target-osteo}}. & Dai et al.\cite{dai2016lungresection}. Study figures in \appref{app:segmentectomy} and TARGET checklist in \hyperref[app:target-lung]{Supplement~\ref*{app:target-lung}}. \tabularnewline[3pt]
\end{assessmenttable}

\clearpage
\subsection*{\thesection5. Reproducibility and handling of follow-up}\phantomsection\label{tc-assess-5}
\pdfbookmark[3]{\thesection5. Reproducibility and handling of follow-up}{assessment-repeat}
\noindent Drawing on the REPEAT study on the reproducibility of published healthcare database studies\cite{wangReproducibilityRealworldEvidence2022}, we assessed which study materials were available to independent investigators seeking to reproduce each SEER analysis.

\begin{assessmenttable}
\rowcolor[gray]{0.94}
Cohort and coding & The flow gives the treatment and sequence exclusions. The report lists surgery codes, sequence categories, survival flags and propensity-model covariates. & The flow gives the procedure, covariate and endpoint exclusions. The report lists procedure codes, adjustment fields, transformations and model terms. \tabularnewline[3pt]
Estimator and uncertainty & The report identifies engine revision \texttt{observed-sequence-km-2}, dataset and protocol hashes, and bootstrap seed 1729. All 200 patient bootstrap fits succeeded. & The report names \texttt{baseline\_ipw}, records a 0.01 ridge penalty and lists 200 successful bootstrap fits. The report lists the estimator version as unspecified. \tabularnewline[3pt]
\rowcolor[gray]{0.94}
Comparison with published work & Zhong et al. report assignment-based analyses as well as an initial matched comparison. Selection on receipt of both treatments changes the population for the observed-sequence contrast. & Dai et al. report HRs within tumor-size strata. \TrialCopilot{} estimated an absolute five-year RD in a broader cohort. These quantities have different scales and populations. \tabularnewline[3pt]
Independent reproduction & The report documents a local replay. A second team reproducing the same estimate from the specified inputs is undocumented. & The saved report documents the estimate and diagnostics. An independent rerun using the same inputs is undocumented. \tabularnewline[3pt]
\end{assessmenttable}

\subsubsection*{Handling of missed visits}
\noindent  The statistical analysis agent considers three approaches to handling missed scheduled visits: (i)~excluding patients with missed visits, (ii)~censoring patients at the first missed visit, and (iii)~retaining observations from subsequent visits. Both SEER analyses use survival duration and vital status at last contact rather than data from scheduled visits. Consequently, these approaches were not applicable to either study. In the osteosarcoma analysis, we right-censored follow-up at the last recorded contact for patients last known to be alive before month 60. In the lung cancer analysis, we excluded patients with unknown five-year vital status.

\end{document}